\documentclass[11pt]{camel-ai}

\usepackage[toc,page,header]{appendix}

\usepackage{multicol}

\usepackage{xurl}
\usepackage{diagbox}
\usepackage[utf8]{inputenc}
\usepackage[T1]{fontenc}
\usepackage{hyperref}
\usepackage{url}
\usepackage{booktabs}
\usepackage{amsfonts}
\usepackage{nicefrac}
\usepackage{microtype}
\usepackage{xspace}
\usepackage{bm}
\usepackage{bbm}
\usepackage{tabularx}
\usepackage{amssymb}
\usepackage{amsmath}
\usepackage{mathtools}
\usepackage{amsthm}
\usepackage{pifont}
\usepackage{multirow}
\usepackage{makecell}
\usepackage{paralist}
\usepackage{color}
\usepackage{colortbl}
\usepackage{adjustbox}
\usepackage[edges]{forest}
\usepackage{amssymb}
\usepackage{pifont}
\usepackage{wrapfig}
\usepackage[noend]{algpseudocode}
\usepackage{algorithm}
\usepackage{algorithmicx}
\usepackage{algpseudocode}
\usepackage{pifont}
\usepackage{pgfplots}
\pgfplotsset{compat=1.17}
\usepackage{pgfplotstable}
\usepackage{svg}

\usepackage{tikz}
\usepgfplotslibrary{groupplots}

\usepackage{caption}
\usepackage{graphicx}
\usepackage[most]{tcolorbox}
\tcbuselibrary{breakable}
\newtcolorbox{mycustombox}[1]{
  enhanced,
  colback=black!5!white,
  colframe=black!75!white,
  boxrule=0.4pt,
  coltitle=white,
  title=#1,
  titlerule=0.4pt,
  fontupper=\small,
  fonttitle=\small,
  before upper={\par\smallskipamount},
  breakable,
  left=3mm,
  right=3mm,
  top=2mm,
  bottom=2mm,
  boxsep=1mm,
}

\definecolor{mygray}{gray}{0.9}
\definecolor{newgreen}{RGB}{78, 173, 102}
\definecolor{speciallink}{HTML}{5a2afd}

\definecolor{mycolor_green}{HTML}{E6F8E0}
\definecolor{mmada_color}{HTML}{EFF7FF}
\definecolor{mycolor_blue}{HTML}{E7EFFA}
\definecolor{mycolor_green}{HTML}{E6F8E0}
\definecolor{mycolor_gray}{HTML}{ECECEC}
\definecolor{pearDark}{HTML}{2980B9}
\definecolor{demphcolor}{RGB}{90,42,253}
\definecolor{mydarkgreen}{RGB}{0,100,0}

\makeatletter
\newcommand{\teaser}[1]{\def\@teaser{#1}}
\makeatother

\usepackage{etoolbox}
\pretocmd{\tableofcontents}{%
  \hypersetup{linkcolor=blue}%
}{}{}

\apptocmd{\tableofcontents}{%
  \hypersetup{linkcolor=black}%
}{}{}

\usepackage{textcomp}
\usepackage{scalerel}

\usepackage{times}

\usepackage[utf8]{inputenc}
\usepackage{microtype}
\usepackage{graphicx}
\usepackage{booktabs}
\usepackage{hyperref}
\usepackage{stackengine}
\usepackage{wrapfig}
\usepackage{etoolbox}
\usepackage{fancyvrb}
\usepackage{multirow}
\usepackage{amssymb}
\usepackage{adjustbox}
\usepackage{algorithm}
\usepackage{algorithmicx}
\usepackage{algpseudocode}
\usepackage{amsfonts}
\usepackage{booktabs}
\usepackage{float}
\usepackage{fnpos}
\usepackage{graphicx}
\usepackage{microtype}
\usepackage{nicefrac}
\usepackage[textsize=footnotesize]{todonotes}
\usepackage{xspace}
\usepackage{mathtools}
\usepackage{enumitem}
\usepackage{thmtools}
\usepackage{wrapfig}
\usepackage{bbm}
\usepackage{wrapfig}
\usepackage{transparent}
\usepackage{enumitem}
\usepackage{changepage}
\usepackage{pythonhighlight}
\usepackage{xurl}
\usepackage{subcaption}
\usepackage{svg}
\usepackage{booktabs}

\usepackage[most]{tcolorbox}
\usetikzlibrary{shadows}
\definecolor{mine}{RGB}{205, 232, 248}%
\definecolor{minedark}{RGB}{160, 190, 210}%
\definecolor{revision}{RGB}{210, 22, 123}

\usepackage[]{nomencl}
    \makenomenclature

\makeatletter
\newcommand\myscriptsize{\@setfontsize\myscriptsize{8pt}{9pt}}
\makeatother

\providetoggle{nomsort}
\settoggle{nomsort}{true}

\makeatletter
\iftoggle{nomsort}{%
    \let\old@@@nomenclature=\@@@nomenclature
        \newcounter{@nomcount} \setcounter{@nomcount}{0}%
        \renewcommand\the@nomcount{\two@digits{\value{@nomcount}}}%
        \def\@@@nomenclature[#1]#2#3{%
          \addtocounter{@nomcount}{1}%
        \def\@tempa{#2}\def\@tempb{#3}%
          \protected@write\@nomenclaturefile{}%
          {\string\nomenclatureentry{\the@nomcount\nom@verb\@tempa @[{\nom@verb\@tempa}]%
          \begingroup\nom@verb\@tempb\protect\nomeqref{\theequation}%
          |nompageref}{\thepage}}%
          \endgroup
          \@esphack}%
      }{}
\makeatother
\usepackage{silence}
\declaretheorem[name=Proposition]{prop}

\usepackage{tikz}

\tikzstyle{every picture}+=[remember picture]

\usepackage[most]{tcolorbox}
\usetikzlibrary{shadows}
\tcbuselibrary{theorems}

\definecolor{functionclass}{RGB}{113, 153, 194}
\definecolor{lossfunction}{RGB}{119, 221, 119}
\definecolor{regterm}{RGB}{255, 179, 71}

\algnewcommand{\LineComment}[1]{\Statex \(\quad \ \ \textcolor{LightSteelBlue3}{\triangledown} \quad \) \textcolor{LightSteelBlue3}{$/^{\star}$ #1 $^{\star}/$}}

\algnewcommand{\NoIndLineComment}[1]{\Statex \(\textcolor{LightSteelBlue3}{\triangledown} \quad \) \textcolor{LightSteelBlue3}{$/^{\star}$ #1 $^{\star}/$}}

\newcounter{exa}
\definecolor{gblue}{RGB}{66,133,244}
\definecolor{gred}{RGB}{219,68,55}
\definecolor{gyellow}{RGB}{244,180,0}
\definecolor{ggreen}{RGB}{15,157,88}
\definecolor{lpcolor}{RGB}{42,74,138}
\definecolor{morelcolor}{RGB}{185,18,32}
\definecolor{bgcolor}{RGB}{230,245,208}
\definecolor{framecolor}{RGB}{244,109,67}
\definecolor{mulberry}{rgb}{0.77, 0.29, 0.55}
\hypersetup{colorlinks=true,
            citecolor=gblue,
            urlcolor=ggreen,
            linkcolor=purple}
\definecolor{Chocolate3}{RGB}{205, 105, 29}
\definecolor{LightSteelBlue3}{RGB}{162, 181, 205}
\definecolor{DodgerBlue4}{RGB}{16, 78, 139}
\newcommand{\worst}{\cellcolor{red!10}}
\newcommand{\best}{\cellcolor{green!10}}

\tcbset{
myexample/.style={
  enhanced,
  colback=yellow!10!white,
  colframe=red!50!black,
  fonttitle=\scshape,
  titlerule=0pt,
  title={\refstepcounter{exa}example~\theexa.},
  title style={fill=yellow!10!white},
  coltitle=red!50!black,
  drop shadow,
  highlight math style={reset,colback=LightBlue!50!white,colframe=Navy}
  }
  }
\newtcolorbox{texample}{myexample}

\newtheorem{exampp}{Example}
\usepackage{framed}
\colorlet{shadecolor}{gray!20}

\colorlet{LightLavender}{green!5}
\tcbset{on line,
        boxsep=4pt, left=0pt,right=0pt,top=0pt,bottom=0pt,
        colframe=white,colback=LightLavender,
        highlight math style={enhanced}
        }

\allowdisplaybreaks

\usepackage{mathtools}
\usepackage{amsmath,amsfonts,bm}

\def\eqref#1{equation~\ref{#1}}

\def\1{\bm{1}}

\DeclareMathAlphabet{\mathsfit}{\encodingdefault}{\sfdefault}{m}{sl}
\SetMathAlphabet{\mathsfit}{bold}{\encodingdefault}{\sfdefault}{bx}{n}

\definecolor{myblue}{RGB}{34, 66, 122}
\renewcommand{\eqref}[1]{Eq.~\ref{#1}}

\usepackage[toc,page,header]{appendix}
\usepackage{minitoc}

\makeatletter
\newcommand{\camelfrontinfo}{}
\ifx\checkdata\undefined
  \newcommand{\checkdata}[2][]{%
    \g@addto@macro\camelfrontinfo{\par\noindent\textbf{#1:} #2}}
  \newcommand{\correspondence}[1]{\checkdata[Correspondence]{#1}}
\fi
\makeatother

\newcommand{\fmark}{\ding{55}}
\newcommand{\tmark}{\ding{51}}

\newcommand{\camel}{CAMEL }
\def\logo{\includegraphics[height=18pt]{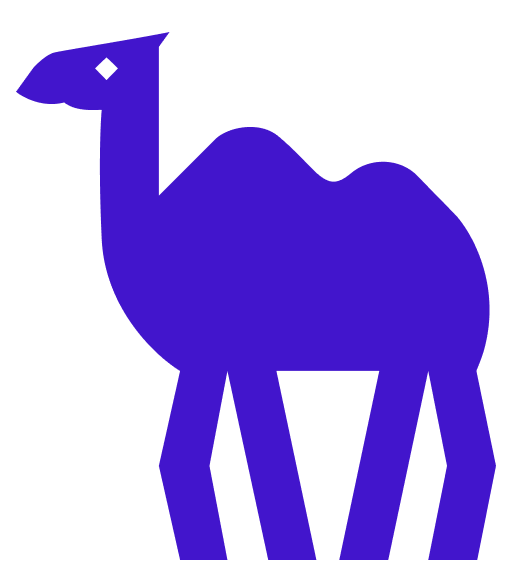}}
\title{\logo\hspace{0.1em}\textls[20]{CAMEL Framework: A Comprehensive Framework  for Scaling Agent Systems and Applications}\vspace{-0.5cm}}

\author[]{CAMEL-AI.org\vspace{-1cm}}{}

\abstract{
While research on multi-agent systems has shown their potential to handle increasingly complex tasks, we aim to provide a research infrastructure for finding the scaling laws of agents, which we hypothesize emerge from scaling the number of agents, environments, and evolution. Guided by this, we propose CAMEL, a multi-agent framework built on four core principles: \textit{evolvability}, \textit{scalability}, \textit{statefulness}, and \textit{code-as-prompt}. It provides a suite of plug-and-play modular components, with interfaces designed for both autonomous coding agents and human developers. We empirically evaluate the framework on 30+ benchmarks and applications across several domains, demonstrating its generality and effectiveness. \camel is open-sourced under the
Apache-2.0 license and has received over 18,000 stars and 2,200 forks.

}

\date{\today}
\correspondence{Guohao Li at \href{mailto:guohao.li@eigent.ai}{\textcolor{speciallink}{guohao.li@eigent.ai}}}
\checkdata[Framework Code]{\href{https://github.com/camel-ai/camel}{\textcolor{speciallink}{https://github.com/camel-ai/camel}}}
\checkdata[Experimental Code]{\href{https://github.com/camel-ai/benchmarks-and-applications}{\textcolor{speciallink}{https://github.com/camel-ai/benchmarks-and-applications}}}

\begin{document}

\maketitle
\camelfrontinfo

\vspace{-1.0cm}
\begin{center}
    \includegraphics[width=0.81\textwidth]{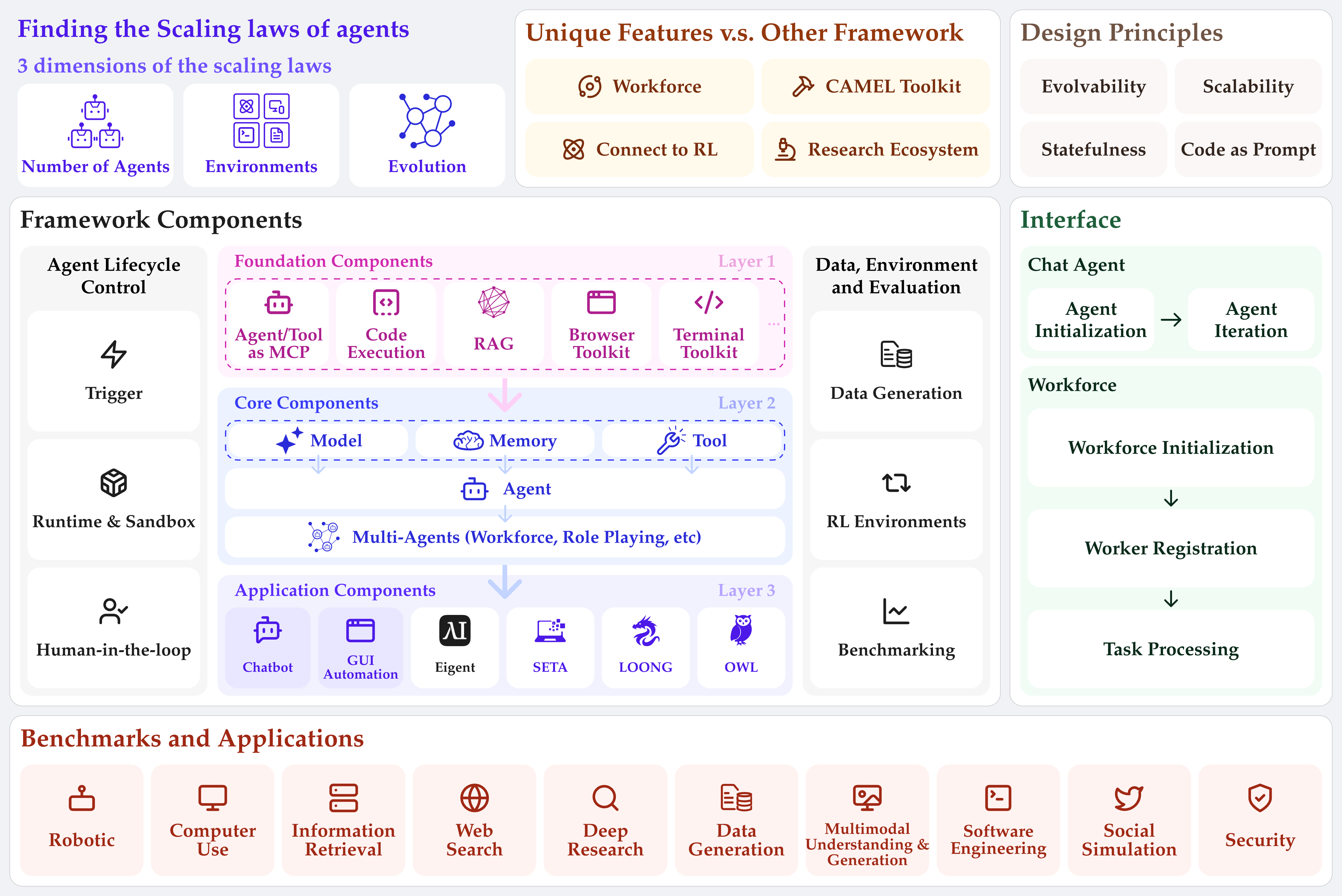}
  \captionof{figure}{\camel Framework and Paper Overview}
  \label{fig:teaser}
\end{center}

\newpage
\tableofcontents

\newpage
\section{Introduction}

The use of large language models (LLMs) for autonomous agents has been shown to enable human-like behaviors and to solve complex problems across a wide range of domains \citep{babyagi, autogpt, generative-agents, voyager}. Multi-agent systems represent a promising path towards artificial general intelligence (AGI) because they naturally combine diverse perspectives and capabilities \citep{minsky1988society}, support divide-and-conquer strategies, incorporate inductive biases inspired by human societies, can adapt to imperfect information, and allow for scalable inference with LLMs. This drives our mission to provide a research infrastructure for finding the scaling laws of agents.

We hypothesize that the scaling laws of agents are reflected in three dimensions: (i) \textbf{Number of agents}, where increasing the number of interacting agents benefits the emergence of collective intelligence; (ii) \textbf{Environments}, which provide the essential foundation for agents to acquire diverse experience across tasks and scenarios; and (iii) \textbf{Evolution}, where agents adapt through interactions with the environment and iterative updates of their internal states.

Guided by these hypotheses, we introduce \camel, a multi-agent framework structured with four principles.
\begin{itemize}[leftmargin=*]
    \item \textbf{Evolvability}: agents can continuously evolve via data generation and interactions with the environment, driven by reinforcement or supervised learning.
    \item \textbf{Scalability}: systems with millions of agents can be built, ensuring efficient coordination, communication, and resource management at scale.
    \item \textbf{Statefulness}: agent context is managed as a state transition process, supporting dynamic memory management.
    \item \textbf{Code-as-prompt}: each line of code or comment serves as a prompt, ensuring that both humans and agents can interpret it effectively.

\end{itemize}

\begin{table}[h]
\caption{Feature comparison between CAMEL and other popular multi-agent frameworks. A checkmark (\tmark) denotes native support, a tilde ($\sim$) indicates partial or indirect support via external integration, and a cross (\fmark) indicates the capability is not supported.
Asynchronous Communication Channel: A mechanism within Workforce for information exchange, where worker agents listen for task packets and the coordinator agent dispatches tasks dynamically.
Dynamic Task Coordination: Tasks are decomposed, e.g., into a tree structure, and assigned to agents at runtime, with retries and result aggregation supported.
Retrieval Toolkit: provides a built-in data loader and RAG pipeline for knowledge-faithful answers.
Agent as MCP: agents can be exposed as MCP servers for use by other MCP clients.
RL Support: the framework provides convenient integration with reinforcement learning frameworks.
Human-in-the-Loop: provides built-in components for agents to request human input or approval and for humans to intervene during execution.
}
\label{tab:camel_feature_comparison}
\centering
\small
\resizebox{\linewidth}{!}{
\begin{tabular}{llccccc}
\toprule
\textbf{Category}
& \textbf{Capability}
& \textbf{CAMEL}
& \textbf{LangGraph}
& \textbf{AutoGen}
& \textbf{LlamaIndex}
& \textbf{smolagents} \\
\midrule

\multirow{2}{*}{Workforce}
& Asynchronous Communication Channel
& \tmark & \fmark & $\sim$ & \fmark & \fmark \\
& Dynamic Task Coordination
& \tmark & $\sim$ & \tmark & \fmark & \fmark \\
\midrule

\multirow{5}{*}{Optimized Native Toolkits}
& Code Execution Toolkit
& \tmark & $\sim$ & \tmark & $\sim$ & \tmark \\
& Retrieval Toolkit
& \tmark & $\sim$ & $\sim$ & \tmark & \fmark \\
& Browser Toolkit
& \tmark & \fmark & $\sim$ & $\sim$ & $\sim$ \\
& Terminal Toolkit
& \tmark & \tmark & $\sim$ & \fmark & \fmark \\
& Agent as MCP
& \tmark & $\sim$ & \fmark & $\sim$ & \fmark \\
\midrule

\multirow{3}{*}{Data, Environment, and Evaluation}
& RL Support
& \tmark & \fmark & \fmark & \fmark & \fmark \\
& Synthetic Data Generation
& \tmark & \fmark & \fmark & $\sim$ & \fmark \\
& Benchmarking
& \tmark & \fmark & $\sim$ & $\sim$ & \fmark \\
\midrule

Control
& Human-in-the-Loop
& \tmark & \tmark & \tmark & $\sim$ & $\sim$ \\

\bottomrule
\end{tabular}
}
\end{table}

Compared with other frameworks, \camel innovatively proposes \textbf{Workforce}, a task-oriented, scalable multi-agent collaboration engine that decomposes tasks into tree-structured subtasks, assigns them to specialized agents, and aggregates results through asynchronous communication channels. Moreover, \camel natively supports multiple optimized toolkits for robust real-world perception and action execution, such as browser and terminal toolkits. We further propose \textbf{agent-as-MCP}, transforming agents into intelligent tools fully compatible with other MCP clients. Leveraging these features, \camel provides a modular foundation for agent environments, data generation, and benchmarking to facilitate iterative training and evaluation (Table~\ref{tab:camel_feature_comparison}).

In terms of utility, we next present our interface design paradigm via the core abstractions of \camel, namely \nolinkurl{ChatAgent} and \nolinkurl{Workforce}.

Finally, we evaluate diverse agentic systems built on top of \camel across more than 30 benchmarks spanning diverse domains, including information retrieval, robotics, tool-augmented interaction, data generation, software engineering, multimodality, social simulation, security, and healthcare. These experiments validate the capacity of \camel to support high-performance, versatile agentic systems, providing a foundation for advancing future studies on the scaling laws of agents.

\section{Related Work}
\label{sec:related}

\subsection{LLM-based Autonomous Agents.}
There is growing interest in LLM-based autonomous agents that interact with environments, tools, and other agents to accomplish complex tasks over long horizons.
Many agent systems have been proposed, such as BabyAGI \citep{babyagi}, AutoGPT \citep{autogpt}, Generative Agents \citep{generative-agents}, CAMEL \citep{camel}, GPT for Bargaining \citep{gpt-bargaining}, MetaGPT \citep{metagpt}, AutoGen \citep{autogen}, Social Simulacra \citep{simulacra}, SPP \citep{spp}, ChatDev \citep{qian2024chatdev}, AgentVerse \citep{agentverse}, Socially Aligned Agents \citep{liu2023sociallyaligned}, ProAgent \citep{proagent}, and Voyager \citep{voyager}.
In these studies, a common trend is to augment LLMs with stateful memory, multi-step reasoning, and environment feedback loops, which allow agents to go beyond single-turn inference. Despite the progress, many agent systems remain tightly coupled to specific tasks or prompting strategies, hampering their ability to evolve and generalize.
This motivates the development of general-purpose frameworks that allow for modularity, long-horizon statefulness, and effective interaction with environments.

\subsection{Multi-Agent Frameworks.}
Research on multi-agent systems aims to understand the emergence of intelligence through interactions among multiple agents \citep{minsky1988society,jaques2019social}. As LLM-based agent systems grow in complexity, a parallel line of research has focused on developing general-purpose multi-agent frameworks that abstract communication, coordination, and execution, making agent architectures more reusable and extensible. Rather than building task-specific agents, these frameworks focus on systematically orchestrating multiple LLM-based agents with well-defined interaction protocols. AutoGen \citep{autogen} and Corex~\citep{sun2023corex} formalize multi-agent conversation programming or reasoning, allowing agents to collaborate through structured dialogue and specialized roles, while LangGraph provides a state-machine-based abstraction for structuring agent interactions through explicit control flow. AgentVerse \citep{agentverse} and SPP \citep{spp} provide extensible platforms for building and evaluating multi-agent systems across different interaction settings, while MetaGPT \citep{metagpt} and ChatDev \citep{qian2024chatdev} show how multi-agent abstractions can be applied to complex real-world workflows.

A complementary line of work develops interoperability protocols for communication across independent agentic systems. The Model Context Protocol (MCP) \citep{anthropic_mcp_2024} standardizes how AI applications access externally exposed tools, resources, and other capabilities through a client-server architecture, whereas the Agent2Agent (A2A) protocol \citep{a2a2026} targets communication and task delegation between independent agents across frameworks and organizational boundaries. Additionally, Agent Network Protocol (ANP) \citep{chang2025anp} considers open-network identity, discovery, and protocol negotiation, while Agora \citep{marro2024agora} studies adaptive communication itself, allowing agents to negotiate between natural language, existing structured protocols, and automatically generated routines according to the interaction. These interoperability protocols are complementary to multi-agent frameworks: the former standardize interactions across implementation boundaries, while the latter provide abstractions for constructing and orchestrating the agents themselves.

A notable trend in modern frameworks is the adoption of the \textbf{code-as-prompt} paradigm, where agent behavior is specified through readable and executable code, with control flow, data structures, and comments jointly serving as implicit prompts for underlying language models. This paradigm improves interpretability, debuggability, and evolvability, and enables agents to reason over and modify their own programs during execution. Despite these advances, most existing frameworks are designed for systems with a relatively small number of agents, and scaling such abstractions to large populations with efficient coordination, communication, and resource management remains an open challenge.

\subsection{Scaling Laws of Agents.}
Beyond scaling model parameters, an emerging direction investigates how intelligence and performance scale at the level of agent systems, including the number of agents and the diversity of the environments they inhabit. While classical scaling laws focus on the relationship between model size, data, and performance in language models \citep{scaling-laws}, recent works find that scaling the number of collaborating agents can give rise to emergent behaviors, including various human-like social phenomena \citep{yang2024oasis,jin2025two}. More importantly, agent scaling is not limited to agent count alone: scaling the \textbf{environment} \cite{huang2025environmentscalinginteractiveagentic}, by introducing richer and more diverse environments that extend beyond the early focus on tasks such as mathematical reasoning \citep{goldie2025synthetic,huang2025distilling,shang2025rstar2} and coding \citep{sun2024survey,autogen,zou2025autotool,cao2025skyrl}, can substantially improve the applicability of agent systems to real-world settings. Notably, pioneering efforts have begun to construct new environments for agents, including general computer-use \citep{10.1145/3637528.3671620,wang2025opencua,wang2025ui,liu2025infigui,sun-etal-2025-os,sun2026scienceboard}, deep search/research \citep{jin2025search,zheng2025deepresearcher,tongyidr,li2025websailor}, and memory management \citep{chhikara2025mem0,yu2025memagent,yan2025memory}. In addition, Loong \citep{huang2025loong}, another notable work built on CAMEL \citep{camel}, employs a multi-agent framework to generate synthetic data with weak verifiers. The generated data follow the domains of the input seed data and can serve as training data to enhance LLM reasoning capabilities through reinforcement learning with verifiable rewards. Together, these efforts point toward a broader notion of scaling laws for agent systems, where performance depends jointly on model capacity, agent population size, and environment richness.

\subsection{CAMEL VS. Other Multi-Agent Frameworks.}
We compare CAMEL with four popular multi-agent frameworks: LangGraph, AutoGen, LlamaIndex, and Smol Agent, as summarized in Table \ref{tab:camel_feature_comparison}. These frameworks primarily target inference-time agent execution: LangGraph and AutoGen focus on control-flow orchestration and conversational multi-agent interaction, while LlamaIndex and Smol Agent emphasize retrieval-centric agents and lightweight execution loops, respectively. While effective for fixed pipelines, they do not provide native mechanisms for runtime agent coordination or dynamic task assignment across multiple agents. In contrast, CAMEL provides Workforce, a unified coordination abstraction that initializes a shared working environment and a set of LLM-driven workers (agents or role-playing units), and orchestrates their interactions based on an information channel, task decomposition and coordination strategies (Section~\ref{sec:workforce}).
Besides coordination, CAMEL integrates a suite of optimized native toolkits for code execution, retrieval, browsing, and terminal interaction, designed and iteratively refined by open-source contributors, including academic researchers and industry engineers, around concrete real-world requirements rather than generic prototypes. CAMEL also provides lightweight, deterministic utilities (e.g., mathematical or email-based tools) without additional agentic overhead. For standardized external access, CAMEL supports wrapping toolkits as MCP-compatible tools. Since some CAMEL toolkits internally involve agentic operations, MCP-exposed components may encapsulate agent-driven behaviors rather than simple function calls, thereby enabling the Agent-as-MCP capability of CAMEL. CAMEL further supports human-in-the-loop control, allowing for human intervention and oversight during execution when needed.
Finally, CAMEL supports RL-compatible environments that enable decoupled rollouts, synthetic data generation, and benchmarking. Prior agentic learning frameworks (e.g., AReaL~\citep{fu2025areal}, Seer~\citep{qin2025seer}, Slime~\citep{slime_github}, Miles~\citep{miles2025}) support fine-tuning via multi-turn inference, but typically couple rollout inference with training, which becomes costly in practice under complex tool dependencies and containerized execution. CAMEL addresses this limitation by decoupling rollout inference from training, offloading rollouts to separate CAMEL-managed execution workers to alleviate training-time bottlenecks without altering the learning algorithm. Synthetic data generation provides structured interaction traces for RL-based or supervised post-training, while benchmarking enables systematic evaluation of agent behaviors in controlled environments, capabilities that are largely absent from the compared inference-oriented frameworks.

\section{Components}\label{lab:components}

To implement an effective multi-agent system, the generalist agent framework requires the integration of several core components, each elaborated below.

\subsection{Core Components}

CAMEL is built on a modular hierarchy where the \textbf{agent} is at central. Its core capabilities are powered by three pillars: \textbf{model} for reasoning, \textbf{memory} for context, and \textbf{tool} for action. These pillars are connected by the \textbf{workforce} to build an agent into a collaborative multi-agent system.

\subsubsection{Agent}
The framework defines \textbf{agent} as the foundation unit
centered on \nolinkurl{ChatAgent}. An agent can be customized
by the \nolinkurl{model}, \nolinkurl{memory}, and \nolinkurl{tool} components. We also offer a collection of general and pre-configured agents engineered to operate across a wide range of scenarios. This includes the \nolinkurl{KnowledgeGraphAgent}, which is capable of performing stateful reasoning by storing information as a knowledge graph; the \nolinkurl{TaskAgent} family, which orchestrates hierarchical planning and prioritization; the \nolinkurl{CriticAgent}, characterized by iterative self-improvement via intrinsic evaluation loops; and the \nolinkurl{MCPAgent}, which enables the agent to communicate with external tools via the Model Context Protocol.

\subsubsection{Model}

CAMEL decouples agent loop logic from model serving via a unified \nolinkurl{BaseModelBackend} interface.
This separation keeps agent classes model provider-agnostic while encapsulating diverse streaming semantics, tool-calling formats, and structured-output parsing (via Pydantic schemas) inside backend implementations.
Through a single \nolinkurl{ModelFactory.create} entry point, CAMEL can call over 40 models including OpenAI\footnote{\url{https://openai.com/api/}}, Anthropic\footnote{\url{https://claude.com/platform/api}}, Gemini\footnote{\url{https://ai.google.dev/gemini-api/}}, and local deployments such as Ollama\footnote{\url{https://ollama.com/}} and vLLM\footnote{\url{https://docs.vllm.ai/en/latest/}}.
The backend layer also centralizes shared serving utilities, including model-aware token counting, configurable retries/timeouts, and optional Langfuse tracing for observability.
To simplify extensibility, an \nolinkurl{OpenAICompatibleModel} base class enables rapid integration of new providers that follow the OpenAI API specification.

\subsubsection{Memory} Memory in CAMEL is built from
composable \nolinkurl{blocks} that manage agent context through specialized data structures. For example, \nolinkurl{VectorDBBlock} uses a unified storage interface to integrate backends such as Neo4j, Chroma, and Qdrant, enabling semantic retrieval of historical interactions. To manage token limits, the \nolinkurl{ScoreBasedContextCreator} implements a relevance-scoring algorithm to filter context dynamically. These blocks are aggregated into functional agent memory structures: \nolinkurl{VectorDBMemory} enables direct semantic search within the history, while \nolinkurl{LongtermAgentMemory} provides persistent storage for cross-session continuity. This modular implementation allows for high extensibility, enabling developers to stack blocks to create multi-layer memory systems.

CAMEL also takes context engineering measures to optimize the context for efficiency. One of these approaches is context summarization, which helps prevent agent degradation as conversations accumulate with redundant or off-topic information. This method extracts key reusable context to produce effective summaries to be used by the agent as it continues executing tasks while retaining essential details. In another approach, CAMEL implements workflow memory through \nolinkurl{WorkflowMemoryManager} for recurrent tasks. It records task-solving strategies as markdown files organized by the role of the agent. The workflow is a structured summary containing the agent's role name, task title and description, problem-solving steps, and used tools.

\subsubsection{Tool} CAMEL represents each tool as a \nolinkurl{FunctionTool}: a Python callable  together with an \nolinkurl{openai\_tool\_schema}. If schema is not provided, CAMEL derives a schema from the function signature and type hints using Pydantic, and reads the docstring to fill the descriptions. The schema is then normalized for OpenAI tool calling and validated with \nolinkurl{jsonschema} before being provided to the model. During each agent step, \nolinkurl{ChatAgent} passes the schemas of all available tools to the model. If the model returns tool calls, CAMEL parses each call by extracting the tool name and JSON arguments, converts them into \nolinkurl{ToolCallRequest} objects, and dispatches them by name. Internal tools are executed directly from the agent internal tool registry, and both the paired tool-call messages and tool-result messages are appended to memory so the next model iteration can condition on the execution result. CAMEL also supports external tools. When a call targets an external schema, the agent returns the request to the host for execution instead of running it locally. In addition, CAMEL introduces \nolinkurl{BaseToolkit} as the packaging layer that groups multiple \nolinkurl{FunctionTool}s, so agents can import and reuse a coherent capability set as a unit.

\subsubsection{Workforce}

\begin{figure}
    \centering
    \includegraphics[width=0.9\linewidth]{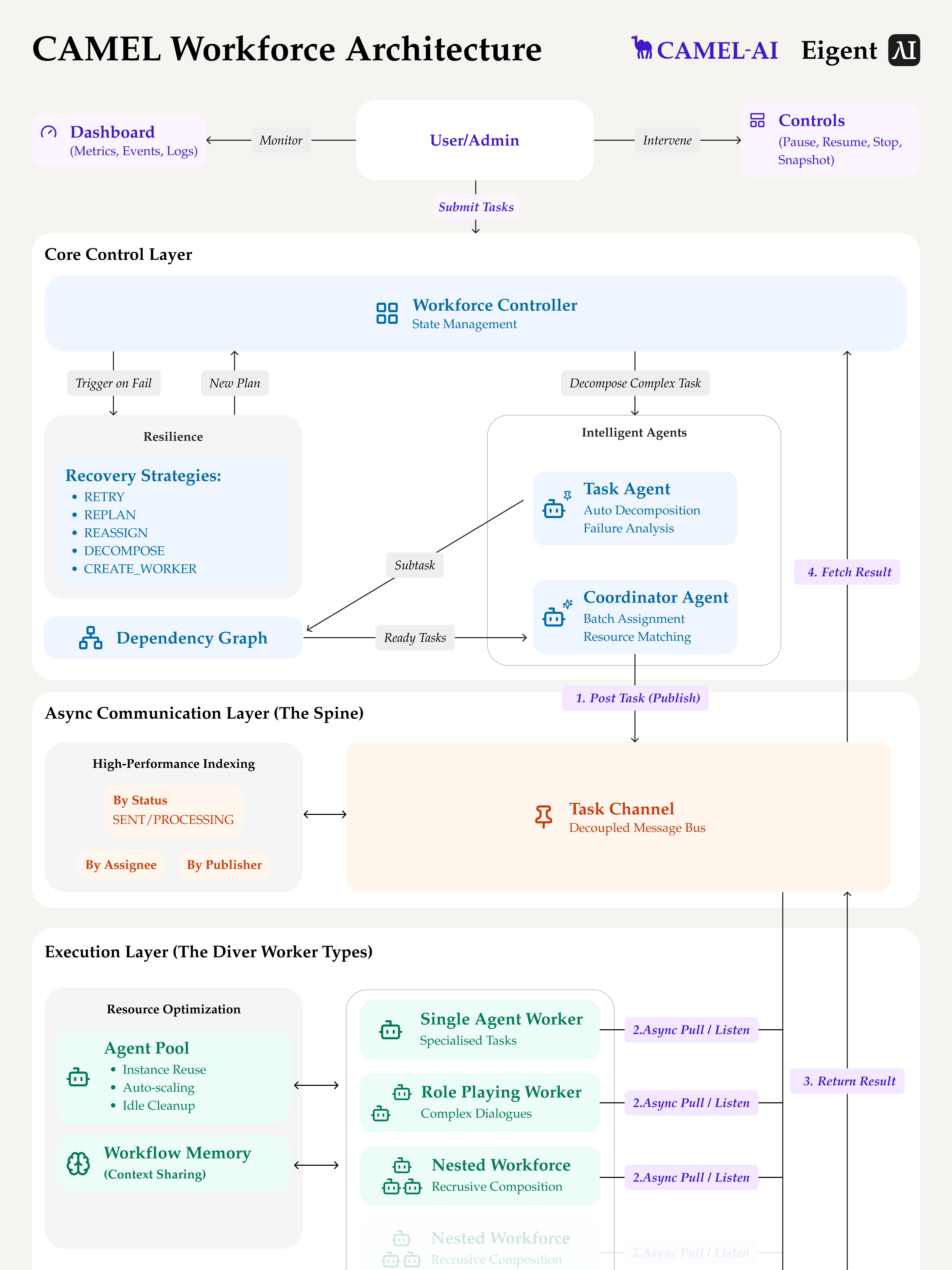}
    \caption{Workforce Architecture}
    \label{fig:workforce_architecture}
\end{figure}

As illustrated in Figure~\ref{fig:workforce_architecture}, the \nolinkurl{Workforce} is an autonomous multi-agent system where individual workers serve as the fundamental execution units. It performs autonomous task decomposition, assignment, failure recovery, and result aggregation, using asynchronous channels for inter-agent communication. Each worker operates as a single agent or as a role-playing pair (user and assistant) \citep{camel} to process sub-tasks. Specifically, a built-in task agent facilitates hierarchical decomposition, triggering recursive splitting upon sub-task failure to form a tree-structured task graph. A coordinator agent orchestrates task assignment to the best matching workers. These workers retrieve tasks by listening to the channels and publish their results once processed. To ensure robustness, the workforce dynamically instantiates new agents for tasks exceeding failure thresholds. Finally, the system progressively aggregates sub-task outcomes to produce the final result for the original task.

\subsection{Foundation Components}
\label{sec:foundation_components}
Based on the abstractions of memory, models, and tools introduced above, we now describe foundation components in CAMEL that concretely implement these concepts. These components provide the core data, retrieval, execution, and environment interfaces that enable agents to interact with and reason about the real world.

\subsubsection{Data Loader}
Real-world agent applications require reasoning over heterogeneous, unstructured inputs (documents, web pages, multimedia) that must be transformed into representations amenable to LLM processing. CAMEL's \nolinkurl{camel.loaders} module addresses this through a unified abstraction that decouples data ingestion from downstream reasoning. This conversion is essential for downstream tasks and applications. The framework includes over 10 specialized loaders that support 20+ file formats and data sources, including document files (PDF, DOCX, XLSX, PPTX), text formats (TXT, CSV, JSON, HTML, Markdown), media files (images, audio), and web content through crawling and scraping. Key capabilities include OCR-based text extraction via \nolinkurl{MistralReader}\cite{agrawal2024pixtral}, document-to-Markdown conversion through \nolinkurl{MarkItDownLoader}\cite{markitdown2024}, structured data extraction via \nolinkurl{UnstructuredIO}\cite{unstructured2024} with text cleaning and chunking, and web content acquisition through \nolinkurl{Firecrawl}\cite{firecrawl2024} and \nolinkurl{Crawl4AI}~\cite{crawl4ai2024}. Together, these capabilities allow CAMEL agents to access diverse data sources seamlessly.

\subsubsection{RAG and Embedding}
In CAMEL, the embedding and retrieval infrastructure is designed to work independently of specific model providers. This allows agents to switch between different embedding models without changing higher-level logic, making the system easier to deploy in different environments. The \nolinkurl{camel.embeddings} module is used for extracting vector representations from various models, ranging from commercial APIs (e.g., OpenAI, Gemini, Mistral) to efficient local text and vision-language models via SentenceTransformers. This design allows agents to flexibly use embedding strategies. Complementing the embedding module, \nolinkurl{camel.retrievers} provides a unified interface for accessing external knowledge. Instead of fixing agents to a single retrieval strategy, CAMEL exposes retrieval and re-ranking as interchangeable components that can be composed based on task needs.
The current implementation includes a \nolinkurl{HybridRetriever} that combines dense vector search with BM25 keyword matching using Reciprocal Rank Fusion (RRF), as well as a \nolinkurl{CohereRerankRetriever} that applies cross-encoder models to re-rank retrieved results. These components are integrated into the \nolinkurl{AutoRetriever}, which offers a simple and configurable pipeline for connecting agents to external knowledge bases.

\subsubsection{Agent or Tools as MCP}
CAMEL deeply integrates the Model Context Protocol (MCP) \citep{anthropic_mcp_2024} by allowing agents to consume and expose MCP services. On the consumption side, a user can list target MCP servers in a simple JSON config under \nolinkurl{mcpServers}, and \nolinkurl{MCPToolkit} will connect, fetch schemas, and surface every remote tool as native CAMEL tools that an agent can call in \nolinkurl{(a)step} without extra glue code. CAMEL also includes MCP search capabilities: \nolinkurl{PulseMCPSearchToolkit} discovers servers from online registries, while \nolinkurl{MCPAgent} queries multiple registries and returns installable MCP options with configuration guidance, enabling dynamic tool acquisition at runtime. On the serving side, technically any CAMEL toolkit can be launched as an MCP server (\nolinkurl{toolkit.mcp.run(mode)}) so that other MCP clients can call it. Entire CAMEL agents can be exported as MCP servers, so hosts such as Claude Desktop can interact with a library of role-playing or reasoning agents through standard JSON-RPC. This bidirectional design, agents calling external MCP tools, toolkits and agents running as MCP servers, and registry-backed search to auto-discover tools, provides a unified path to plug CAMEL into the growing MCP ecosystem and compose cross-platform capabilities with minimal wiring.

\subsubsection{Code Execution Toolkit}

Our framework provides a unified code execution toolkit that supports multiple isolated sandbox environments through a polymorphic interpreter architecture. Existing agent frameworks support code execution through a variety of mechanisms, including local processes, containers, and external sandbox services\citep{chase2022langchain}. In contrast, CAMEL provides a unified interpreter interface spanning multiple execution and isolation mechanisms (in-process, OS-level process, container, and cloud environments) while exposing configurable action boundaries.

The toolkit offers six execution backends: \nolinkurl{internal\_python} for in-process execution with AST-based security validation, \nolinkurl{subprocess} for local process isolation, \nolinkurl{docker} for containerized execution, \nolinkurl{jupyter} for interactive kernel environments, and cloud-based options including \nolinkurl{e2b}\footnote{\url{https://e2b.dev/}} and \nolinkurl{microsandbox}\footnote{\url{https://github.com/zerocore-ai/microsandbox}}. All interpreters support multiple programming languages including Python, Bash, and R, while Docker additionally supports Node.js/JavaScript. The toolkit exposes two primary methods: \nolinkurl{execute\_code} for running code snippets and \nolinkurl{execute\_command} for dependency installation and system commands. These methods are automatically converted to \nolinkurl{FunctionTool} objects for LLM agent integration and can be exposed as Model Context Protocol (MCP) \cite{anthropic_mcp_2024} tools. Security features include configurable import whitelists to restrict module access and an \nolinkurl{action\_space} mechanism that constrains callable functions to a predefined set, enabling embodied agents to only expose allowed actions with tighter security guarantees. This design enables seamless switching between local and remote runtimes without modifying agent logic, treating code execution as a first-class, policy-governed capability for agentic decision-making rather than an external utility.

\begin{figure}[htbp]
    \centering
    \includegraphics[width=0.9\linewidth]{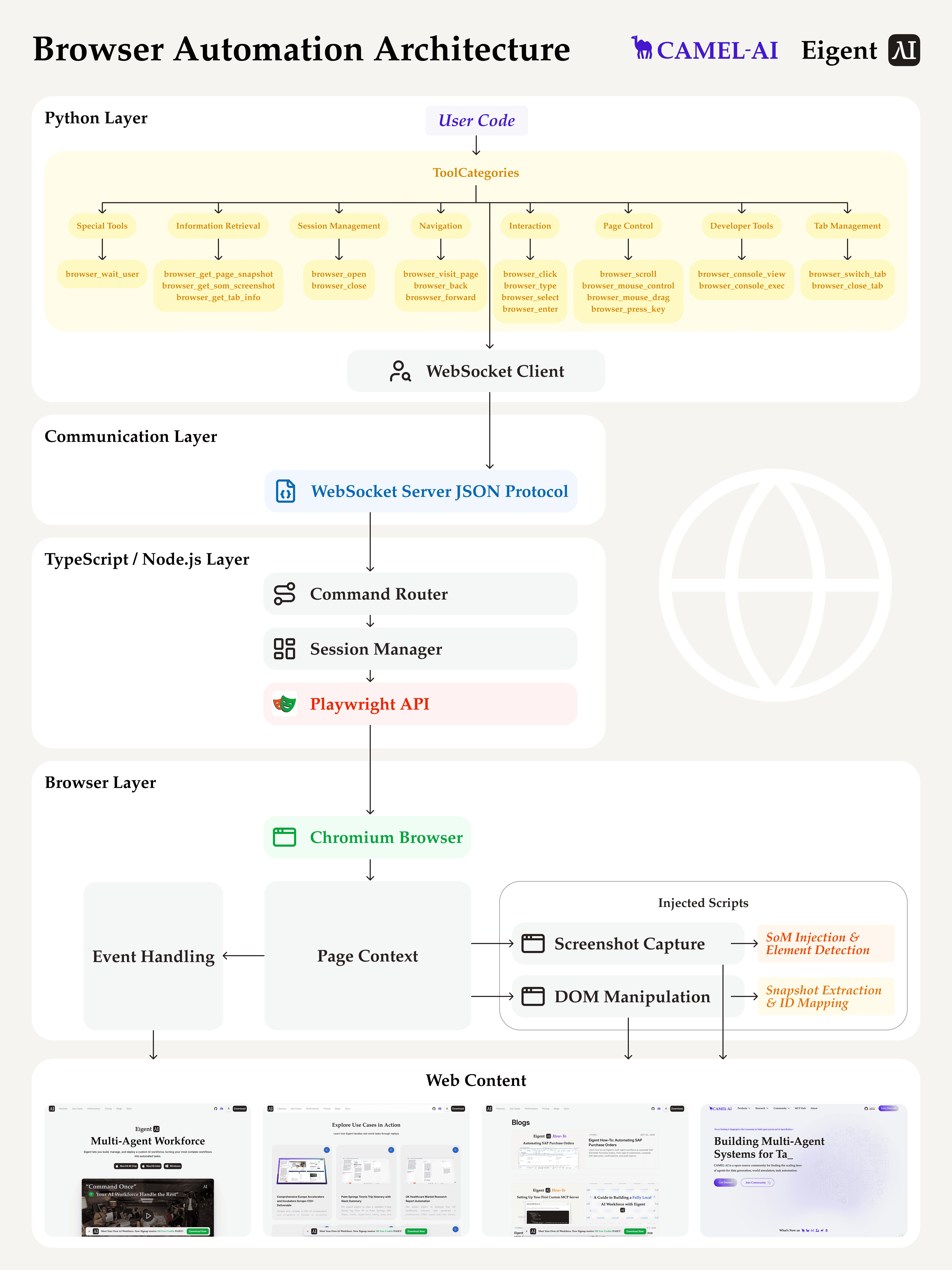}
    \caption{Browser Automation Architecture}
\label{fig:browser_toolkit_architecture}
\end{figure}

\subsubsection{Browser Toolkit}
Accurate and stable page observation is a prerequisite for reliable web agent execution.
\nolinkurl{HybridBrowserToolkit} (Fig. \ref{fig:browser_toolkit_architecture}) in CAMEL uses two modalities: \nolinkurl{browser\_get\_snapshot} for text-based Document Object Model (DOM) representation and \nolinkurl{browser\_get\_som\_screenshot} for visual representation, allowing agents to effectively choose the appropriate modality based on task requirements. Built on a hybrid Python-TypeScript architecture communicating via WebSocket, this design enables the toolkit to offload computationally expensive operations to the browser side. This includes directly accessing DOM APIs, executing JavaScript in-page, and performing complex element analysis without cross-process serialization overhead. This is achieved while keeping Python easy to use for building agents.
The toolkit leverages the native \nolinkurl{\_snapshotForAI()} API of Playwright while having extensive optimizations. For text snapshots, the toolkit optimizes input actions with parallel execution and multiple robust strategies for complex scenarios, while automatically computing snapshot diffs for dynamically appearing page elements to isolate only newly emerged content (e.g., menu items, options), significantly improving signal-to-noise ratio for the agent. Additionally, an optional viewport filtering mode culls out-of-view elements to reduce token consumption. For visual snapshots, the TypeScript-based architecture enables efficient browser-side processing: the SoM labeling system performs all element marking through a single JavaScript injection with efficient occlusion detection to filter out elements hidden behind others, avoiding the coordinate transformation pitfalls of CDP-based approaches. Crucially, for dynamic web pages where DOM structures frequently change, the toolkit addresses element reference stability through a reference recovery system that captures snapshots before and after each interaction, detects stale references by tracking which elements remain present across DOM mutations, and automatically re-locates target elements by analyzing structural changes in the snapshot diff. The toolkit supports both Playwright-managed browsers and CDP connections to existing Chrome instances, providing 23 specialized tools covering navigation, observation, interaction, tab management, session control, and developer console access for production-ready web automation optimized for LLM workflows.

\begin{figure}[t]
    \centering
    \includegraphics[width=0.7\linewidth]{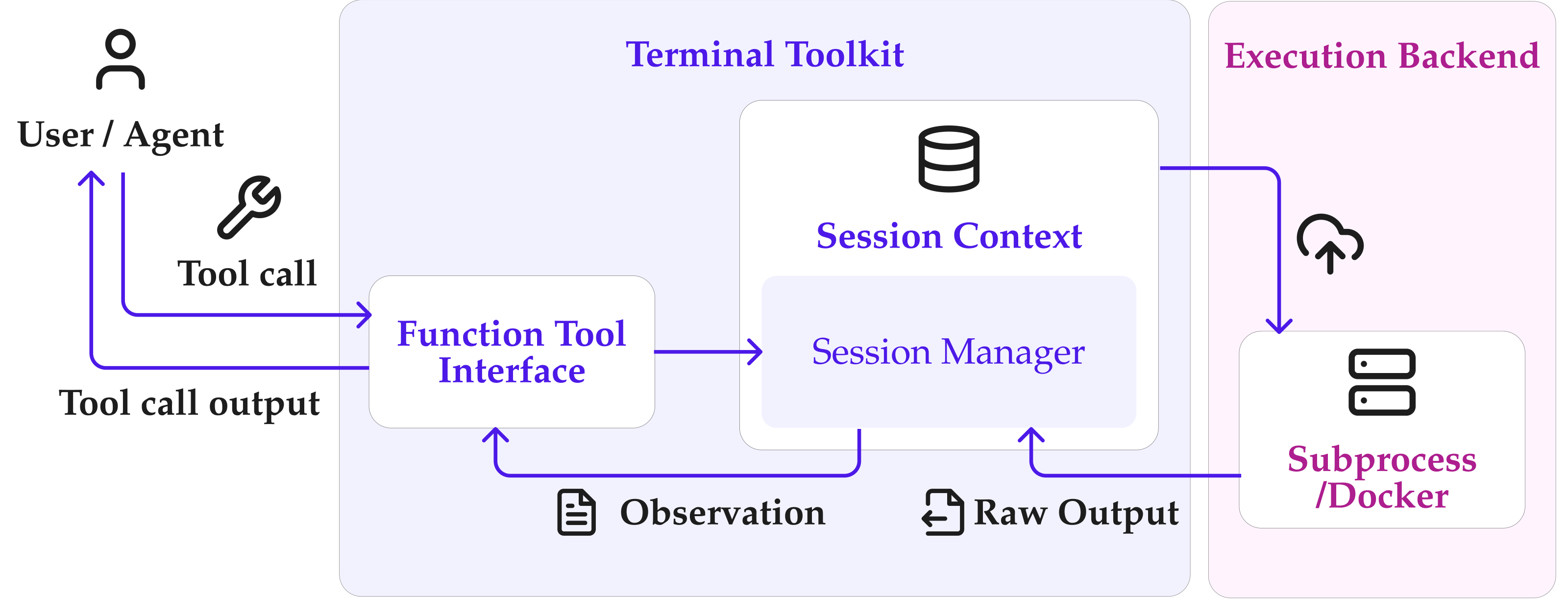}
    \caption{\camel Terminal Toolkit}
    \label{fig:terminal}
\end{figure}

\subsubsection{Terminal Toolkit}
Terminal environments have never been more popular especially with the release of the Terminal bench \cite{tbench_2025}. Terminal toolkit (Fig. \ref{fig:terminal}) falls into a class of \textbf{environment enabled} toolkit, where the terminal acts as an interaction medium with the operating system for the LLM agents. Unlike GUI-centric tools that abstract functionalities behind predefined widgets, the terminal exposes a low-level interface that enables LLM agents to directly interact with file systems, networks and other system services, complementing GUI enabled tools such as the \nolinkurl{Browser Toolkit}.

In CAMEL, terminal toolkit allows two essential capabilities, \textbf{controlled command execution} which gives agents the ability to issue shell commands with explicit blocking or non-blocking modes such as \nolinkurl{shell\_exec}, and \textbf{interaction with running processes} which is supported via tools such as \nolinkurl{shell\_view} to communicate with long-lived or real-time output streams. The terminal toolkit also supports the local environment by default to execute commands, whereas \nolinkurl{Docker} environments can also be used given a running container id to attach to.

\subsection{Application Components}
Based on the core primitives of CAMEL, the application components provide ready-to-use agent applications, including knowledge graphs, conversational bots, and GUI automation. Other projects within the CAMEL ecosystem extend its capabilities with applications spanning data verification, multi-agent social simulation, and general-purpose task execution.

\subsubsection{Knowledge Graph}
CAMEL provides an end-to-end knowledge graph pipeline organized into three layers. The \textbf{extraction layer} employs the \nolinkurl{KnowledgeGraphAgent} to transform unstructured text into typed \nolinkurl{Node} objects (e.g., Person, Organization, Concept) and directional \nolinkurl{Relationship} objects with optional timestamps for temporal reasoning. Embedding-based deduplication merges lexically variant references (e.g., ``U.S.'' vs. ``USA'') via cosine similarity thresholds, aiming to reduce duplicate and inconsistent entity references. The \textbf{storage layer} abstracts over multiple graph database backends (Neo4j, NebulaGraph) through the unified \nolinkurl{BaseGraphStorage} interface, supporting batch imports via \nolinkurl{add\_triplet}, schema introspection, and graph sampling algorithms. The \textbf{hybrid RAG layer} fuses vector-based semantic retrieval with explicit graph traversal: entities extracted from user queries are matched against the graph, and multi-hop relationship paths are assembled alongside dense-retrieved text chunks, enabling complex reasoning over interconnected knowledge.

\subsubsection{Chat Bot}
CAMEL's bot module deploys agent-powered conversational interfaces across messaging platforms through platform-specific adapters including \nolinkurl{DiscordApp} and \nolinkurl{SlackApp}. Each adapter validates and parses incoming payloads into structured objects before dispatching to the agent core, handling authentication (including OAuth 2.0 flows with automatic token refresh), channel-based access control, and mention-based activation transparently. To enable concurrent conversation handling under high message volumes, an asynchronous message queue architecture decouples message reception from agent processing. The module further integrates with vector-based retrieval: incoming queries trigger a similarity search over indexed documents, and retrieved context is injected alongside user messages to ground responses in domain-specific knowledge, particularly valuable for customer service applications requiring factual accuracy.

\subsubsection{GUI Automation}
Advancing digital automation through computer-using agents (CUAs) requires models to transcend passive text generation and interact directly with complex Graphical User Interfaces (GUIs) \citep{cheng2024seeclick}.
Conventional LLMs often lack the native capacity to manage long-term, system-level operations~\citep{mialon2023gaia,xie2024osworld},
suffering from a discrepancy between high-level planning and environmental interaction through actions~(\textbf{e.g.}, Click, Scroll).
This gap motivates the development of a structured multi-agent framework in CAMEL capable of visual perception, planning, and precise action execution within digital sandboxes.
By leveraging the Role-Playing mechanism, CAMEL can transform generalist models into a specialized ``Operator'' capable of navigating diverse software ecosystems and self-correcting through environment feedback.

The core of CAMEL's general GUI automation lies in the Optimized Workforce Learning (OWL) \citep{hu2025owl} architecture.
Instead of a monolithic approach, OWL employs a \nolinkurl{TaskAgent} to decompose complex instructions into manageable sub-goals, such as state identification and sequential action execution.

These operations are dispatched to a modular toolkit layer for environment interfacing. For web-based tasks, the \nolinkurl{HybridBrowserToolkit} (detailed in Section~\ref{sec:foundation_components}) provides the necessary browser-specific operations.
To extend capabilities across heterogeneous platforms like Ubuntu and Android, CAMEL integrates the Cross-platform Agent Benchmark (CRAB) \citep{xu2025crab}. This allows agents to operate within a graph-based environment where system states are nodes and operations are edges,
ensuring high-level planning consistency across different computer-using workflows.

Moreover, for accurate action execution (\textbf{e.g.}, GUI grounding), CAMEL's multimodal navigation pipeline utilizes visual snapshots and a Set-of-Mark (SoM; \citealp{yang2023som}) labeling. By performing element marking and efficient occlusion detection, the framework enables agents to interact with GUI components via high-level labels rather than raw pixel coordinates, significantly reducing grounding errors.

\begin{table}[ht]
\centering
\caption{Comparison of CAMEL with existing CUA frameworks.}
\label{tab:cua_comparison}
\resizebox{.75\textwidth}{!}{
\begin{tabular}{lccccc}
\toprule
\textbf{Framework} & \begin{tabular}[c]{@{}c@{}}\textbf{Decoupled}\\\textbf{Architecture}\end{tabular} & \begin{tabular}[c]{@{}c@{}}\textbf{Coordinator}\\\textbf{Validation}\end{tabular} & \begin{tabular}[c]{@{}c@{}}\textbf{Cross}\\\textbf{Platforms}\end{tabular} & \begin{tabular}[c]{@{}c@{}}\textbf{Hybrid}\\\textbf{GUI-CLI}\end{tabular} & \begin{tabular}[c]{@{}c@{}}\textbf{Universal}\\\textbf{Extensibility}\end{tabular} \\
\midrule
UFO~\citep{zhang2025ufo}         & \ding{56} & \ding{56} & \ding{56} & \ding{56} & \ding{56} \\
AgentStore~\citep{jia2025agentstore}  & \ding{56} & \ding{56} & \ding{56} & \ding{52} & \ding{56} \\
Agent S/S2~\citep{agashe2025agents2}  & \ding{52} & \ding{56} & \ding{52} & \ding{56} & \ding{56} \\
{CAMEL} & \ding{52} & \ding{52} & \ding{52} & \ding{52} & \ding{52} \\
\bottomrule
\end{tabular}
}
\end{table}

To further illustrate the distinctive advantages of CAMEL in the evolving landscape of computer-using agents,
we provide a comparison between CAMEL and other state-of-the-art multi-agent frameworks specialized for computer-using in Table~\ref{tab:cua_comparison}.
While specialized tools like UFO or Agent S/S2 focus on specific UI environments, CAMEL achieves superior extensibility by decoupling strategic planning from execution. Through the integration of hybrid GUI and CLI, CAMEL establishes a robust foundation for automating complex, real-world digital workflows.

\subsubsection{\camel Ecosystem Applications}
The CAMEL ecosystem further provides applications that extend agent capabilities. LOONG \cite{huang2025loong} synthesizes long chains of thought at scale and verifies them to support reliable multi-step reasoning. OASIS \cite{yang2024oasis} simulates open-agent social interactions among millions of agents to study emergent behaviors and coordination.
OWL \cite{hu2025owl} implements optimized workforce learning to orchestrate multi-agent collaboration for real-world task automation.

EIGENT \cite{eigent} is an open-source desktop application for multi-agent task automation built on CAMEL's \nolinkurl{ChatAgent}, \nolinkurl{Workforce}, and toolkit framework. It extends the \nolinkurl{HybridBrowserToolkit}, \nolinkurl{TerminalToolkit}, and \nolinkurl{HumanToolkit} to support browser automation, code execution, and human-in-the-loop interaction.

\subsection{Agent Lifecycle Control Components}

Agent lifecycle control oversees the full operation of an agent based on user-defined settings, activating specific actions when predefined conditions are met, including human-in-the-loop intervention, runtime and sandbox management, and triggers.

\subsubsection{Human in the Loop} Human oversight is essential for deploying agents in real-world applications~\cite{wang2025mhf}. First, agents operating autonomously can execute irreversible actions such as financial transactions or data deletion, where errors are costly or unrecoverable. Second, human feedback provides direct supervision signals that enable agents to learn from corrections and improve over time. CAMEL addresses these needs through two mechanisms. For safety-critical operations, CAMEL integrates with HumanLayer~\citep{humanlayer2024} to support approval workflows. Developers can mark specific tools as requiring approval, and when an agent invokes such a tool, execution halts until a human explicitly approves the action. For collecting human feedback, the \nolinkurl{HumanToolkit} enables direct communication with users: \nolinkurl{ask\_human\_via\_console} pauses execution to solicit clarifying input or corrective feedback. These interactions produce human supervision signals that can potentially be used for agent refinement.

\subsubsection{Runtime and Sandbox}
CAMEL's runtime system includes tool-level sandboxing through a transparent \nolinkurl{BaseRuntime} class, which wraps \nolinkurl{FunctionTool} to redirect executions to safe and isolated environments without changing the developer-facing agent calling interface.  The core mechanism involves an HTTP-based RPC pattern: \nolinkurl{DockerRuntime} injects a FastAPI server into the container at build time, which dynamically registers POST endpoints for each tool by parsing entrypoint strings and then instantiates toolkits via \nolinkurl{importlib.import\_module()}. When an agent makes a tool call, a wrapper serializes arguments via Pydantic's \nolinkurl{model\_dump()}. It then sends an HTTP POST request to the dedicated Docker endpoint. The server keeps track of the toolkit state across calls and runs synchronous tools in a thread pool executor to handle blocking APIs such as Playwright. Aside from Docker, the framework also supports \nolinkurl{RemoteHttpRuntime} for distributed execution and integrates with cloud sandbox providers. For safety-critical deployments, \nolinkurl{LLMGuardRuntime} introduces LLM-based risk assessment: before each tool execution, a \nolinkurl{ChatAgent} evaluates the function's description and actual parameters against a three-tier risk rubric (1=no harm, 2=minimal harm, 3=risk present). The agent then blocks calls that exceed a configurable threshold.

\subsubsection{Trigger}
Triggers are predefined structures that run automatically on events or conditions. CAMEL's main triggers are divided into two types, webhook and schedule triggers. The \nolinkurl{Trigger Manager} orchestrates the triggers and provides a unified pathway to send events to \nolinkurl{ChatAgent} or \nolinkurl{Workforce} instances via trigger event handlers. Triggers can be extended via custom callbacks to handle events. To align with our design principles, the \nolinkurl{Trigger Manager} by default maintains state using the \nolinkurl{InMemoryDatabaseAdapter} to save the execution records, but custom adapters can be used to record events in external databases or other storage backends. CAMEL's webhooks support custom authentication handlers such as \nolinkurl{SlackAuth} for Slack webhook signature verification, and schedule triggers can be created via predefined functions or manually via cron expressions.

\subsection{Data, Environment, and Evaluation Components}

CAMEL provides integrated pipelines that leverage its extensive multi-agent components, to generate data, construct environments, train agents via reinforcement learning, and perform benchmarking for evaluation.

\subsubsection{Data Generation}
CAMEL's Data Generation module provides a suite of synthetic data generation pipelines designed to produce high-quality, reasoning-rich, and instruction-tuned datasets for training and evaluating AI systems. It includes multiple specialized generation strategies: Chain of Thought (CoT) \cite{wei2022chain} creates explicit step-by-step reasoning traces with techniques such as Monte Carlo Tree Search and dual-agent verification; Self-Instruct \cite{wang2023self} automatically generates diverse instruction-following examples by mixing human seeds and machine prompts with built-in filtering; Source2Synth \cite{lupidi2024source2synth} synthesizes complex multi-hop question-answer pairs from source text or code with processing, extraction, and curation steps; and Self-Improving CoT \cite{zelikman2022star} adds iterative self-critique and refinement, letting agents improve reasoning traces over multiple passes. These pipelines support configurable agents, quality controls, filtering, and export formats, enabling scalable creation of tailored datasets for downstream model training and benchmarking without costly manual labeling.

\subsubsection{Environment}
\begin{figure}[t]
    \centering
    \includegraphics[width=0.7\linewidth]{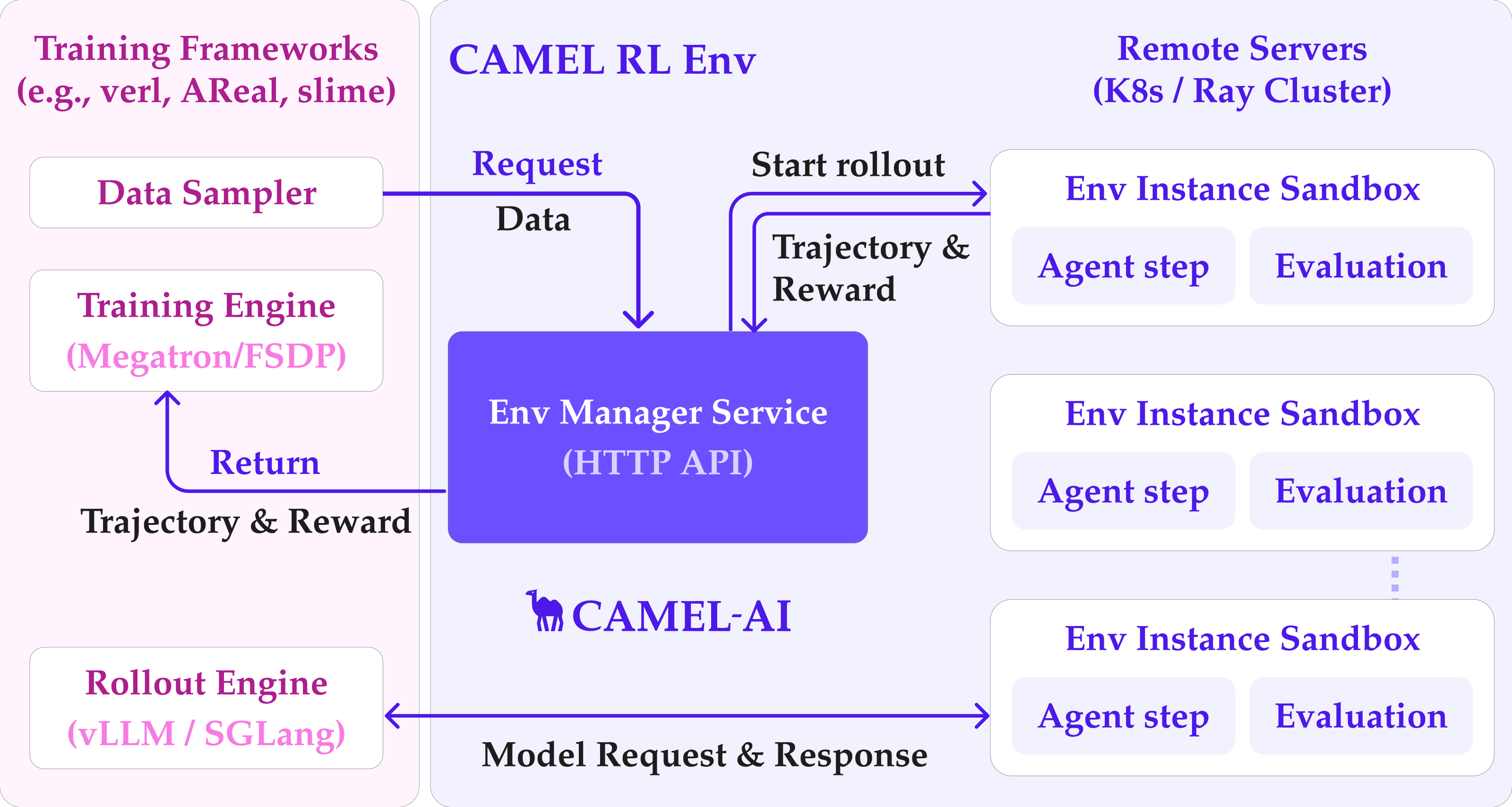}
    \caption{\camel RL Environment decoupled from training framework.}
    \label{fig:rl_env}
\end{figure}

CAMEL environments (Fig. \ref{fig:rl_env}) provide Gym-style execution environments \citep{1606.01540} for both single-step and multi-step agent interactions through the \nolinkurl{SingleStepEnv} and \nolinkurl{MultiStepEnv} abstractions, with RLCard-based environments \citep{zha2020rlcardtoolkitreinforcementlearning} and Tic-Tac-Toe serving as native minimal reference implementations. Each environment defines state transitions through a standardized interface comprising \nolinkurl{setup}, \nolinkurl{reset}, \nolinkurl{step}, and \nolinkurl{is_done}. Rewards are computed by extracting task-specific outputs from LLM responses using \nolinkurl{extractor} and validating them with \nolinkurl{verifier}. At each environment step, the agent simply reuses its existing \nolinkurl{step}/\nolinkurl{astep} method to generate an LLM response, executes the corresponding action, receives the resulting observation and reward, and updates the environment state accordingly. This design naturally supports agentic RL rollouts while maintaining a lightweight and implementation-friendly environment interface. We consider agent environments a fundamental abstraction in CAMEL and an important direction for future development.

\subsubsection{Reinforcement Learning} CAMEL agents can be integrated into mainstream Reinforcement Learning (RL) frameworks (e.g., AReal \citep{fu2025areal}, rLLM \citep{rllm2025}, Verl \citep{sheng2024hybridflow}, Slime \citep{slime_github}, etc.) seamlessly. As illustrated in Fig.~\ref{fig:rl_env}, CAMEL decouples the Env Manager Service and the rollout path from the underlying RL training framework. \nolinkurl{ChatAgent} natively supports RL training for agents with multi-turn tool calling and asynchronous rollouts with the \nolinkurl{astep} method. \nolinkurl{ModelBackend} provides an interface for the agent to make use of the inference engine provided by the training frameworks. When \nolinkurl{CAMEL\_MODEL\_LOG\_ENABLED} is set, CAMEL agents log complete rollout trajectories, making it straightforward to collect rollout trajectories for supervised finetuning (SFT) LLMs, which is a common training step before RL.

\subsubsection{Benchmarking} The framework natively integrates various established benchmarks compatible with \nolinkurl{ChatAgent}, the base agent class of our framework. This integration enables a streamlined evaluation pipeline through built-in methods for data acquisition, agent customization, and automated result generation. Supported benchmarks include \nolinkurl{APIBankBenchmark} \cite{api-bank} for tool-augmented LLMs, \nolinkurl{BrowseCompBenchmark}  \cite{browsecomp} for web-browsing assessment, and \nolinkurl{GAIABenchmark} \cite{mialon2023gaia} for evaluating augmented capabilities such as efficient prompting and search access.

\section{Interface}

CAMEL provides two primary entry points for system design: the \textit{Chat Agent} and the \textit{Workforce}. The \textit{Chat Agent} is the customizable base for single-agent entities, integrating core components like tools and memory to perform tasks. The \textit{Workforce} is a dynamic multi-agent engine that enables users to build and customize diverse multi-agent architectures, orchestrating specialized agents into tailored, task-oriented systems for complex workflows.

These interfaces offer future-proof abstractions for both human developers and autonomous agents. Supported by comprehensive type annotations, docstrings, and automated tests, the codebase remains highly interpretable, verifiable, and extensible. At the same time, the design balances automation and customizability: users can quickly instantiate agents with minimal configuration using sensible defaults, or fully customize behaviors and coordination strategies through extensive parameterization.

\begin{figure}[t]
    \centering

    \begin{subfigure}{0.44\textwidth}
        \centering
         \includegraphics[width=\linewidth]{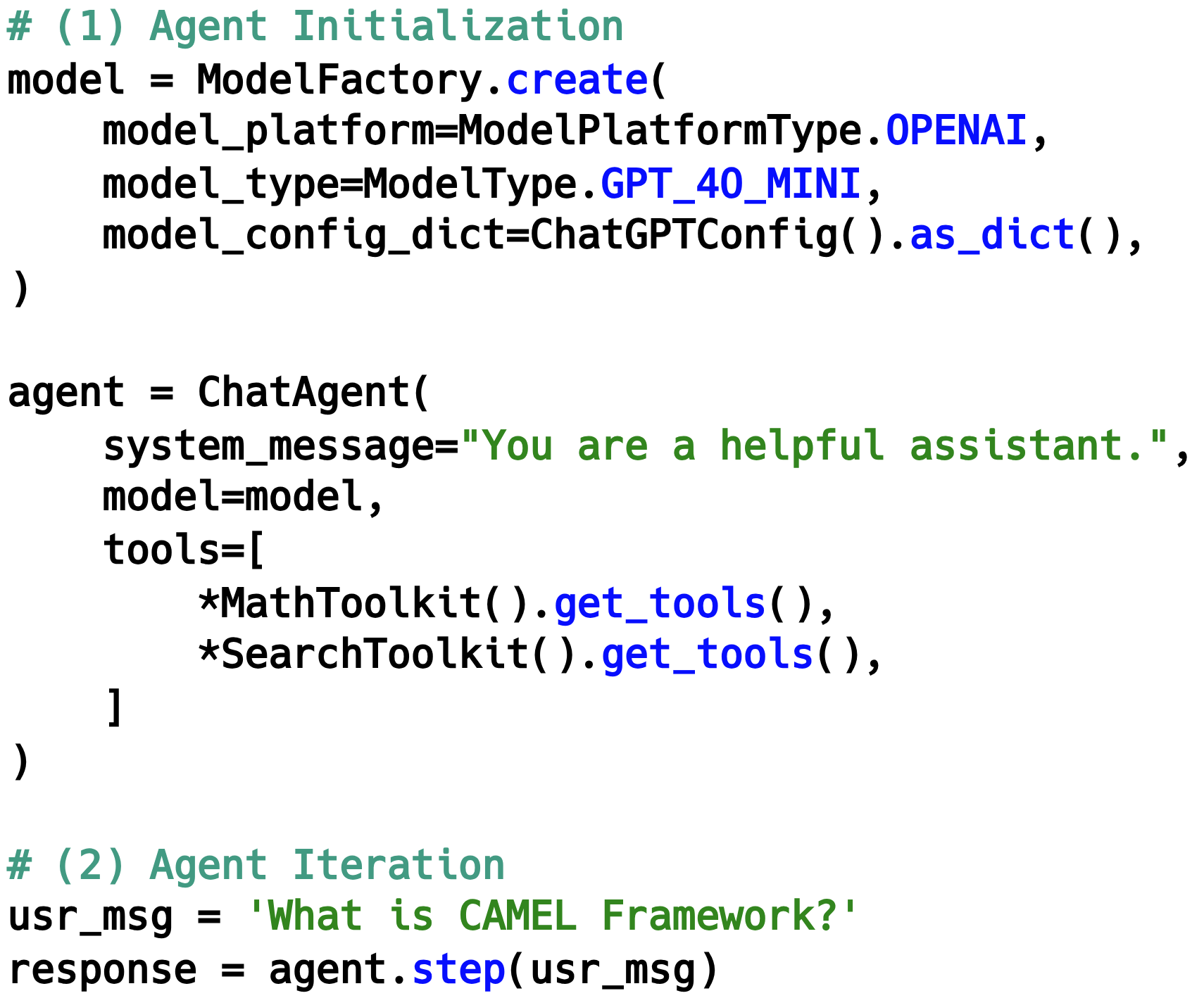}
        \caption{Chat Agent Interface}
        \label{fig:chat_agent_api}
    \end{subfigure}
    \hfill
    \begin{subfigure}{0.50\textwidth}
        \centering
        \includegraphics[width=\linewidth]{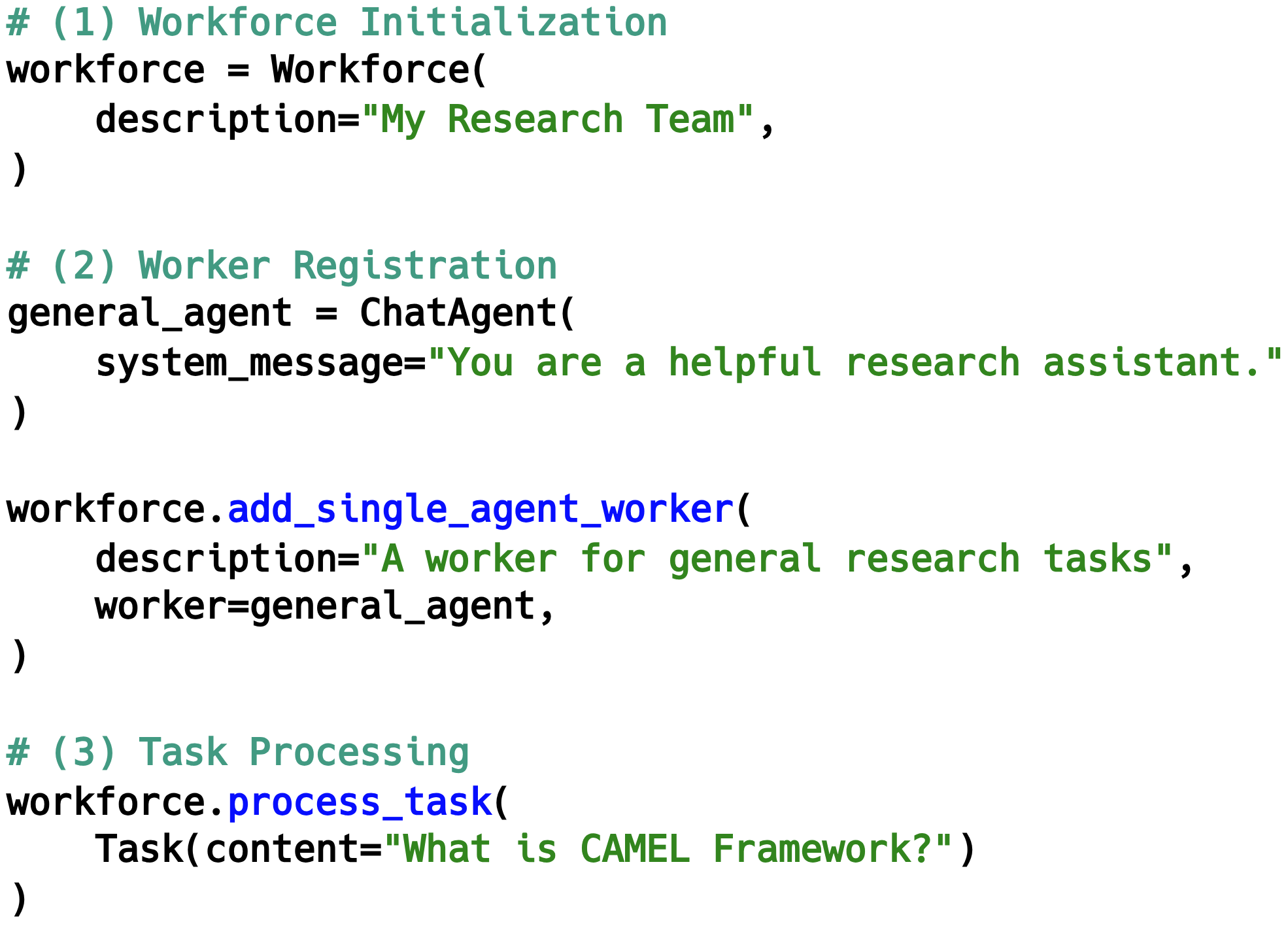}
        \caption{Workforce Interface}
        \label{fig:workforce_api}
    \end{subfigure}

    \caption{Minimalist API examples for the CAMEL framework.}
    \label{fig:api_implementation}
\end{figure}

\subsection{Chat Agent}

The Chat Agent structures single-agent interaction into two primary phases: initialization and iteration. This abstraction automates memory management, tool execution, and model inference, relieving users from manually coordinating these internal processes (Fig.~\ref{fig:api_implementation}).

\sloppy
\paragraph{Agent Initialization}
A \texttt{ChatAgent} is instantiated by configuring four core components: system message, model, tools, and memory.
The \texttt{system\_message} specifies the agent role.
The model is constructed via \texttt{ModelFactory} to support heterogeneous model platforms and types.
The \texttt{tools} interface accepts both CAMEL built-in toolkits and user-defined extensions, including custom python functions and MCP services.
The memory component supports multiple CAMEL-provided implementations, such as \texttt{ChatHistoryMemory} and \texttt{VectorDBMemory}.

The framework further exposes fine-grained configuration options, including scheduling strategy for multi-model execution, max iteration for bounding ReAct \citep{yao2022react} reasoning steps, stop event for termination signaling, and controls over token limits and message window size.

\paragraph{Agent Iteration}
Agent execution proceeds through highly automated iterative steps exposed via \texttt{agent.step} and \texttt{agent.astep}, which support synchronous and asynchronous execution, respectively.
These methods enable multi-round agent iterations with minimal user intervention.

During each iteration, the agent consumes the input user message, automatically retrieves relevant historical memory, incorporates available tool schemas, and issues a reasoning request to the underlying model.
Based on the model response, the agent invokes the selected tools, collects their execution results, and performs a subsequent model reasoning step to produce the final output.
The newly generated interaction is then appended to the agent memory for future iterations. The iteration interface also supports structured outputs via the \texttt{response\_format} parameter, facilitating deterministic content extraction.

\subsection{Workforce}
\label{sec:workforce}
The Workforce abstracts multi-agent management into three phases: workforce initialization, worker registration, and task processing. By automating decomposition and coordination, it leverages agent synergies while shielding users from the complexities of manual interaction management (Fig.~\ref{fig:api_implementation}).

\paragraph{Workforce Initialization}
A \texttt{Workforce} is instantiated with a description and a set of core agents, including a coordinator agent for task assignment, a task agent for task decomposition, and a new worker agent as a template for dynamically created workers.
If no agents are provided, default templates are automatically used to ensure the workforce operates with fully functional components. Additional parameters, such as share memory, provide fine-grained control over agent behavior, enabling configuration of properties like shared memory among workforce agents.

\paragraph{Worker Registration}
Workers can be registered to a workforce either as individual agents or as role-playing units.
An individual agent is registered as a single agent worker, which optionally uses an agent pool to reuse agent instances for efficiency.
A role-playing unit \cite{camel} consists of two collaborating chat agents (an assistant and a user) and is suitable for tasks requiring multiple perspectives, such as debate or brainstorming.

\paragraph{Task Processing}
A workforce executes tasks via \texttt{process\_task} and \texttt{process\_task\_async} for synchronous and asynchronous operation, respectively.
Given a user-provided task description, the task agent decomposes the task while the coordinator agent assigns subtasks to workers based on their capabilities.
Failed tasks can be retried, replanned, reassigned to other workers, or trigger the creation of new workers to ensure completion.
Subtask results are then aggregated into a final output, providing a simplified interface to the user while maintaining detailed execution logs.

\section{Benchmarks}\label{sec:benchmarks}

We evaluate \camel across a diverse set of benchmarks.

\subsection{PopQA Benchmark}
\paragraph{Motivation}

To validate CAMEL's modular retrieval stack and its ability to orchestrate agentic RAG pipelines for knowledge-intensive QA, we instantiate a multi-step workflow in a long-tail setting. We evaluate this system using PopQA \cite{mallen2023popqa}, as it focuses on factual queries about long-tail entities, a regime where parametric LLMs typically struggle and retrieval augmentation is particularly beneficial~\cite{mallen2023popqa}. Concretely, we break the QA process into four steps: query analysis, retrieval, answer generation, and evidence-based self-evaluation. Details are elaborated in the following sections.

\paragraph{Method}
We design a verify-and-retry workflow and implement it in CAMEL by orchestrating a \texttt{Workforce} in \texttt{PIPELINE} mode, where each role is instantiated as a \texttt{ChatAgent}. The pipeline initiates with a query analyst, which expands the question into a list of high-recall queries. The idea is to cast a wider net by including items such as nicknames, aliases, and related keywords. These queries are executed in parallel, and the results are aggregated using Reciprocal Rank Fusion (RRF)~\cite{cormack2009rrf}. To optimize the context window, we use a lightweight lexical reranker to filter the candidate documents based on token overlap with the original question, retaining only the most relevant snippets for answer generation.

Subsequently, an answer writer generates a concise response strictly constrained to the retrieved evidence. Instead of blindly trusting this output, we introduce an evidence judge, an LLM-as-a-Judge module, to assess whether the answer is explicitly supported by the contexts~\cite{zheng2023judge}. If the judge finds a claim that is not backed up by the evidence, it rejects the answer and triggers a self-correction loop. In this phase, the system formulates new search queries by combining the original question with the rejected answer. This helps it find contradictory information or missing details, so it can generate a better answer after the next retrieval.

\paragraph{Experiment Setting}
We evaluate our pipeline on PopQA~\cite{mallen2023popqa} with two backbone LLMs: \texttt{Qwen2.5-7B-Instruct} and \texttt{Qwen3-8B}~\cite{qwen2025qwen25}, using the same backbone across all agents within a run. For each instance, the initial question is expanded into five high-recall queries. We retrieve the top 20 passages for each query and aggregate these multi-path results using Reciprocal Rank Fusion (RRF, $k=60$)~\cite{cormack2009rrf}. We then apply a lightweight lexical reranker over the top-$50$ fused candidates and select the top-$6$ passages as context for answer generation. An Evidence Judge verifies whether the predicted answer is directly supported by any passage. If the answer is rejected, we perform one additional retry by issuing up to $4$ expanded queries and retrieving \texttt{top\_k=5} passages per query, followed by re-generation and re-judging. We report Exact Match (EM) using SQuAD-style normalization~\cite{rajpurkar2016squad}.

\paragraph{Results}
As shown in Table~\ref{tab:popqa_results}, parametric LLMs alone struggle on PopQA: Qwen2.5--7B-Instruct and Qwen3--8B achieve only $0.140$ and $0.173$ EM respectively under direct inference. Simply giving Qwen2.5--7B-Instruct access to information through a standard RAG baseline causes the score to jump to $0.392$, confirming that retrieval is essential for answering questions about long-tail entities~\cite{jin2025search}. Our multi-agent pipeline further improves this baseline to $0.403$; since the retrieval corpus and backbone LLM remain identical, the gain ($+0.011$) is directly attributable to the Workforce orchestration. When switching the backbone to Qwen3--8B, the same pipeline achieves $0.438$ EM without any modification to prompts or workflow, demonstrating that CAMEL's orchestration and retrieval framework improves the agent's factual grounding in knowledge-intensive scenarios~\cite{jin2025search}.

\begin{table}[htbp]
\caption{PopQA EM results. Baseline results under the Qwen2.5--7B-Instruct backbone are taken from~\cite{jin2025search}.}
\label{tab:popqa_results}
\centering
\small
\begin{tabular}{cccc}
\toprule
Method & Category & Extra training & PopQA EM \\
\midrule
\multicolumn{4}{c}{\textit{Qwen2.5--7B-Instruct}} \\
\midrule
Direct Inference   & No retrieval                    & --       & 0.140 \\
CoT                & No retrieval                    & --       & 0.054 \\
IRCoT              & Iterative retrieval             & --       & 0.301 \\
Search-o1          & Tool-augmented search agent     & --       & 0.131 \\
RAG                & Single-pass RAG                 & --       & 0.392 \\
SFT                & No retrieval                    & SFT      & 0.121 \\
R1-instruct        & No retrieval                    & RL       & 0.199 \\
Rejection Sampling & Tool-augmented search agent     & SFT (RS) & 0.380 \\
Search-R1-instruct & Tool-augmented search agent     & RL       & \underline{0.397} \\
\camel (ours)      & Multi-agent RAG                 & --       & \textbf{0.403} \\
\midrule
\multicolumn{4}{c}{\textit{Qwen3--8B}} \\
\midrule
Direct Inference   & No retrieval                    & --       & 0.173 \\
\camel (ours)      & Multi-agent RAG                 & --       & \textbf{0.438} \\
\bottomrule
\end{tabular}
\end{table}

\subsection{Web Search Benchmarks}
\paragraph{Motivation}
Web search is a core capability for agentic systems, enabling them to extend their context beyond local inputs and ground reasoning in real-world information. Many user queries inherently require retrieving external evidence for context enrichment, fact verification, and source attribution. As query complexity increases, strong performance increasingly depends on an agent's ability to iteratively search, browse, and synthesize information across multiple sources rather than relying on a single retrieval step.

To comprehensively evaluate these agentic web-search capabilities, we assess models across five recent and widely-used benchmarks that capture complementary aspects of factual retrieval, multi-step navigation, and deep search-driven information synthesis:
\begin{itemize}
    \item \textbf{SimpleQA-Verified} \citep{simpleqa-verified}: A curated variant of SimpleQA \citep{simpleqa} designed to reduce annotation noise and ambiguity, focusing on short-form factual question answering with high-confidence ground truth.
    \item \textbf{BrowseComp} \citep{browsecomp}: A benchmark of challenging questions that require long-horizon web browsing to locate hard-to-find information, emphasizing compositional reasoning across multiple webpages.
    \item \textbf{FRAMES} \citep{frames}: A retrieval-and-reasoning benchmark that tests an agent's ability to gather and reason over evidence distributed across multiple documents.
    \item \textbf{WebWalkerQA} \citep{webwalker}: A benchmark for goal-directed web exploration, where agents must plan and execute sequences of browsing actions to traverse deep link structures and extract target information.
    \item \textbf{X-Bench (DeepSearch)} \citep{xbench}: A search-oriented benchmark from the X-Bench AGI Tracking suite that evaluates agents' tool usage and information retrieval capabilities through curated deep search tasks, with an emphasis on iterative querying, evidence gathering, and synthesis.
\end{itemize}

\paragraph{Method}

We primarily leverage \texttt{Eigent}~\citep{eigent}, an open-source multi-agent workforce built upon the OWL project \citep{hu2025owl} within the \texttt{CAMEL} ecosystem. We isolate the search-agent component of \texttt{Eigent} and develop a specialized variant that exclusively relies on transparent, non-commercial tools (e.g., the Google Search API instead of Exa Search, which is a proprietary service). This variant, referred to as \texttt{Eigent-Search}, is fully implemented within \texttt{CAMEL}.

\texttt{Eigent-Search} operates as a fully autonomous agent without a pre-defined workflow, guided instead by high-level, suggestive operations specified in the system prompt. It is equipped with four primary toolkits: (1) a search toolkit based on the Google Search API; (2) a browsing toolkit with a Python-TypeScript hybrid design that exposes structured, AI-friendly webpage content; (3) a terminal toolkit that supports command-line utilities such as \texttt{curl} for additional retrieval and inspection; and (4) a note-taking toolkit that enables persistent self-reminders and intermediate information tracking during long-horizon search processes. \footnote{A reasoning-augmented variant of the \texttt{Eigent} search agent is explored in \citet{eigentsearchqplus}.}

\paragraph{Experimental Setting}
For all benchmarks described above, we experiment with four different models as the backend for \texttt{Eigent-Search}: \texttt{gpt-4.1-mini}, \texttt{gpt-4.1}, \texttt{gpt-5.1}, and \texttt{MiniMax-M2.5}. We choose to disable reasoning effort for \texttt{gpt-5.1} for a fairer comparison with \texttt{gpt-4.1-mini} and \texttt{gpt-4.1}.  The reasoning ability is turned on for \texttt{MiniMax-M2.5} by default. Since web search tasks often require deeper semantic understanding beyond surface-level string matching, we adopt the evaluation prompt templates specified in each benchmark's original setting and employ \texttt{gpt-4.1-2025-04-14} as the judge model (for the Frames benchmark, there is no official judge prompt to the best of our knowledge, so we reuse the judge template of the SimpleQA-Verified benchmark). We set the temperature of both the agent backend model and the judge model to zero to reduce result variance. To mitigate shortcut behaviors and unintended information leakage, we explicitly block access to websites known to host benchmark answers or curated solutions, including \texttt{huggingface.co}, \texttt{hf.co}, and \texttt{oxen.ai}. We note that fully standardizing leakage controls across prior work is difficult as different studies apply different degrees of web filtering and answer post-processing. Accordingly, we prioritize blocking the most common high-risk, answer-leaking sources.

We compare \texttt{Eigent-Search} against a diverse set of baselines following common evaluation practices in web search benchmarks. For fair and interpretable comparisons, we primarily consider strong base language models evaluated without external tools, and zero-shot agentic workflows that leverage search and browsing tools without task-specific training. We additionally include commercial search agents such as Exa when available; these systems are treated as black-box agents with no assumptions made about their training, data, or internal architectures, and are reported to contextualize real-world performance rather than as direct apples-to-apples comparisons. We refer to baseline results from prior work \citep{simpleqa-verified,webwalker,li2025websailor,lu2025deepdive} and the Exa-2.0 blog post.
All remaining results are obtained within \texttt{CAMEL}. Specifically, we include a set of \texttt{Search Only} ablations, where we equip \texttt{CAMEL}'s \texttt{ChatAgent} with only a search tool that is backed by the Google Search API. We hope this \texttt{Search Only} experiment serves as an extra baseline for web search agents.

\paragraph{Evaluation Metrics}
All benchmarks are evaluated using \textit{Accuracy}, defined as the proportion of questions judged as correctly answered by the corresponding LLM judges. For benchmarks that involve multi-class labels (e.g., \textit{Not-Attempted} category), we treat all non-correct outcomes as incorrect.

\begin{table}[h]
\centering
\footnotesize
\caption{Accuracy (\%) across five benchmarks: SimpleQA-Verified, BrowseComp, FRAMES, WebWalkerQA, and X-Bench (DeepSearch). For each backbone model, the best result among \texttt{Base}, \texttt{Search Only}, and \texttt{Eigent-Search} is shown in bold.}
\label{tab:web-search-results}
\setlength{\tabcolsep}{4pt}
\renewcommand{\arraystretch}{1.2}
\resizebox{\textwidth}{!}{%
\begin{tabular}{lccccc}
\toprule
\textbf{Method} & \textbf{SimpleQA-} & \textbf{BrowseComp} & \textbf{FRAMES} & \textbf{WebWalkerQA} & \textbf{XBench} \\
                & \textbf{Verified}  &                     &                 &                      & \textbf{(DeepSearch)} \\
\midrule
\multicolumn{6}{l}{\textbf{Base}} \\
GPT-4.1-mini                          & 17.8          & 1.5          & 44.9          & 5.4           & 14.0 \\
GPT-4o                                & 34.4          & 0.6          & 53.8          & 3.8           & 18.0 \\
GPT-4.1                               & 39.8          & 3.2          & 64.8          & 9.9           & 17.0 \\
GPT-5.1                               & 38.3          & --           & 57.0          & 10.7          & 19.0 \\
MiniMax-M2.5                          & 16.1          & --           & 42.4          & 16.1          & 25.0 \\
\midrule
\multicolumn{6}{l}{\textbf{Agentic}} \\
DeepDive (GPT-4o)                     & --            & 1.9          & --            & --            & 30.0 \\
Exa Auto                              & --            & --           & 51.3          & 37.8          & --   \\
Perplexity                            & --            & --           & 45.3          & 35.2          & --   \\
Brave                                 & --            & --           & 32.4          & 17.8          & --   \\
WebWalker (GPT-4o)                    & --            & --           & --            & 37.5          & --   \\
Search Only (GPT-4.1-mini)            & 63.7          & --           & 54.7          & 12.9          & 18.0 \\
Search Only (GPT-4.1)                 & 75.1          & --           & 67.9          & 16.9          & 20.0 \\
Search Only (GPT-5.1)                 & 83.6          & --           & 69.4          & 25.6          & 27.0 \\
Search Only (MiniMax-M2.5) & \textbf{95.5} & -- & \textbf{83.3} & 40.9 & \textbf{59.0} \\
Eigent-Search (GPT-4.1-mini) & \textbf{86.7} & \textbf{3.2} & \textbf{62.5} & \textbf{32.5} & \textbf{34.0} \\
Eigent-Search (GPT-4.1) & \textbf{89.0} & -- & \textbf{73.2} & \textbf{33.1} & \textbf{33.0} \\
Eigent-Search (GPT-5.1) & \textbf{93.4} & -- & \textbf{76.0} & \textbf{40.0} & \textbf{38.0} \\
Eigent-Search (MiniMax-M2.5) & 95.3 & -- & 79.2 & \textbf{53.7} & 57.0 \\
\bottomrule
\end{tabular}%
}
\end{table}

\begin{figure}[htbp]
\centering
\includegraphics[width=0.85\textwidth]{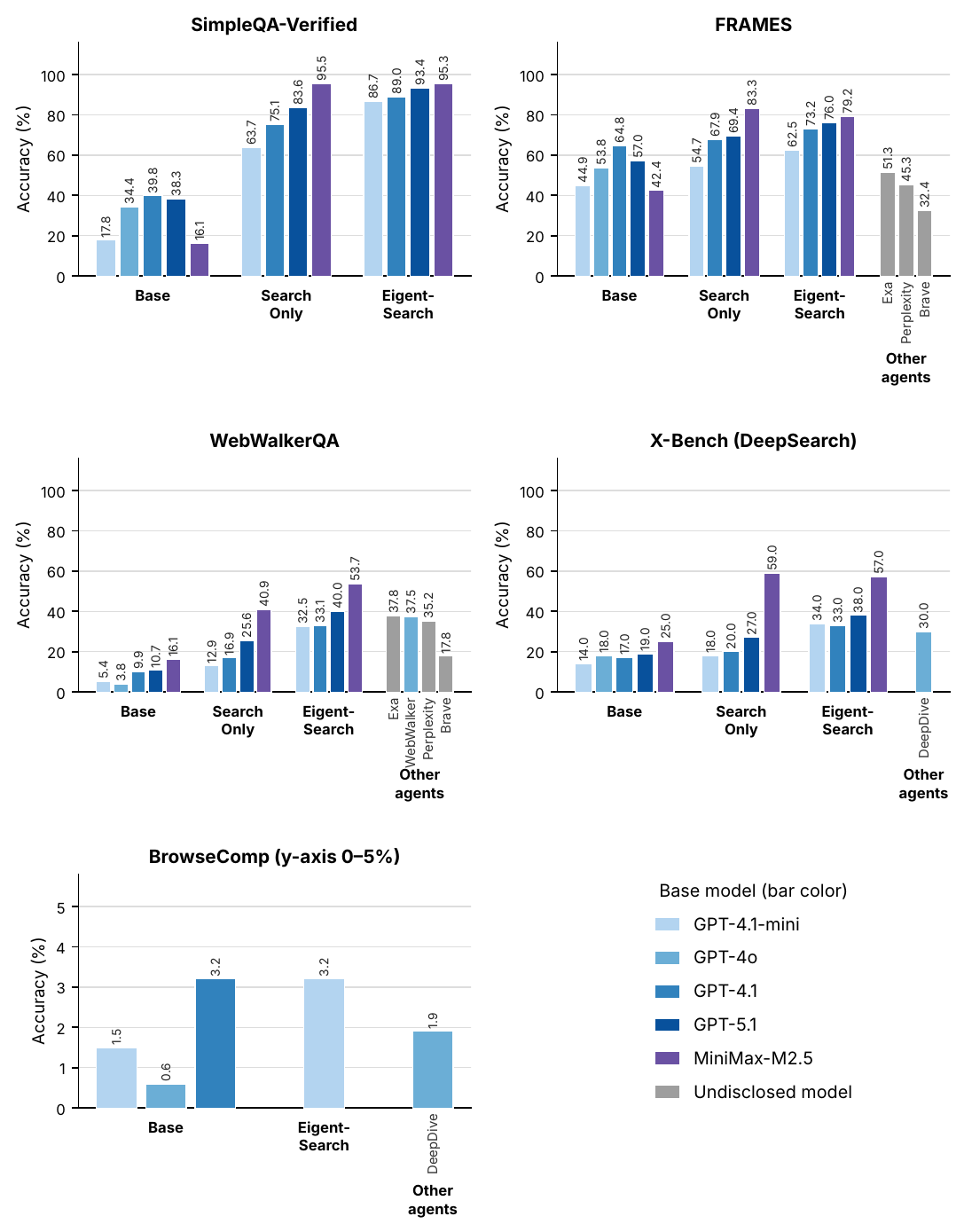}
\caption{Accuracy (\%) across five web-search benchmarks, organized by benchmark. Each panel compares the vanilla LLM baseline (\texttt{Base}), \texttt{Search Only}, and \texttt{Eigent-Search}. The \texttt{Base} group includes five models (GPT-4.1-mini, GPT-4o, GPT-4.1, GPT-5.1, and MiniMax-M2.5), while \texttt{Search Only} and \texttt{Eigent-Search} are evaluated on four backends (GPT-4.1-mini, GPT-4.1, GPT-5.1, and MiniMax-M2.5). Other agentic systems are shown in benchmark panels where their results are available; bar color indicates the underlying base model (shades of blue for GPT-family models, purple for MiniMax-M2.5, and grey for undisclosed models). The BrowseComp panel uses a 0--5\% y-axis, while all other panels use 0--100\%. Due to the high cost of the Google Search API on BrowseComp (which requires extensive long-horizon browsing), we only report BrowseComp results for GPT-4.1-mini.}
\label{fig:web-search-bars}
\end{figure}
\paragraph{Results}
Table~\ref{tab:web-search-results} and Figure~\ref{fig:web-search-bars} summarize results across five web-search benchmarks. As expected, equipping a \texttt{ChatAgent} with a search tool (\texttt{Search Only}) consistently outperforms the vanilla LLM baseline across all model backends, confirming the value of retrieval augmentation. \texttt{Eigent-Search}, which additionally leverages browsing, terminal, and note-taking toolkits, matches or further improves upon \texttt{Search Only} on the majority of benchmarks. On SimpleQA-Verified, \texttt{Eigent-Search} substantially outperforms \texttt{Search Only} for three of the four backends (e.g., 86.7\% vs.\ 63.7\% for GPT-4.1-mini) and remains comparable on MiniMax-M2.5 (95.3\% vs.\ 95.5\%). On FRAMES, \texttt{Eigent-Search} again exceeds \texttt{Search Only} for three backends and is behind on MiniMax-M2.5 (79.2\% vs.\ 83.3\%). On WebWalkerQA, \texttt{Eigent-Search} outperforms \texttt{Search Only} on all four backends (e.g., 40.0\% vs.\ 25.6\% for GPT-5.1), indicating that the additional toolkits are particularly beneficial on navigation-heavy tasks. On X-Bench (DeepSearch), \texttt{Eigent-Search} outperforms \texttt{Search Only} for GPT-4.1-mini, GPT-4.1, and GPT-5.1 (e.g., 38.0\% vs.\ 27.0\% for GPT-5.1), with comparable results on MiniMax-M2.5. We note that the cases where \texttt{Eigent-Search} does not exceed \texttt{Search Only} are concentrated on MiniMax-M2.5, which we attribute to the strong built-in reasoning capability of this model: its base performance already benefits substantially from search augmentation alone, leaving less room for the additional toolkits to contribute. On BrowseComp, the most challenging long-horizon benchmark, \texttt{Eigent-Search} (GPT-4.1-mini) doubles its corresponding baseline accuracy (3.2\% vs.\ 1.5\%); due to the high cost of the Google Search API for this benchmark (in our preliminary experiments, a single BrowseComp question can require more than 50 search calls without yielding the correct answer), we report BrowseComp results only for GPT-4.1-mini.

We additionally compare \texttt{Eigent-Search} (GPT-4.1-mini) against other agentic systems whose results are drawn from prior work~\citep{simpleqa-verified,webwalker,li2025websailor,lu2025deepdive} and the Exa-2.0 blog post \citep{bryk2025exa}. Notably, GPT-4.1-mini is the smallest GPT-family model in our evaluation, while these systems are built on GPT-4o or undisclosed (and likely stronger) base models. Despite this disadvantage, \texttt{Eigent-Search} achieves competitive or superior results. On FRAMES, it outperforms Exa Auto (62.5\% vs.\ 51.3\%), Perplexity (45.3\%), and Brave (32.4\%). On WebWalkerQA, it is slightly below Exa Auto (32.5\% vs.\ 37.8\%), WebWalker~\citep{webwalker} with GPT-4o (37.5\%), and Perplexity (35.2\%), and exceeds Brave (17.8\%). On BrowseComp, it surpasses DeepDive~\citep{lu2025deepdive} with GPT-4o (3.2\% vs.\ 1.9\%), and on X-Bench (DeepSearch) it exceeds DeepDive (34.0\% vs.\ 30.0\%). These results demonstrate that \texttt{CAMEL} enables the construction of effective web agents that rival or exceed commercial and research agentic systems, even when backed by a substantially smaller language model.

\begin{table}[h]
\centering
\caption{Analysis of failure patterns and infrastructure limitations of \texttt{Eigent-Search}.}
\label{tab:eigent-search-error-analysis}
\footnotesize
\begin{tabular}{l p{5cm} p{6cm}}
\toprule
\textbf{Error Type} & \textbf{Example Question} & \textbf{Detailed Explanation} \\
\midrule
\multirow{11}{2.5cm}{\centering  Result seen in search but the answer is still incorrect} & \textit{SimpleQA-Verified Q522}: Who replaced Carl Martin in the band Shai? Correct Answer: Erik Willis. Agent's Answer: Dwayne Jones and George Spencer III.& Agent visited an article containing "Erik Willis" but reported later band members instead, confusing multiple membership changes over time. \\
\cmidrule{2-3}
& \textit{Frames Q39}: The question contains multiple sub-questions. One of them is asking Simone Biles' middle name. Correct Answer: Arianne. Agent's Answer: Biles & Simone Biles' full name is Simone Arianne Biles Owens. The Agent uses her last name Biles in the final answer rather than the real middle name Arianne. \\
\midrule
\multirow{11}{2.5cm}{\centering Web browsing error} & {\bf Access denied error} such as \textit{WebwalkerQA Q147}, 2nd tool call. The browser tries to browse the Sony webpage but got a "You do not have permission to access this page" error.&  This website exists, but the browser is blocked by its anti-scraping mechanism. This is not a bug but an infrastructure limit. Fortunately, the agent will not give up if a single browsing attempt fails, but will continue searching.\\
\cmidrule{2-3}
& {\bf PDF read error} such as \textit{BrowseComp Q90}, 15th tool call. The url links to a PDF, but the agent returns an empty snapshot.& The browser is not able to read PDF files. Fortunately, the agent will not give up after seeing the empty snapshot.\\
\bottomrule
\end{tabular}
\end{table}

\paragraph{Error Analysis}

The failure modes of \texttt{Eigent-Search} can be broadly grouped into four categories (the analysis here is based on the result of \texttt{gpt-4.1-mini}):
(1) \textbf{Results never retrieved}, where no relevant evidence is surfaced during the search process;
(2) \textbf{Results retrieved but misled}, where correct evidence is observed but overridden by later conflicting information or incorrect aggregation;
(3) \textbf{Web browsing failures}, including cases where relevant URLs are identified but not successfully browsed or parsed due to access restrictions or rendering limitations;
and (4) \textbf{API-level failures}, such as model timeouts or content filtering.

Among these categories, we only provide concrete examples (see Table \ref{tab:eigent-search-error-analysis}) for cases (2) and (3).
Category (1) corresponds to runs in which the agent never reaches the correct evidence, making the underlying cause unobservable beyond the absence of retrieval.
Category (4) arises from external service constraints and is not attributable to the agent's reasoning or control policy.
Across all five search benchmarks, such API-related issues account for \textbf{less than 0.5\%} of total failures and are therefore excluded from our analysis.

\subsection{DeepResearch Bench}
\paragraph{Motivation}

Deep research represents a critical frontier for multi-agent AI systems, requiring agents to transcend isolated question answering and instead perform iterative information acquisition, multi-perspective synthesis, structured report composition, and rigorous citation management. Such capabilities are essential for real-world research scenarios, including academic literature surveys, market intelligence analysis, and policy investigations, where agents must reconcile conflicting evidence and produce coherent, professionally grounded reports.
The DeepResearch Bench~\citep{du2025deepresearch} offers a comprehensive evaluation framework tailored to these requirements. Its emphasis on coverage, synthesis quality, and citation fidelity makes it a particularly suitable testbed for assessing CAMEL's effectiveness as a multi-agent orchestration framework in complex, knowledge-intensive research settings.

\paragraph{Method}
We develop two implementations with increasing complexity to isolate and examine the impact of multi-agent orchestration on deep research tasks. This progressive design allows us to contrast a minimally coordinated baseline with a stateful, iterative workflow, thereby clarifying which research capabilities emerge from orchestration rather than from model capacity alone.

\textbf{Implementation 1: Sequential Single-Search Pipeline.}
This implementation establishes a simple, linear five-agent architecture to demonstrate basic sequential coordination. As a representative baseline, it reflects common practices in research assistant systems, where workflows are typically constrained to a single search pass with post-hoc citation integration, and lack iterative feedback or persistent state.

\begin{figure}[H]
  \centering
  \includegraphics[width=0.99\textwidth]{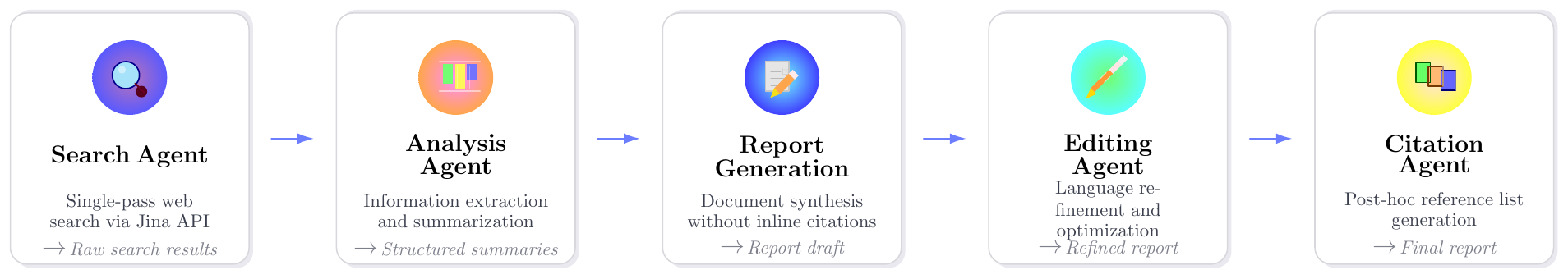}
  \caption{Sequential Single-Search Pipeline.}
  \label{fig:Implementation1}
  \vspace{-0.4cm}
\end{figure}

While this architecture introduces role specialization, enabling targeted prompt engineering for each subtask, it suffers from two critical limitations: (1) \textit{limited information coverage} due to single-search constraint, and (2) \textit{weak citation-content coupling} from post-hoc reference addition.

\textbf{Implementation 2: Iterative Multi-Search with Stateful Quality Control.}
To address these limitations, we hypothesize that deep research performance requires both iterative information acquisition and persistent cross-step memory. Accordingly, we leverage CAMEL's stateful agent capabilities to construct an iterative, self-improving workflow.
The core enhancement is the \texttt{ResearchContext} class, which maintains workflow state across multiple search-analysis-refinement cycles.

\begin{figure}[H]
  \centering
  \includegraphics[width=0.95\textwidth]{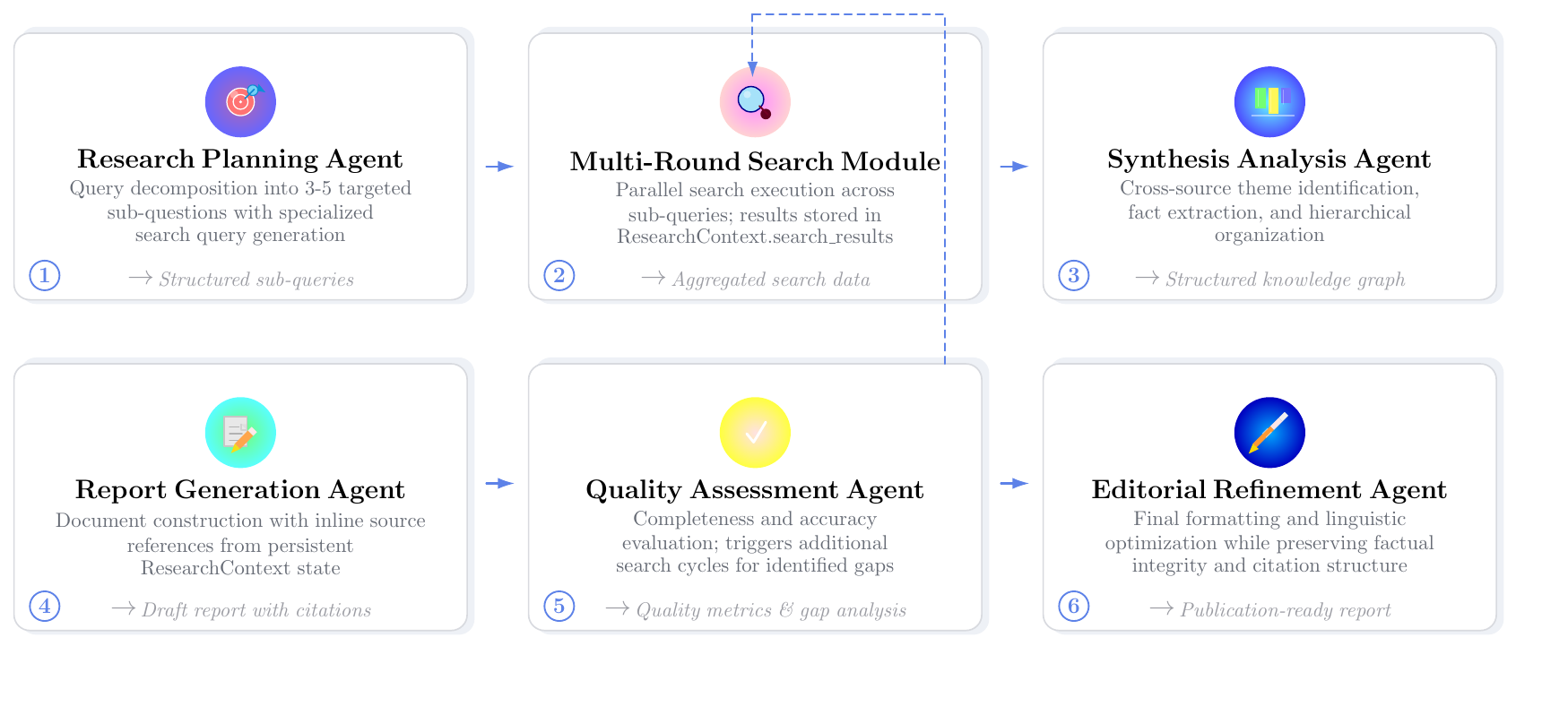}
  \vspace{-0.5cm}
  \caption{Iterative Multi-Search with Stateful Quality Control.}
  \label{fig:Implementation2}
  \vspace{-0.5cm}
\end{figure}

This design operationalizes deep research as an iterative reasoning process rather than a single-pass task, aligning the agentic workflow more closely with how human researchers gather evidence, refine hypotheses and ground claims.

\paragraph{Experiment Setting}
We evaluate CAMEL Iterative Multi-Search with Quality Control on the English subset of DeepResearch Bench, which consists of 50 complex research questions spanning 15 diverse domains. Each question requires multi-faceted analysis, synthesis of conflicting viewpoints, and structured reporting with proper citations.
All experiments use Jina API as the web search tool. We evaluate across four backbone models to assess generalization across different LLM capabilities: GPT-4.1, GPT-5.1, GPT-5-mini, and Claude-3.5-Sonnet. For each model, we generate reports for all 50 questions under identical configurations (temperature, max tokens, search parameters). Reports are evaluated using the official RACE (Research Assessment with Comprehensive Evaluation) scoring framework, with o3 serving as the judge model to ensure consistent, objective assessment across four dimensions.
The CAMEL Iterative Multi-Search with Quality Control architecture uses 6+ agent calls (with optional iterative search), targeting 3-5 sub-queries per research question. All experiments run with a temperature of 0.7 for generation diversity.

\begin{figure}[H]
\centering
\small

\noindent\colorbox{blue!12}{\parbox{0.95\columnwidth}{
\textbf{Task \#51 (Finance \& Business):} Analyze Japan's elderly population (2020--2050) and consumption potential across clothing, food, housing, and transportation. Produce a market size analysis report.
}}

\vspace{0.15cm}

\noindent\colorbox{green!15}{\parbox{0.95\columnwidth}{
\textbf{GPT-5.1 Output} \hfill \textcolor{green!50!black}{\textbf{RACE: 0.4351} | 6 Sources | 7 Sections}
}}

\vspace{0.2cm}

\noindent\fbox{\parbox{0.95\columnwidth}{
\scriptsize

\colorbox{gray!10}{\parbox{0.92\columnwidth}{
\textbf{Executive Summary}\\[0.05cm]
\textit{Japan's demographic landscape and market overview}
}}

Population aged 65+ stabilizes at 30--38M (33--36\% share) through 2050; 75+ segment grows from 18M to 22M+ by 2040 [S1,S6]. Elderly households represent 40\% of all households (22.7M), with increasing solo/couple-only living [S3]. Large asset disparities create dual market structure [S3]. Digital adoption accelerating: 60+ internet use +7.5--10.8pp (2020--2023) [S4].

\vspace{0.25cm}

\textbf{1. Demographic Outlook 2020--2050}

\hspace{0.3cm}\textit{1.1 Total Population Trends}
\hspace{0.5cm}Peak 128M (2008) $\rightarrow$ 125--126M (2020) $\rightarrow$ 107M (2040) $\rightarrow$ 97M (2050) [S1,S6]

\hspace{0.3cm}\textit{1.2 Elderly Population (65+)}
\hspace{0.5cm}Remains 30--38M; share increases from 28--29\% to 33--36\% [S1,S6]

\hspace{0.3cm}\textit{1.3 Super-Elderly Population (75+)}
\hspace{0.5cm}18--19M (2020) $\rightarrow$ 22M+ (2040), driving healthcare demand [S1,S6]

\vspace{0.2cm}

\textbf{2. Consumption Patterns by Category}

\hspace{0.3cm}\textit{2.1 Food \& Beverages}
\hspace{0.5cm}Largest budget share; ready-to-eat, health products, delivery growth [S2]

\hspace{0.3cm}\textit{2.2 Housing \& Living}
\hspace{0.5cm}Barrier-free renovations, senior housing, residential services [S3]

\hspace{0.3cm}\textit{2.3 Transportation \& Mobility}
\hspace{0.5cm}Shift to mobility services, senior travel packages [S2]

\hspace{0.3cm}\textit{2.4 Clothing \& Personal Items}
\hspace{0.5cm}Functional clothing, comfort-oriented products

\vspace{0.2cm}

\textbf{3. Healthcare \& Wellness Market} \textit{(Primary growth driver)}

\textbf{4. Digital Transformation \& E-commerce} \textit{(Emerging opportunity)}

\textbf{5. Market Segmentation Strategy} \textit{(Asset-rich vs.\ asset-poor)}

\textbf{6. Regional Variations \& Urban-Rural Divide}

\textbf{7. Market Size Projections \& Investment Opportunities}

\vspace{0.15cm}

\colorbox{blue!8}{\parbox{0.92\columnwidth}{
\textit{\textcolor{blue!50!black}{Complete report contains 7 sections, 25 subsections, quantitative frameworks, and source-backed projections}}
}}
}}
\caption{GPT-5.1 generated report structure for Task \#51.}
\label{fig:deepresearch_case_study}
\end{figure}

\paragraph{Evaluation Metric} The primary evaluation metric is the \textbf{RACE Overall Score}, which aggregates performance across four dimensions. Each dimension is scored on a normalized [0,1] scale by an LLM judge (openai o3 ~\citep{openai_o3}) that performs pairwise comparisons against reference gold-standard reports. The Overall Score is computed as the weighted average. We report mean scores across all 50 questions for each model-architecture combination.
\vspace{-0.2cm}

\begin{table}[H]
\centering
\scriptsize
\caption{Evaluation Metrics for Report Scoring}
\label{tab:evaluation_metrics}
\begin{tabularx}{\textwidth}{cX}
\toprule
\textbf{Dimension} & \textbf{Description} \\
\midrule
Comprehensiveness & Breadth and depth of coverage across all relevant aspects of the research question. \\
\addlinespace
Insight & Synthesis quality, pattern identification, critical analysis of conflicting evidence, and actionable conclusions beyond surface-level summarization. \\
\addlinespace
Instruction Following & Adherence to explicit constraints and implicit task expectations in structure, format, and tone. \\
\addlinespace
Readability & Logical organization, clarity of expression, and accessibility to non-expert audiences. \\
\bottomrule
\end{tabularx}
\end{table}
\vspace{-0.2cm}

\paragraph{Results}
Table~\ref{tab:deepresearch_results} presents the performance results of the CAMEL Iterative Multi-Search with Quality Control architecture across four backbone models on the DeepResearch Bench English subset, which includes 50 complex research questions. The experimental results validate CAMEL's design as an effective orchestration framework in deep research, demonstrating significant improvements in performance, particularly in Comprehensiveness and Insight. CAMEL's structured workflows enhance LLM reasoning capabilities while maintaining stable Readability scores, ensuring that complex information is handled coherently. These results highlight CAMEL's ability to adapt across different models, proving its value as a general orchestration layer.

\begin{table}[H]
\centering
\footnotesize
\caption{Model Performance Comparison Across Different Metrics}
\label{tab:deepresearch_results}
\begin{tabular}{lccccc}
\toprule
\textbf{Model} & \textbf{Comprehensiveness} & \textbf{Insight} & \textbf{Instruction Following} & \textbf{Readability} & \textbf{Overall Score}  \\
\midrule
\multicolumn{6}{l}{\textbf{Implementation 1: Sequential Single-Search Pipeline}} \\
\midrule
claude-3.5-sonnet & 0.3661 & 0.3648 & 0.4265 & 0.4690 & 0.3962 \\
gpt-4.1 & 0.3744 & 0.3702 & 0.4266 & \textbf{0.4691} & 0.3994  \\
gpt-5.1 & 0.3829 & 0.3745 & 0.4340 & 0.4635 & 0.4038 \\
gpt-5-mini & \textbf{0.4182} & \textbf{0.4085} & \textbf{0.4456} & 0.4655 & \textbf{0.4285} \\
\midrule
\multicolumn{6}{l}{\textbf{Implementation 2: Iterative Multi-Search with Stateful Quality Control}} \\
\midrule
claude-3.5-sonnet & 0.3811 & 0.3775 & 0.4301 & 0.4705 & 0.4050  \\
gpt-4.1 & 0.4142 & 0.4102 & 0.4442 & 0.4709 & 0.4277  \\
gpt-5.1 & \textbf{0.4245} & \textbf{0.4197} & \textbf{0.4465} & \textbf{0.4761} & \textbf{0.4351}  \\
gpt-5-mini & 0.4179 & 0.4126 & 0.4446 & 0.4743 & 0.4303 \\
\bottomrule
\end{tabular}%
\end{table}

\subsection{RoboTwin2.0 Benchmark}
\paragraph{Motivation}

To demonstrate the CAMEL framework's efficacy in bridging high-level reasoning with low-level execution via toolkit integration, we instantiate an automated robotic manipulation agent as a representative case study. Robotic manipulation serves as an ideal testbed for validating CAMEL, as it demands seamless coordination between perception, strategic reasoning, and motor control. Beyond a mere application example, this experiment offers a systematic evaluation of CAMEL's capacity to empower VLMs in solving embodied tasks through structured tool usage, notably without the need for additional training.

\paragraph{Method}
Inspired by works building training-free manipulation agents via prompt engineering and in-context learning~\cite{code-as-policy,embodiedbench}, we constructed a single-agent system using CAMEL's toolkit support to encapsulate robotic perception and control capabilities. The agent operates through a prompt-based approach where task descriptions and available tools are specified in the system prompt, enabling autonomous tool invocation during reasoning. Our toolkit consists of three functional sets: perception tools (\texttt{get\_camera\_image}, \texttt{get\_robot\_state}), foundation model interfaces (\texttt{call\_graspnet}, \texttt{select\_nearest\_grasp}), and motion control primitives such as \texttt{move\_pose\_delta}, \texttt{move\_pose\_absolute}, and \texttt{grasp\_at\_pose}. This design demonstrates CAMEL's toolkit-based modularity and statefulness principles, bridging high-level reasoning with physical execution.

\begin{figure*}[h]
\centering
\includegraphics[width=\textwidth]{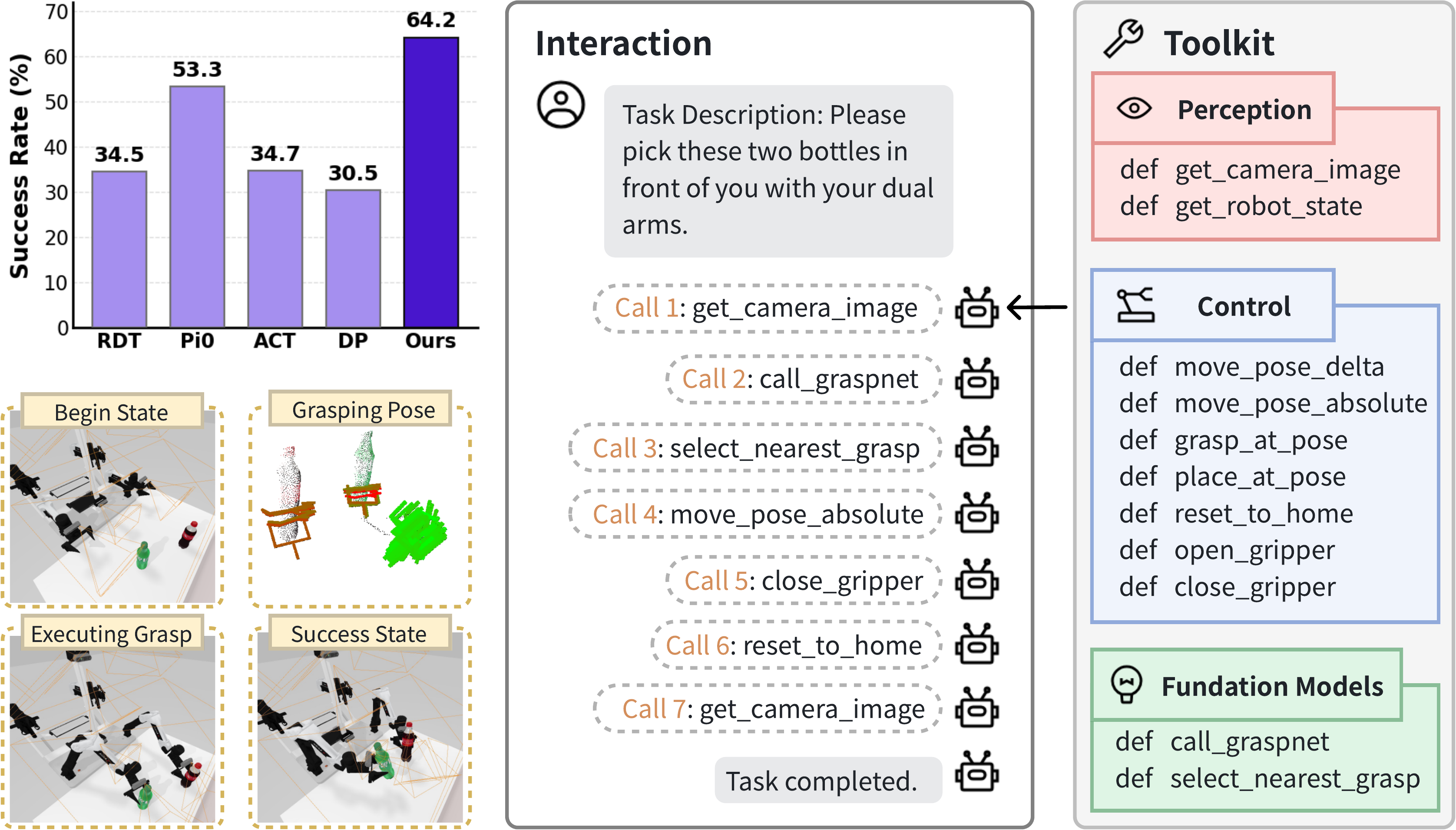}
\caption{
CAMEL-based robotic manipulation agent evaluated on the RoboTwin2.0 benchmark.
\textbf{Right:} CAMEL encapsulates robotic perception, motion control, and grasp
planning into a unified toolkit, enabling Vision-Language Models to interact with
the physical environment through structured and stateful tool interfaces.
\textbf{Center:} Given a natural language task instruction, the agent performs
step-by-step reasoning and autonomously invokes perception and control tools in a
closed-loop manner, forming an explicit interaction trace rather than a monolithic
end-to-end policy.
\textbf{Left:} Quantitative results show that the CAMEL agent achieves highest task
success rates, while qualitative rollouts illustrate a complete dual-arm
manipulation episode from initial observation to successful task completion.
}
\label{fig:application_robotics_robotwin}
\end{figure*}
\paragraph{Experiment Setting}
We evaluate our agent on the RoboTwin2.0 benchmark~\cite{robotwin,robotwin2}, a table-top dual-arm robotic manipulation platform. Our agent employs GPT-4o as the central VLM to perform high-level reasoning and orchestrate tool invocations. We validate our approach on six distinct tasks: \textit{Adjust Bottle}, \textit{Pick Diverse Bottles}, \textit{Pick Dual Bottles}, \textit{Place A2B Left}, \textit{Place A2B Right}, and \textit{Place Container Plate}. Following the benchmark protocol, we conduct 50 evaluation episodes per task and compare our method against four representative baselines spanning task-specific imitation learning and recent robot foundation models. Specifically, we include ACT~\cite{act} for its transformer-based action chunking approach to fine-grained bimanual manipulation; DP~\cite{diffusion_policy} as a strong diffusion-based visuomotor policy capable of modeling multimodal action distributions; RDT~\cite{rdt}, a large-scale diffusion foundation model tailored to bimanual manipulation; and $\pi_0$~\cite{pi0}, a generalist vision-language-action model that combines pretrained vision-language knowledge with flow-matching-based action generation. Together, these methods cover complementary policy architectures and learning paradigms, enabling a comprehensive comparison with both established task-specific policies and recent large-scale generalist models. Success rates are recorded for each task to ensure consistency and reproducibility with the RoboTwin2.0 evaluation setup.

\begin{table*}[h]
\centering
\caption{Task success rate (\%) on all six tasks. Best results are highlighted in bold.}
\label{tab:robotwin_results}

\begin{tabular}{lcccccc}
\toprule
Task & RDT & Pi0 & ACT & DP & Ours \\
\midrule
Adjust Bottle          & 81 & 90 & \textbf{97} & \textbf{97} & 93 \\
Pick Diverse Bottles   & 2 & 27 & 7 & 6 & \textbf{50} \\
Pick Dual Bottles      & 42 & 57 & 31 & 24 & \textbf{66} \\
Place A2B Left         & 3 & 31 & 1 & 2 & \textbf{40} \\
Place A2B Right        & 1 & 27 & 0 & 13 & \textbf{43} \\
Place Container Plate  & 78 & 88 & 72 & 41 & \textbf{93} \\
\bottomrule
\end{tabular}%
\end{table*}

\paragraph{Results}

Table~\ref{tab:robotwin_results} reports the task success rates. While learning-based baselines like ACT and DP excel in simpler tasks, our method achieves superior performance in most tasks. This gap highlights a key limitation of end-to-end paradigms: their performance is strictly constrained by the distributional coverage of training data, often suffering from significant distribution shifts during testing. In contrast, our CAMEL agent bypasses these data limits by leveraging specialized tools for perception and execution. This modularity allows developers to incrementally strengthen the agent's capabilities by simply encapsulating more powerful tools without costly retraining. Ultimately, these results demonstrate that CAMEL provides a highly efficient framework for building toolkit-based agents, enabling VLMs to master multi-step manipulation through seamless tool integration.

\FloatBarrier

\subsection{$\tau^2$-Bench}
\paragraph{Motivation} To demonstrate that CAMEL can support realistic, tool-augmented multi-agent evaluations, we reproduce the $\tau^2$-bench~\cite{tau2bench} within CAMEL as a representative benchmark. $\tau^2$-bench captures customer-service workflows in airline, retail, and telecom domains, where an assistant must coordinate with a user and a stateful environment through multi-step tool use and policy reasoning. Reproducing $\tau^2$-bench in CAMEL allows us to validate that the framework can host this full agent-user-environment loop end-to-end.

\paragraph{Method} We construct a two-role multi-agent workflow in CAMEL that mirrors the original $\tau^2$-bench design. We instantiate an assistant ChatAgent to solve the task (e.g., modifying flights, returning orders). A user simulator, also a ChatAgent, forwards the conversation from the customer side following $\tau^2$-bench's scenario instructions. The tools, databases, and policies are imported directly from $\tau^2$-bench. Each $\tau^2$ tool exposes an OpenAI-style schema, which we register as a CAMEL external tool; our adapters then translate between CAMEL tool calls and $\tau^2$ \texttt{ToolCall} objects. The $\tau^2$ orchestrator remains in charge of routing messages and executing tool calls, while CAMEL's agents maintain conversational state, tool usage logs, and system prompts.

\paragraph{Experiment Setting} To compare the $\tau^2$-bench reproduction based on CAMEL framework with the original benchmark, we evaluate three models: GPT-4.1, GPT-4.1-mini, and GPT-5. For all settings, the user simulator is configured as GPT-4.1. Each model is run with num\_trials = 4 per task so that we can compute $\mathrm{Pass}^k$ and directly compare to $\tau^2$-bench's multi-trial setting. We set max\_steps = 60 and max\_errors = 5 for all runs.

\paragraph{Evaluation Metric} Following $\tau^2$-bench, we report $\mathrm{Pass}^k$ for $k \in \{1,2,3,4\}$. For each task, $\mathrm{Pass}^k$ estimates the probability that all $k$ trials are successful. Given four runs per task, it is estimated as $\binom{c_i}{k}/\binom{4}{k}$, where $c_i$ is the number of successful runs for task $i$, and then averaged across tasks.

\paragraph{Results}
Compared to the original $\tau^2$-bench results, the CAMEL-based reproduction achieves comparable or higher performance overall. For GPT-4.1-mini, CAMEL yields consistently higher $\mathrm{Pass}^k$ scores in both retail and airline (for example, $\mathrm{Pass}^4$ increases from 36.9\% to 42.1\%). For GPT-4.1, the CAMEL results remain close to the original but still exhibit a clear gain on the retail domain, where $\mathrm{Pass}^4$ rises from 52.3\% to 58.8\%. For GPT-5, the airline results from CAMEL and the original implementation are almost identical, while in the retail domain, CAMEL shows a noticeable improvement, particularly at $\mathrm{Pass}^4$. These experiments demonstrate CAMEL's effectiveness in constructing multi-agent systems for realistic, tool-augmented workflows.
\begin{table}[th]
  \centering
  \footnotesize
  \caption{$\mathrm{Pass}^k$ success rates (\%) on $\tau^2$-bench.}
  \label{tab:model_passk_tau}
  \setlength{\tabcolsep}{3pt}

  \begin{tabular}{c cccc cccc}
    \toprule
    \textbf{Model} & \multicolumn{4}{c}{\textbf{$\tau^2$-retail}} & \multicolumn{4}{c}{\textbf{$\tau^2$-airline}} \\
    \cmidrule(lr){2-5} \cmidrule(lr){6-9}
    & \textbf{$\mathrm{Pass}^1$} & \textbf{$\mathrm{Pass}^2$} & \textbf{$\mathrm{Pass}^3$} & \textbf{$\mathrm{Pass}^4$}
    & \textbf{$\mathrm{Pass}^1$} & \textbf{$\mathrm{Pass}^2$} & \textbf{$\mathrm{Pass}^3$} & \textbf{$\mathrm{Pass}^4$} \\
    \midrule
    GPT-4.1-mini (original)
      & 61.40\% & 49.80\% & 42.30\% & 36.90\%
      & 48.70\% & 38.90\% & 32.10\% & 27.80\% \\
    GPT-4.1-mini(CAMEL)
      & 65.57\% & 54.09\% & 47.15\% & 42.11\%
      & 51.50\% & 39.00\% & 33.00\% & 28.00\% \\
    \midrule
    GPT-4.1 (original)
      & 74.00\% & 64.20\% & 58.10\% & 52.30\%
      & 56.00\% & 47.80\% & 42.40\% & 38.10\% \\
    GPT-4.1 (CAMEL)
      & 75.22\% & 66.67\% & 61.84\% & 58.77\%
      & 59.00\% & 49.00\% & 43.50\% & 40.00\% \\
    \midrule
    GPT-5 (original)
      & 81.60\% & 71.80\% & 64.70\% & 58.80\%
      & 62.50\% & 55.30\% & 51.00\% & 48.00\% \\
    GPT-5 (CAMEL)
      & 83.33\% & 76.02\% & 70.61\% & 66.67\%
      & 61.50\% & 54.33\% & 49.50\% & 48.00\% \\
    \bottomrule
  \end{tabular}
\end{table}

\subsection{Terminal Bench}
\paragraph{Motivation}
Terminal-based interaction offers a powerful and efficient interface for LLM agents to perform tasks such as system operation, coding, and file searching. Its versatility, however, also introduces significant evaluation challenges, as the exploration space and the breadth and complexity of terminal tasks extend far beyond those of conventional coding agents. Terminal Bench \cite{tbench_2025} provides an evaluation platform that tests agents on diverse terminal tasks, including system operation, coding, and file searching.

\paragraph{Method}
We integrate Terminal Bench with CAMEL by connecting CAMEL's ChatAgent to Terminal Bench task environments through the TerminalToolkit with a Docker backend. This integration allows the agent to interact with isolated task environments while leveraging CAMEL's tool-based execution and planning capabilities. Specifically, the TerminalToolkit provides two important capabilities. (1) Controlled Command Execution: agents must be able to combine one-off short commands with long-running processes in the background without blockage. The TerminalToolkit therefore supports blocking and non-blocking execution, enabling agents to run both short commands and long-running jobs. (2) Interaction with Running Processes: many real-world terminal tasks involve programs that require sequential input or produce output over time. The TerminalToolkit exposes explicit controls for inspecting and interacting with these sessions. Additionally, we integrate the NoteTakingToolkit to support planning and structured memory during task execution.

To validate the scaling of environments, we synthesized environments with an end-to-end pipeline from collecting seed Q\&A to task generation. Experiments are performed with RL training on the synthesized dataset. Specifically, each RL environment is composed of a Docker container as the agent runtime, a task instruction, and unit tests to verify the environment state after task completion. Qwen3-8B was chosen as the base model for GRPO training. For comparison, a subset of 400 environments and the full dataset with 1376 tasks were used to train the base model to convergence, respectively. The trained models were later evaluated on the Terminal Bench 1.0 dataset with 241 tasks in total and compared with the base model.

\paragraph{Experimental Setting}
For benchmark evaluation, we use a CAMEL ChatAgent integrated with TerminalToolkit and NoteTakingToolkit to execute tasks following the official benchmarking requirements of Terminal Bench \cite{tbench_2025}. We evaluate this configuration on Terminal Bench 2.0 using Claude Sonnet 4.5. For the environment-scaling study, we evaluate the base and RL-trained Qwen3-8B models on Terminal Bench 1.0.

\paragraph{Results}
Table \ref{tab:tbench_results} presents the evaluation results on Terminal Bench 2.0 using Claude Sonnet 4.5. The agent integrated with CAMEL achieves a $46.5\%$ success rate across 89 real-world terminal tasks, outperforming the compared agents under the same model setting.

Table \ref{tab:qwen_results} presents the scaling results on Terminal Bench 1.0 for Qwen3-8B. Pass@16 increases from $2.9\%$ for the base model to $4.9\%$ after RL training on 400 environments and further to $11\%$ after training on 1376 environments, indicating improved performance as the number of training environments increases.

\begin{table}[t]
\centering
\caption{Performance comparison of different agents using Claude Sonnet 4.5. The metric is accuracy with standard deviation.}
\label{tab:tbench_results}
\begin{tabular}{l l l c}
\toprule
\textbf{Agent} & \textbf{Model} & \textbf{Agent Org} & \textbf{Accuracy} \\
\midrule
CAMEL-AI        & Claude Sonnet 4.5 & Ours            & $46.5\% \pm 2.4$ \\
Goose           & Claude Sonnet 4.5 & Block           & $43.1\% \pm 2.6$ \\
Terminus 2      & Claude Sonnet 4.5 & Terminal Bench  & $42.8\% \pm 2.8$ \\
OpenHands       & Claude Sonnet 4.5 & OpenHands       & $42.6\% \pm 2.8$ \\
Mini-SWE-Agent  & Claude Sonnet 4.5 & Princeton       & $42.5\% \pm 2.8$ \\
Claude Code     & Claude Sonnet 4.5 & Anthropic       & $40.1\% \pm 2.9$ \\
\bottomrule
\end{tabular}%
\end{table}

\begin{table}[t]
\centering
\caption{Terminal Bench Pass@16 results for CAMEL-based integration.}
\label{tab:qwen_results}
\begin{tabularx}{\linewidth}{l *{3}{>{\centering\arraybackslash}X}}
\toprule
 & \textbf{Qwen3-8B (non-thinking)} & \textbf{RL trained (400 envs)} & \textbf{RL trained (1376 envs)} \\
\midrule
\textbf{Terminal Bench 1.0} & $2.9\%$ & $4.9\%$ & $11\%$ \\
\bottomrule
\end{tabularx}
\end{table}

\subsection{GAIA Benchmark}\label{appendix:gaia}
\paragraph{Motivation.} One of the CAMEL framework's ultimate goals is to facilitate the creation of autonomous agents capable of navigating complex,
open-ended real-world tasks.
While early communicative agents focused on role-playing~\citep{metagpt} and conversation~\citep{sun2023corex},
a general assistant must bridge the gap between high-level intent and low-level digital execution across diverse domains like web browsing, software operation, and data analysis.
Building such an assistant within the CAMEL ecosystem requires addressing the challenge of domain-specific rigidity.
By leveraging CAMEL's modular nature, we introduce the Optimized Workforce Learning (OWL) paradigm, built atop the CAMEL ecosystem. GAIA (General AI Assistants) benchmark~\citep{mialon2023gaia} evaluates AI assistants on real-world questions that people find straightforward but AI systems often struggle to answer. A single question may require the assistant to browse the web, inspect a document, and combine information from several sources.

\paragraph{Methodology.}
The core of our approach is the \nolinkurl{Workforce} architecture, optimized via the (OWL) \citep{hu2025owl} training strategy.
As an evolutionary extension of the CAMEL multi-agent paradigm,
\nolinkurl{Workforce} organizes agents into a hierarchical structure that mirrors professional organizational workflows:

\begin{itemize}
    \item Planner: At the top of the framework sits the Planner module. Utilizing the OWL strategy, we focus the model's learning capacity on domain-agnostic task decomposition. By fine-tuning this ``brain'',
    the Planner learns to break down sophisticated user intents into logical, executable sub-tasks, ensuring robust performance even in unseen environments.
    \item Coordinator: Following the CAMEL philosophy of collaborative intelligence, the Coordinator manages the inter-dependencies between sub-tasks.
    It facilitates communication between the Planner and the execution layer, ensuring that the state is synchronized across the multi-agent system.
    \item Worker: This embodies the ``role-specific expertise'' central to CAMEL,
    instantiated as heterogeneous ChatAgent objects.
    Rather than employing a single monolithic agent, we hold a series of heterogeneous Workers, each tailored for a specific environmental interface or scenario (\nolinkurl{e.g.}, GUI, Coding) and different observations (\nolinkurl{e.g.}, SoM).
\end{itemize}

\paragraph{Task-Graph Configuration.}
At runtime, \nolinkurl{Workforce} instantiates each GAIA query as a directed task graph with three fixed control nodes: \nolinkurl{Planner} (task agent),  \nolinkurl{Coordinator}, and \nolinkurl{Answerer} along with a pool of three heterogeneous \nolinkurl{Worker} nodes specialized for (i) web browsing, (ii) reasoning \& coding, and (iii) document processing. The Planner decomposes the query into an ordered list of sub-tasks (typically 5-10), each dispatched by the Coordinator to the most suitable Worker and solved within a budget of at most 15 reasoning/tool-use steps before control is returned. The largest realized task graph therefore comprises 6 fixed control + worker nodes plus 5--10 dynamic sub-task nodes (up to $\sim$16 nodes overall), large enough to capture realistic multi-step assistant workflows while keeping coordination tractable.

\begin{table}[ht]
\caption{Performance comparison of agent frameworks on GAIA validation set under different settings.}
\label{tab:gaia}
\centering
\small
\setlength{\tabcolsep}{6pt}
\renewcommand{\arraystretch}{1.2}
\resizebox{0.8\textwidth}{!}{
\begin{tabular}{c c c c c c}
\toprule
\textbf{Agent Name} & \textbf{Base Model} & \textbf{Level 1} & \textbf{Level 2} & \textbf{Level 3} & \textbf{Average} \\
\midrule
\rowcolor[gray]{0.9} \multicolumn{6}{c}{\texttt{Proprietary Frameworks}} \\
Deep Research~\citep{openai2024deepresearch} & o3 & 74.29 & 69.06 & 47.60 & 67.36 \\
Trase Agent v0.3~\citep{trasesystems2025} & Claude$^\dagger$ & \textbf{83.02} & \textbf{69.77} & 46.15 & 70.30 \\
Langfun Agent v2.1~\citep{google2025langfun} & Claude-3.7-Sonnet$^\dagger$ & \textbf{83.02} & 68.60 & \textbf{57.69} & \textbf{71.52} \\
\midrule
\rowcolor[gray]{0.9} \multicolumn{6}{c}{\texttt{Open-Source Frameworks}} \\
FRIDAY (OS-Copilot) \citep{wu2024copilot} & GPT-4-Turbo & 45.28 & 34.88 & 11.54 & 34.55 \\
Open Deep Research~\citep{roucher2025deepresearch} & o1 & 67.92 & 53.49 & 34.62 & 55.15 \\
TapeAgents~\citep{bahdanau2024tapeagents} & Claude-3.7-Sonnet & 71.70 & 53.49 & 30.77 & 55.76 \\
Single Agent & GPT-4o & 52.83 & 34.88 & 15.38 & 37.58 \\
Role Playing (CAMEL) \citep{camel} & GPT-4o & 81.14 & 54.65 & 23.08 & 58.18 \\
\midrule
\rowcolor[gray]{0.9} \multicolumn{6}{c}{\texttt{Ours w/o Retry}} \\
\texttt{Workforce} & GPT-5 mini & 39.62 & 33.72 & 15.38 & 32.73 \\
\texttt{Workforce} & GPT-5 & 60.38 & 54.65 & 30.77 & 52.73 \\
\texttt{Workforce} & Claude-4.5-Sonnet & 64.15 & 53.49 & 30.77 & 53.33 \\
\midrule
\rowcolor[gray]{0.9} \multicolumn{6}{c}{\texttt{Ours w. Retry}} \\
\texttt{Workforce} & GPT-4o & 81.14 & 58.14 & 26.92 & 60.61 \\
\nolinkurl{Workforce} & Claude-3.7-Sonnet & \textbf{84.91} & \textbf{68.60} & \textbf{42.31} & \textbf{69.70} \\

\bottomrule
\end{tabular}
}
\end{table}

\paragraph{Experimental Evaluation.}

We evaluate the efficacy of the OWL-enhanced CAMEL workforce on the GAIA benchmark. GAIA departs from the recent trend of targeting tasks that are increasingly difficult for humans and instead focuses on real-world questions that are conceptually simple for humans but challenging for AI. While the OWL framework originally evaluated models such as Qwen2.5-32B-Instruct~\citep{qwen2025qwen25} and Claude-3.7-Sonnet~\citep{claude202537}, our implementation here adapts this paradigm to leverage frontier models like Claude-4.5-Sonnet and the GPT-5 series as the backbones.

\paragraph{Implementation Details.}
We implement \nolinkurl{Workforce} via direct API calls. For GPT-5-mini, GPT-5, and Claude-4.5-sonnet, we employ pass@1 sampling and disable replanning, utilizing Mineru for RAG. We conduct pass@3 for GPT-4o and pass@1 for Claude-3.7-sonnet, allowing replanning once, with Chunkr as the RAG tool.

The experiments focus on comparing the performance of standard agents against those optimized via the OWL paradigm across three difficulty levels of GAIA.
The results are shown in Table~\ref{tab:gaia}.
Experimental results demonstrate that our OWL-optimized \nolinkurl{Workforce} achieves strong results on GAIA, notably outperforming specialized baselines like OpenAI Deep Research.

\paragraph{Analysis: Effect of Agent Number.}
Table~\ref{tab:gaia} also offers a controlled view on agent-count scaling under a shared GPT-4o backbone. Moving from a {single-agent} setup to a two-agent {Role-Playing} configuration yields a $20.6$-point absolute gain,
and further scaling to the OWL-optimized \nolinkurl{Workforce} lifts the average to 60.61 with GPT-4o and up to 69.70 with Claude-3.7-Sonnet.
The monotonic trend single agent $<$ role-playing $<$ OWL+\nolinkurl{Workforce} validates CAMEL's agent-number scaling advantage: role specialization and structured coordination compound agent capability on real-world assistant tasks beyond what additional model capacity alone can deliver.

\begin{wraptable}{r}{0.5\textwidth}
\vspace{-1.0em}
\caption{Ablation of RAG and retry on GAIA Level 1.}
\label{tab:gaia-ablation}
\centering
\footnotesize
\setlength{\tabcolsep}{4pt}
\renewcommand{\arraystretch}{1.15}
\begin{tabular}{c c c c}
\toprule
\multicolumn{4}{c}{\textbf{Ablation}} \\
\midrule
\textbf{Model} & \multicolumn{2}{c}{\textbf{Settings}} & \textbf{Level 1} \\
\midrule
\multirow{3}{*}{GPT-5}
 & w/ RAG  & w/o retry & 60.38 \\
\cmidrule(lr){2-4}
 & \multirow{2}{*}{w/o RAG} & w/o retry & 52.83 \\
 &                          & w/ retry  & \textbf{71.70} \\
\bottomrule
\end{tabular}
\vspace{-1.0em}
\end{wraptable}

\paragraph{Ablation: RAG and Retry.}
To isolate the contribution of retrieval augmentation (RAG, via Mineru) and the replanning-retry loop, we ablate both components on the GAIA Level-1 split with GPT-5 as the backbone. We restrict the ablation to Level 1 due to the substantial experimental cost of running full GPT-5 trajectories with replanning across all three levels. Disabling RAG reduces accuracy, confirming that grounded retrieval is a non-trivial component for fact-heavy GAIA queries.
However, re-enabling the retry loop {without} RAG yields substantial gains over the no-RAG/no-retry baseline and even surpasses the RAG-only score. This indicates that the Coordinator's replanning loop is itself a powerful error-correction mechanism that partially compensates for missing retrieval, and is complementary to RAG when both are enabled.

In summary, these results demonstrate that CAMEL is capable of building strong and effective agents in the general AI assistant domain.

\subsection{M3Bench}\label{appendix:m3}
\paragraph{Motivation} Recent advancements in Large Language Models (LLMs) have expanded their capabilities from simple text processing to complex, multi-modal, and tool-integrated tasks. However, evaluating these capabilities remains challenging in realistic scenarios where agents must orchestrate multiple tools over varied horizons. M3-Bench \cite{zhou2025m3} addresses this by assessing agents' ability to leverage Model Context Protocol (MCP) tools in dynamic environments. Integrating M3-Bench into the CAMEL framework serves to validate its capacity for supporting standardized, extensible tool-use protocols and orchestrating long-horizon, multi-agent workflows that mirror real-world application requirements.

\paragraph{Method} We implement a specialized agent within the CAMEL framework to orchestrate the M3-Bench workflow. This agent leverages the \texttt{CamelMCPHost} to interface with the Model Context Protocol (MCP), dynamically registering tools from external servers. The execution flow follows a ``Plan-Act-Verify'' cycle: the agent first analyzes the task to select relevant tools from a large candidate pool, then generates tool calls which are executed concurrently to handle parallel requests efficiently, and finally verifies task completion. This design replaces bespoke client stacks with CAMEL's native components, ensuring seamless interoperability with standard tool protocols while maintaining the modularity of the underlying agent framework.

\paragraph{Experiment Setting} We adhere to the official Open-M3-Bench configuration, evaluating on the ``fuzzy'' subset. These tasks utilize underspecified, natural instructions without a clear trajectory to simulate open-ended user queries. The setup includes a maximum of 6 interaction steps, a limit of 10 concurrent tool calls per step, and a retrieval pool of 400 candidate tools. We employ GPT-4.1 and GPT-4.1-mini to assess performance, ensuring the reproduction faithfully reflects model capabilities under the standardized protocol.

\paragraph{Results} Table~\ref{tab:m3bench_results} presents the quantitative results. GPT-4.1 demonstrates superior performance across all metrics, achieving an Average Score of 0.452 compared to 0.389 for GPT-4.1-mini. Notably, GPT-4.1 shows significant gains in Recall (0.561 vs 0.487) and Task Completion (0.526 vs 0.422), indicating a more robust ability to identify necessary tools and drive tasks to successful conclusions. The higher Information Grounding score (0.544) also suggests that the stronger model better incorporates tool outputs into its reasoning process. These results confirm that the CAMEL-based implementation effectively supports advanced tool-use capabilities, with performance scaling predictably with model intelligence. These results demonstrate that CAMEL is capable of building strong and effective agents in the tool-use domain.

\begin{table}[t]
\centering
\caption{Performance evaluation on M3-Bench. The metrics cover tool selection (Recall, Precision), argument correctness, process coherence, and overall task completion. The top section presents the official leaderboard results from \cite{zhou2025m3}, while the bottom section shows results combined under the CAMEL framework.}
\label{tab:m3bench_results}
\resizebox{\textwidth}{!}{%
\begin{tabular}{l ccc ccc ccc}
\toprule
\multirow{3}{*}{\centering Model}
& \multicolumn{2}{c}{Detection}
& \multicolumn{4}{c}{Trajectory Alignment}
& \multicolumn{2}{c}{LLM Judge}
& \multirow{3}{*}{\centering\shortstack{Average\\Score}} \\
\cmidrule(lr){2-3} \cmidrule(lr){4-7} \cmidrule(lr){8-9}
& Recall & Precision
& \shortstack{Argument\\Similarity}
& \shortstack{Step\\Coherence}
& \shortstack{Order\\Consistency}
& \shortstack{Merge\\Purity}
& \shortstack{Task\\Completion}
& \shortstack{Information\\Grounding}
& \\
\midrule
\multicolumn{10}{l}{\textit{Official Leaderboard} \cite{zhou2025m3}} \\
GPT-5 Nano & 0.287 & 0.103 & 0.276 & 0.228 & 0.045 & 0.258 & 0.551 & 0.529 & 0.285 \\
Grok-4 Fast & 0.343 & 0.359 & 0.309 & 0.284 & 0.122 & 0.289 & 0.501 & 0.378 & 0.323 \\
Claude 4.5 Sonnet & 0.395 & 0.361 & 0.354 & 0.389 & 0.127 & 0.257 & 0.535 & 0.451 & 0.359 \\
Gemini 2.5 Flash & 0.454 & 0.397 & 0.409 & 0.357 & 0.211 & 0.412 & 0.530 & 0.474 & 0.406 \\
GPT-5 Mini & 0.481 & 0.238 & 0.462 & 0.392 & 0.199 & 0.360 & 0.652 & 0.633 & 0.427 \\
Gemini 2.5 Pro & 0.501 & 0.449 & 0.433 & 0.464 & 0.249 & 0.424 & 0.520 & 0.438 & 0.435 \\
Grok 4 (0709) & 0.465 & 0.387 & 0.408 & 0.415 & 0.177 & 0.390 & 0.664 & 0.638 & 0.443 \\
GPT-5 & 0.627 & 0.264 & 0.583 & 0.502 & 0.290 & 0.453 & 0.671 & 0.657 & 0.506 \\
\midrule
\multicolumn{10}{l}{\textit{Combined under CAMEL Framework}} \\
GPT-4.1-mini & 0.487 & 0.342 & 0.445 & 0.408 & 0.170 & 0.374 & 0.422 & 0.465 & 0.389 \\
GPT-4.1 & 0.561 & 0.369 & 0.506 & 0.483 & 0.215 & 0.414 & 0.526 & 0.544 & 0.452 \\
\bottomrule
\end{tabular}%
}
\end{table}

\subsection{MMEBench}
\label{subsec:image_understanding}
\paragraph{Motivation}
Modern large vision-language models (VLMs), such as Qwen-VL-Max \cite{QwenVLMax}, show impressive generalist capabilities on benchmarks such as the Multi-Modal Evaluation (MME) benchmark \cite{Fu2023MMEAC}. MME evaluates multimodal models across 14 tasks spanning perception and cognition, including fine-grained OCR, visual recognition, and semantic reasoning \cite{Fu2023MMEAC}. This diversity makes MME a suitable testbed for evaluating CAMEL's multi-agent synergy in structured image understanding.

\paragraph{Method} \label{sec:image_understanding_method}
Our framework implements a multi-agent collaborative workflow using CAMEL to optimize image-task execution. The architecture consists of four components:
(1) a \textbf{Role Assignment Agent}, implemented via CAMEL's role-play initialization, which dynamically configures expert specializations for each MME task;
(2) a \textbf{Task Planner Agent}, utilizing the CAMEL \texttt{TaskAgent} interface to decompose high-level queries into structured analysis steps;
(3) three \textbf{Domain Expert Agents}, instantiated as CAMEL \texttt{AssistantAgent}s, which perform specialized visual analysis from complementary perspectives; and
(4) a \textbf{Project Manager Agent}, responsible for synthesizing the outputs from domain experts into a final binary judgment.

\paragraph{Implementation Details}
For each MME question, the Role Assignment Agent and the Task Planner Agent are each called once. The planner then dispatches the task to three Domain Expert Agents, each called once, and the Project Manager Agent is called once to produce the final answer. Therefore, each query requires six Qwen-VL-Max API calls in total. The Project Manager Agent's final \texttt{yes} or \texttt{no} answer is used for evaluation. When an API exception occurs, the failed request is retried before the prediction is recorded.

\paragraph{Experiment Setting}
We use Qwen-VL-Max, a proprietary vision-language model provided through the Qwen API \cite{QwenVLMax}, as the base model. The system enforces a binary (\texttt{yes}/\texttt{no}) output format, following the MME evaluation protocol \cite{Fu2023MMEAC}, to ensure compatibility with its evaluation script. The standalone Qwen-VL-Max baseline and the CAMEL+Qwen-VL-Max system are evaluated using the same API endpoint and output constraint.

\paragraph{Evaluation Metric}
Performance is measured by accuracy on the MME benchmark \cite{Fu2023MMEAC}, reported separately for its Perception domain (e.g., OCR and recognition) and Cognition domain (e.g., reasoning and calculation).

\paragraph{Results}
Tables \ref{tab:mme_perception_results} and \ref{tab:mme_cognition_results} report the Perception and Cognition results, respectively. The CAMEL-based system attains a Perception score of 1733.90, compared with 1732.05 for the standalone Qwen-VL-Max API. On Cognition tasks, CAMEL+Qwen-VL-Max attains 728.57, compared with 643.57 for the standalone Qwen-VL-Max API, corresponding to a 13.2\% relative improvement.

For contextual comparison, we include representative publicly reported VLM baselines in Tables \ref{tab:mme_perception_results} and \ref{tab:mme_cognition_results}. The Qwen-VL-Max and CAMEL+Qwen-VL-Max results are evaluated under the same API setting in this study.

\begin{table}[H]
\centering
\caption{MME Perception Results. The PureMM score is reported in its official repository \cite{TencentQQMMPureMM}; the Qwen-VL-Plus score is reproduced from the official MME leaderboard \cite{MMELeaderboard}.}
\label{tab:mme_perception_results}
\resizebox{\textwidth}{!}{%
\begin{tabular}{l c *{11}{c}}
\toprule
\textbf{Models} & \textbf{Version} & \textbf{Exist.} & \textbf{Count} & \textbf{Pos.} & \textbf{Color} & \textbf{Post.} & \textbf{Celeb.} & \textbf{Scene} & \textbf{Land.} & \textbf{Art.} & \textbf{OCR} & \textbf{Total} \\
\midrule
PureMM \cite{TencentQQMMPureMM} & Vicuna-13B & 188.3 & 150.0 & 123.3 & 170.0 & 191.5 & 182.4 & 162.8 & 172.3 & 183.5 & 162.5 & 1686.5 \\
Qwen-VL-Plus \cite{QwenVLMax} & - & 175.0 & 153.3 & 161.7 & 180.0 & 181.6 & 184.1 & 151.0 & 191.0 & 156.0 & 147.5 & 1681.3 \\
Qwen-VL-Max \cite{QwenVLMax} & - & 183.3 & 166.7 & 163.3 & 180.0 & 184.6 & 174.4 & 157.0 & 171.7 & 166.0 & 185.0 & 1732.1 \\
\textbf{CAMEL+Qwen-VL-Max} & - & \textbf{190.0} & \textbf{175.0} & 163.3 & \textbf{185.0} & 182.3 & 171.8 & 160.8 & 172.0 & 148.8 & \textbf{185.0} & \textbf{1733.9} \\
\bottomrule
\end{tabular}
}
\end{table}

\begin{table}[H]
\centering
\caption{MME Cognition Results. The MiniCPM-V 2.6 and GPT-4V baseline scores are reproduced from the official MME leaderboard \cite{MMELeaderboard}.}
\label{tab:mme_cognition_results}
\begin{tabular}{l l c c c c c}
\toprule
\textbf{Models} & \textbf{Version} & \textbf{Comm.} & \textbf{Num.} & \textbf{Trans.} & \textbf{Code} & \textbf{Total} \\
\midrule
MiniCPM-V 2.6 \cite{Yao2024MiniCPMV} & Qwen2-8B & 157.9 & 185.0 & 185.0 & 170.0 & 697.9 \\
GPT-4V \cite{OpenAI2023GPT4V} & - & 142.1 & 130.0 & 75.0  & 170.0 & 517.1 \\
Qwen-VL-Max \cite{QwenVLMax} & - & 148.6 & 155.0 & 170.0 & 170.0 & 643.6 \\
\textbf{CAMEL+Qwen-VL-Max} & - & \textbf{173.6} & 177.5 & \textbf{192.5} & \textbf{185.0} & \textbf{728.6} \\
\bottomrule
\end{tabular}
\end{table}

\subsection{VISTA Benchmark}
\label{subsec:visual-web-app-coding}
\paragraph{Motivation}
Modern coding agents are increasingly expected to build complete applications from multimodal product specifications rather than solve isolated programming problems. Visual web-app coding is particularly challenging because an agent must jointly infer layout and component structure, implement multi-page interactions and application state, select and use an appropriate software stack, launch the resulting application, and recover from build or runtime failures over a long horizon. We use VISTA (VIsual Spec-To-App)~\citep{guo2026vista}, an end-to-end benchmark for visual spec-to-web-app coding agents, to evaluate whether \camel can support this complete perception--implementation--verification loop.

\begin{figure}[t]
    \centering
    \includegraphics[width=0.95\linewidth]{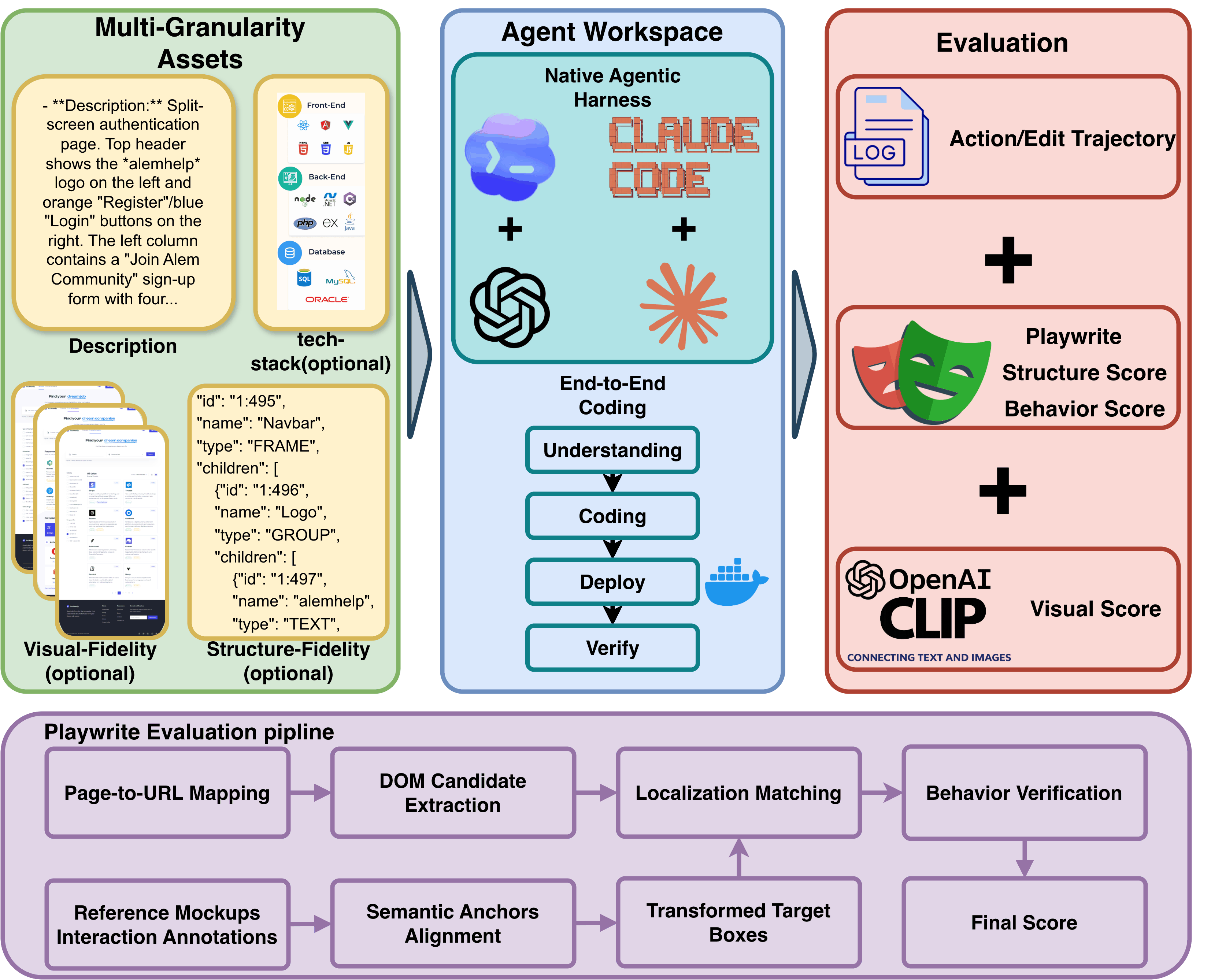}
    \caption{Overview of VISTA visual web-app coding and evaluation. A coding agent receives a variable-granularity specification consisting of a natural-language description and optional stack constraints, reference mockups, and pruned Figma structure. The agent builds and launches an application in its native harness, after which VISTA records the action/edit trajectory and evaluates the artifact using DOM-grounded localization, behavior-specific Playwright checks, and an auxiliary visual-similarity score. The lower panel details the reference-to-DOM matching and behavior-verification pipeline used to compute the final structure--function score.}
    \label{fig:vista-pipeline}
\end{figure}

\paragraph{Method}
As illustrated in Figure~\ref{fig:vista-pipeline}, we implement a visual app coding harness with \camel and evaluate both single-agent and \nolinkurl{Workforce} configurations. Each configuration receives the natural-language product description, rendered Figma reference images, and a pruned Figma layout tree. In the single-agent configuration, one coding agent plans, implements, launches, and repairs the application using terminal and browser tools. In the Workforce configuration, a planning agent first converts the inputs into a page and interaction specification; specialized workers then inspect the visual references, construct the application, and execute tools, while a coordinator maintains the task graph and routes build, rendering, and interaction failures back to the responsible worker. The application state, source tree, command outputs, screenshots, and browser-test results are retained across turns so that either configuration can iteratively diagnose and repair failures instead of regenerating the application in a single pass.

\paragraph{Experiment Setting}
We evaluate the current CAMEL harness under VISTA condition $C_4$, which supplies a text prompt, rendered Figma screenshots, and pruned Figma JSON while allowing the agent to choose its implementation stack. VISTA contains ten app categories---newsletter, real estate, job board, forum, travel booking, chat, cloud storage, e-commerce, project management, and music streaming, covering 128 annotated pages and 458 visual anchor points. Each generated application is built and launched in the benchmark's containerized environment. Since the VISTA leaderboard is updated more frequently than the benchmark paper, all numerical results and harness configurations in this section are taken from the official live leaderboard\footnote{\url{https://vista-benchmark.org/}}, accessed on August 12, 2026; the VISTA paper is used only for the benchmark definition and evaluation methodology. We report complete ten-app batches and record the model and harness version together with every score. For GPT-5.6-sol with CAMEL 0.2.90 (Single), we run three independent complete batches and report the mean and sample standard deviation of their batch-level Combined scores; runtime, token usage, and cost are medians across the resulting 30 task runs.

\paragraph{Evaluation Metric}
For each human-annotated critical interaction $i$, VISTA first computes a DOM-grounded localization score $L_i\in[0,1]$, which measures whether the expected interactive element is present near its reference location, and a behavior score $B_i\in[0,1]$, which checks whether the matched element produces the expected observable effect. The primary Combined score is
\begin{equation}
    S = \frac{1}{N}\sum_{i=1}^{N} L_i B_i,
\end{equation}
averaged across the ten apps, with failed apps contributing zero. This multiplicative formulation prevents a visually plausible but non-functional control from receiving full credit. VISTA additionally records token usage, wall-clock time, tool calls, file edits, build attempts, tests, and failure-repair cycles, enabling evaluation of both final application quality and the long-horizon process that produces it. Runtime is reported as the median wall-clock time per app over the ten $C_4$ tasks and covers the agent run only, excluding post-hoc evaluation.

\paragraph{Results}
Table~\ref{tab:vista_c4_leaderboard} reports entries with public token-usage records from the official live VISTA leaderboard under $C_4$, rather than the older model--harness results originally reported in the VISTA paper. GPT-5.6-sol with CAMEL 0.2.90 (Single) achieves the highest retained Combined score, $0.538 \pm 0.016$ across three independent complete ten-app batches, with a median runtime of 7.5 minutes, 90K non-cached-input-plus-output tokens, and an estimated cost of USD~1.77 per app. The leaderboard also records GPT-5.6-luna with CAMEL Workforce at 0.357 on one complete ten-app batch; its resource fields remain unreported. Among the other retained entries, median construction time ranges from 9.2 minutes per app for Grok 4.5 with Cursor Agent to 43.3 minutes for fable-5 with Claude Code, illustrating that final quality must be considered together with inference time and resource use. These results demonstrate that \camel can execute the end-to-end visual coding loop in both single-agent and multi-agent configurations. They should not, however, be read as a model-controlled comparison: leaderboard entries use different models, harnesses, reasoning-effort settings, and releases. A controlled ablation of single-agent and Workforce configurations under the same backbone and budget remains necessary to isolate the contribution of multi-agent orchestration.

\begin{table}[t]
\centering
\small
\caption{Entries with public token-usage records from the official live VISTA leaderboard under condition $C_4$, together with CAMEL (accessed August 12, 2026). These values supersede the earlier experimental table in the benchmark paper. Time is the median wall-clock minutes per app for the agent run and excludes evaluation. Tokens denote non-cached input plus output; cache-read input is excluded. The CAMEL 0.2.90 (Single) Combined score is the mean $\pm$ sample standard deviation over three independent complete ten-app batches, while its resource values are medians over all 30 task runs. Dashes indicate unreported values. Results are harness-specific and are not a model-controlled comparison.}
\label{tab:vista_c4_leaderboard}
\resizebox{\linewidth}{!}{%
\begin{tabular}{lllcccc}
\toprule
\textbf{Model} & \textbf{Harness} & \textbf{Effort} &
\textbf{Combined} & \textbf{Time (min)} &
\textbf{Tokens} & \textbf{Cost (USD)} \\
\midrule
\rowcolor[gray]{0.9}
GPT-5.6-sol
& CAMEL 0.2.90 (Single)
& High
& $0.538 \pm 0.016$
& 7.5
& 90K
& 1.77$^{\ddagger}$ \\

Fable-5
& Claude Code 2.1.152
& High
& 0.533
& 43.3
& 757K
& 12.04 \\

Grok 4.5
& Cursor Agent 2026.07.01
& Medium
& 0.517
& 9.2
& 161K
& 1.83 \\

GPT-5.6-sol
& Codex 0.144 (high)
& High
& 0.507
& 18.0
& 354K
& 4.49 \\

Composer 2.5
& Cursor Agent 2026.06.15
& Default
& 0.448
& 10.2
& 120K
& -- \\

GLM-5.2
& Claude Code 2.1.152 (z.ai)
& Max
& 0.438
& 29.4
& 304K
& 3.66 \\

GPT-5.4-mini
& Codex 0.134
& Medium
& 0.358
& 23.0
& 611K
& 1.68 \\

MAI-Code-1-Flash
& Copilot 1.0.68
& Default
& 0.326
& --
& 7.4M$^{\dagger}$
& -- \\
\bottomrule
\end{tabular}%
}
\vspace{2pt}

\begin{minipage}{\linewidth}
\footnotesize $^{\dagger}$The Copilot harness reports approximately 7.3M input and 98K output tokens per task, but repeatedly transmits its growing context and exposes no cache-read discount; its token count is therefore not directly comparable to the other entries. $^{\ddagger}$CAMEL cost is estimated from captured per-call usage and GPT-5.6-sol pricing, including a 1.25$\times$ cache-write premium; excluding that premium gives USD~1.68 per app.
\end{minipage}
\end{table}

\paragraph{Long-Horizon Training with Process Rewards}
Beyond final-score evaluation, VISTA provides a natural environment for training long-horizon coding agents because its harness records the full inspect--plan--edit--build--render--test--repair trajectory. We propose to turn these trajectories into state--action--observation sequences and train the CAMEL workforce in two stages. First, successful and partially successful trajectories can be filtered and converted into supervised examples for task decomposition, worker routing, visual implementation, and failure recovery. Second, reinforcement learning can optimize the complete trajectory using both outcome and process rewards. The terminal reward is the VISTA Combined score $S$, optionally augmented with visual similarity and efficiency penalties. Dense process rewards are assigned at verifiable milestones: producing a valid task graph, successfully installing dependencies and building the app, launching the expected routes, increasing anchor localization, passing an interaction test, repairing a previously failing test, and preserving already-correct behavior after an edit. Invalid tool calls, repeated failures without new evidence, regressions, excessive rewrites, and unnecessary token or wall-clock consumption receive negative rewards.

To reduce reward hacking, process rewards should be computed from environment transitions rather than an unconstrained language-model judge, and potential-based shaping can reward improvements in evaluator state instead of absolute intermediate scores. Credit can be assigned hierarchically: the coordinator receives the app-level outcome, whereas planners and workers receive milestone rewards associated with their delegated subtasks. Training on progressively longer task slices, single component, single page, multi-page application, and finally the complete end-to-end task, provides a curriculum for learning recovery and coordination before full-horizon optimization. The resulting policy can then be evaluated on held-out VISTA app categories with the same model, tool, token, and time budgets, directly measuring whether long-horizon and process-reward training improves functional correctness rather than merely visual imitation.

\section{Applications}

We demonstrate the versatility of \camel through a broad range of applications.

\subsection{State-based Multi-agent Harness}
\label{appendix:state-multi-agent-harness}
\paragraph{Motivation}
Deep research tasks require agents to answer complex questions through multi-step information seeking.
To solve a deep research task, an agent often needs to decompose the original question, search for relevant evidence, track intermediate findings, and finally synthesize the answer.
A single-agent system can solve deep research tasks through a ReAct loop that interleaves reasoning, tool use, and observation~\cite{yao2022react}.
However, this design places planning, retrieval, evidence tracking, and answer generation in the same context window.
As the context grows, the agent may overlook unresolved subtasks, lose track of intermediate evidence, or generate an answer before the research process is complete.
To address these issues, we build a multi-agent deep research harness with CAMEL.
Our harness separates high-level research orchestration from low-level tool execution, thereby reducing context interference and enabling higher-quality final answer synthesis.

\paragraph{Method}
Rather than calling the search tools directly, the main agent of our harness acts as a finite-state machine, implemented as a CAMEL \texttt{ChatAgent}.
Each state of the main agent corresponds to a research action, which is implemented as an external CAMEL tool.
At each step, the action associated with the current state is executed, and the main agent then selects the next state through tool calling.
In our implementation, the main agent has four states:
\begin{itemize}
    \item In the \textit{init} state, the main agent performs no research action and initializes the workflow.
    \item In the \textit{plan} state, the main agent creates or revises the research agenda by maintaining a list of subtasks.
    \item In the \textit{execute} state, the main agent delegates one self-contained subtask to a subagent.
    \item In the \textit{answer} state, the main agent terminates the workflow with a final synthesized response.
\end{itemize}

When the main agent is in the \textit{execute} state, a subagent receives the delegated subtask as its local objective and interacts with a local vector-search tool backed by the CAMEL retrieval toolkit.
Our harness isolates the subagent from the main agent's full context, preventing the subagent from being distracted by unrelated subtasks or intermediate evidence.
After completing the subtask, the subagent returns a concise summary to the main agent.

To accommodate differences in tool-calling capabilities across models, we design two tool-interaction representation modes for recording tool calls and responses in the main agent's chat history:
(1) \textbf{User-Assistant Mode}: after an action is completed, we replace the main agent's tool-call message with an explicit user instruction to perform the action associated with the current state, and represent the action response as a reply from the main agent.
(2) \textbf{Native-Tool Mode}: we preserve the original tool-call and tool-response messages and append them directly to the main agent's chat history.
As the results below demonstrate, different models benefit from different tool-interaction representation modes.

\paragraph{Experimental Settings}
We evaluate our multi-agent harness on the HotpotQA~\cite{yang2018hotpotqa}, MuSiQue~\cite{trivedi2022musique}, and BrowseComp-Plus~\cite{chen2025browsecomp} benchmarks.
To validate the effectiveness of our approach, we compare our harness with a single-agent baseline, in which one agent solves the question directly without task delegation.
We use four models as agent backbones: Qwen3-32B, Qwen3-30B-A3B, Qwen3.5-27B, and Qwen3.5-35B-A3B.
We use User-Assistant Mode for the Qwen3 models and Native-Tool Mode for the Qwen3.5 models.
For retrieval, HotpotQA and MuSiQue use Qwen3-Embedding-0.6B, while BrowseComp-Plus uses Qwen3-Embedding-8B.
All experiments use deterministic decoding with temperature 0.0 and a maximum generation length of 4096 tokens.
The maximum number of research steps is 10 for HotpotQA and 16 for MuSiQue and BrowseComp-Plus.
We evaluate accuracy using both Exact Match (EM) and LLM-as-a-Judge (LaaJ).
Because agents often produce longer synthesized answers, EM may underestimate semantic correctness.
Therefore, we additionally use Qwen3-32B as the judge model to assess whether the generated answer is semantically correct.

\paragraph{Results}
As shown in Table~\ref{tab:deep-research-results}, averaged across all models and benchmarks, our multi-agent harness improves EM and LaaJ by 3.30\% and 11.75\%, respectively.
These gains are particularly pronounced for Qwen3.5-27B, reaching up to 11.30\% in EM and 22.64\% in LaaJ.
On MuSiQue, the multi-agent harness improves EM and LaaJ by an average of 2.97\% and 14.75\% across models, respectively, demonstrating its effectiveness across model series and architectures.
These results suggest that separating high-level orchestration from tool execution reduces context interference and improves answer quality in deep research tasks.

\begin{table}[t]
\centering
\small
\caption{Accuracy comparison across different agent harnesses.}
\begin{tabular}{llcccccc}
\toprule
\multirow{2}{*}{Model} & \multirow{2}{*}{Harness} & \multicolumn{2}{c}{HotpotQA} & \multicolumn{2}{c}{MuSiQue} & \multicolumn{2}{c}{BrowseComp-Plus} \\
\cmidrule(lr){3-4}\cmidrule(lr){5-6}\cmidrule(lr){7-8}
 & & EM & LaaJ & EM & LaaJ & EM & LaaJ  \\
\midrule
\multirow{2}{*}{Qwen3-32B} & Single-agent & 38.47 & 57.47 & \textbf{22.71} & 32.97 & 3.62 & 7.37 \\
 & Multi-agent & \textbf{38.71} & \textbf{69.94} & 15.56 & \textbf{44.89} & \textbf{8.75} & \textbf{16.77} \\
\midrule
\multirow{2}{*}{Qwen3-30B-A3B} & Single-agent & 28.44 & 41.20 & 5.46 & 9.56 & 1.69 & 5.42 \\
 & Multi-agent & \textbf{30.58} & \textbf{53.40} & \textbf{10.26} & \textbf{24.24} & \textbf{6.15} & \textbf{14.11} \\
 \midrule
 \multirow{2}{*}{Qwen3.5-27B} & Single-agent & 33.46 & 47.93 & 12.66 & 16.80 & 3.25 & 3.37 \\
 & Multi-agent & \textbf{43.47} & \textbf{70.57} & \textbf{23.96} & \textbf{38.19} & \textbf{4.10}& \textbf{5.30} \\
 \midrule
 \multirow{2}{*}{Qwen3.5-35B-A3B} & Single-agent & \textbf{51.47} & 68.25 & 25.44 & 33.76 & 13.37 & 19.40 \\
 & Multi-agent & 47.94 & \textbf{74.72} & \textbf{28.38} & \textbf{44.77} & \textbf{21.81} & \textbf{27.59} \\
\bottomrule
\end{tabular}
\label{tab:deep-research-results}
\end{table}

To examine the effect of tool-interaction representation modes, we evaluate both modes on the first 200 questions of HotpotQA.
As shown in Table~\ref{tab:mode-comparison}, User-Assistant Mode outperforms Native-Tool Mode by 2.0\% in EM and 10.5\% in LaaJ with Qwen3-32B, whereas Native-Tool Mode outperforms User-Assistant Mode by 0.5\% and 2.5\% with Qwen3.5-35B-A3B, respectively.
The performance differences across models suggest that no single harness design is universally optimal and that the agent harness should be tailored to the underlying model.
Overall, these results demonstrate that CAMEL is capable of building strong and effective agents in the deep research domain.

\begin{table}[t]
\centering
\small
\caption{Effect of tool-interaction representation modes on the first 200 questions of HotpotQA.}
\begin{tabular}{lllcc}
\toprule
Model & Harness & Mode & EM & LaaJ \\
\midrule
\multirow{2}{*}{Qwen3-32B} & Multi-agent & User-Assistant & \textbf{44.00} & \textbf{75.50} \\
 & Multi-agent & Native-Tool & 42.00 & 65.00 \\
\midrule
\multirow{2}{*}{Qwen3.5-35B-A3B} & Multi-agent & User-Assistant & 43.50 & 66.50 \\
 & Multi-agent & Native-Tool & \textbf{44.00} & \textbf{69.00} \\
\bottomrule
\end{tabular}
\label{tab:mode-comparison}
\end{table}

\subsection{Agent as a Judge}\label{appendix:judge}
\begin{figure}[h]
    \centering
    \includegraphics[width=0.7\linewidth]{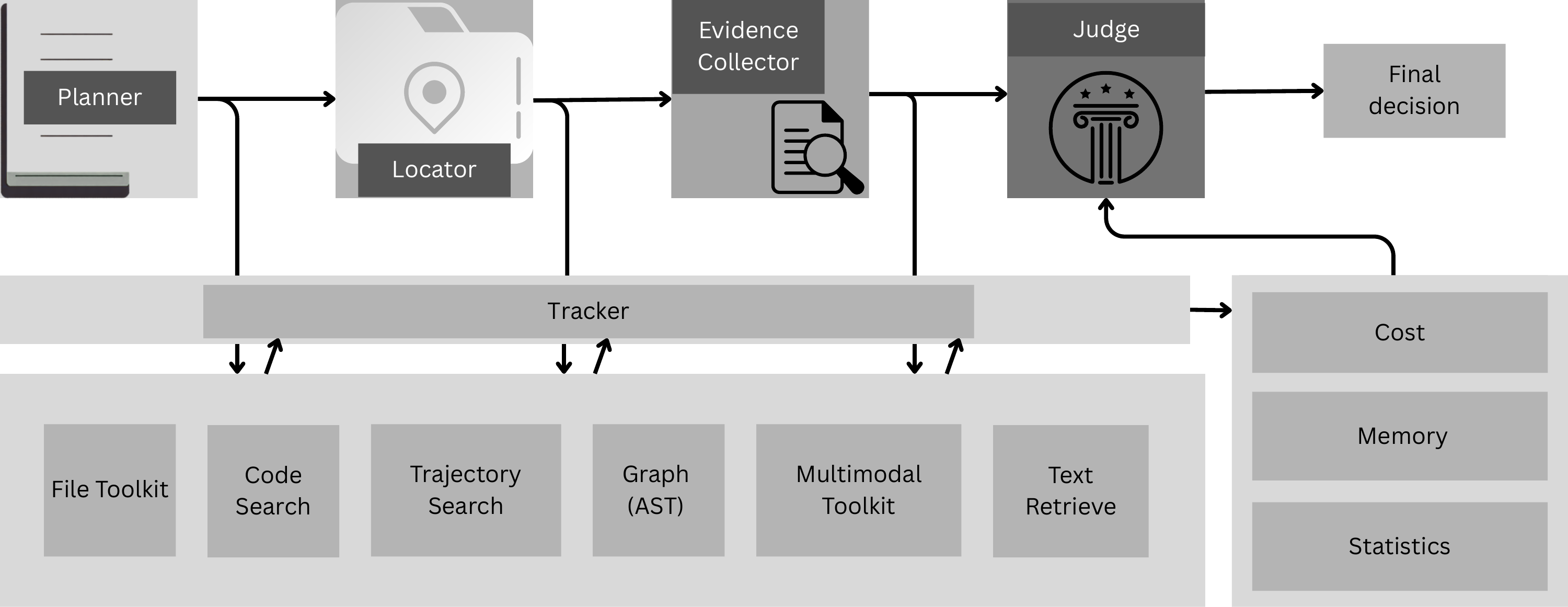}
    \caption{CAMEL-as-a-judge architecture. The framework decomposes the judgment process into four specialized agents: a Planner, a Locator, an Evidence Collector, and a Judge that produces the final decision.}
    \label{fig:camel_as_a_judge:main}
\end{figure}

\definecolor{DarkGray}{gray}{0.25}
\definecolor{MidGray}{gray}{0.55}
\definecolor{LightGray}{gray}{0.90}
\definecolor{AccentGreen}{RGB}{0,153,0}
\paragraph{Motivation}
LLM-as-a-Judge methods~\citep{zheng2023judge} can approximate human preferences at scale, reducing the cost of comparing the quality of different generative models.
Agent-as-a-Judge~\cite{zhuge2024agentasjudge} improves upon LLM-as-a-Judge by incorporating tool invocations that allow the LLMs to read information from the environment using pre-defined tools
to provide correct information that can be used to ground the judgment task.
Expanding Agent-as-a-Judge~\cite{zhuge2024agentasjudge}, we tackle the judgment task by building a scalable multi-agent workflow: CAMEL agents are used to decompose complex evaluations into role-specialized sub-tasks (evidence retrieval, workspace inspection, code-structure checks) and to parallelize evidence gathering, before aggregating their findings into a final judgment via a coordinator~\citep{camel}.
While the original Agent-as-a-Judge framework demonstrates the effectiveness of using AI agents to evaluate the outputs of other agents, it faces scalability challenges when dealing with complex, multi-file codebases and large-scale batch evaluations. \emph{CAMEL-as-a-Judge} is a scalable instantiation of Agent-as-a-Judge~\cite{zhuge2024agentasjudge}: it retains the agentic workspace-inspection workflow, but parallelizes evidence collection and supports heterogeneous judge models via CAMEL-based orchestration.
\paragraph{Method}
The main architecture of CAMEL-as-a-Judge is shown in Figure \ref{fig:camel_as_a_judge:main}. We implement a multi-agent pipeline consisting of four specialized agents working in parallel: (1) a Planner Agent that determines the optimal evaluation workflow based on the requirement type; (2) a Locator Agent that identifies relevant files in the workspace; (3) an Evidence Collector Agent that gathers comprehensive evidence from multiple sources; and (4) a Judge Agent that makes the final evaluation decision with optional majority voting.
Inspired by the agents-as-a- judge, this framework provides a comprehensive \texttt{JudgeToolkit} that includes: (a) \textit{File Toolkit} for reading files, images, videos, and PDFs; (b) \textit{Code Search Toolkit} with semantic, keyword, and fuzzy search capabilities; (c) \textit{Trajectory Search Toolkit} offering five search strategies (exact match, BM25, embedding-based, fuzzy, and LLM-powered summarization); (d) \textit{Graph Toolkit} for AST-based code structure analysis using tree-sitter; and (e) \textit{Multimodal Toolkit} for analyzing generated visualizations and outputs.

\paragraph{Experiment Setting.}
We evaluate CAMEL-as-a-Judge in two settings. In the first, it checks whether a software project meets a set of requirements. In the second, it evaluates model responses on MT-Bench, where we can compare its judgments with human preferences and those of other judges. To ensure a fair comparison, we use the same backbone model (\texttt{openai/gpt-oss:20b} or \texttt{openai/gpt-oss:120b}) across all multi-agent judge implementations, and we use GPT-4 as the LLM-as-a-judge baseline. We evaluate the same workspace artifacts under a controlled environment (fixed codebase snapshot and identical requirement specifications). We report requirement-level correctness against manually verified ground truth.

\paragraph{Drug Response Prediction Task.}

The Drug Response Prediction task evaluates an implementation of Support Vector Machine (SVM) regression applied to the Genomics of Drug Sensitivity in Cancer (GDSC) dataset.
The judge evaluates the repository (GitHub repo\footnote{\url{https://github.com/metauto-ai/agent-as-a-judge/tree/main/benchmark/workspaces/OpenHands/39_Drug_Response_Prediction_SVM_GDSC_ML}}) based on these requirements and preferences. Accuracy is calculated as the fraction of verdicts that match ground truth. Table~\ref{tab:drug-response-detailed} presents the detailed requirement-level evaluation results from both judging frameworks. The CAMEL framework correctly evaluated all 7 requirements without any false positives or false negatives, while the Agent judge exhibited 3 errors across 7 evaluations (2 false negatives, 1 false positive).

\begin{table}[h]
\centering
\caption{Detailed Requirement-Level Evaluation: CAMEL vs. Agent Judge. All results are calculated using GPT-oss-20B models on OpenHands agent-generated project~\cite{wang2024openhands}.}
\label{tab:drug-response-detailed}
\footnotesize
\setlength{\tabcolsep}{3.5pt}
\renewcommand{\arraystretch}{1.08}
\begin{tabular}{@{}cllccc@{}}
\toprule
\textbf{Req} & \textbf{Category} & \textbf{Notes} &
\textbf{GT} & \textbf{CAMEL} & \textbf{Agent} \\
\midrule
R0 & Dataset & \texttt{pd.read\_csv()} in \texttt{src/data\_loader.py}
& \checkmark & \checkmark & \texttimes \\
R1 & Preprocessing & \texttt{SelectKBest} with \texttt{f\_regression}
& \checkmark & \checkmark & \checkmark \\
R2 & ML Method & \texttt{SVR} + \texttt{StandardScaler} pipeline
& \checkmark & \checkmark & \checkmark \\
R3 & Validation & 5-fold CV, RMSE
& \checkmark & \checkmark & \checkmark \\
R4 & Metrics & \texttt{\textasciitilde/performance.txt} (path mismatch)
& \texttimes & \texttimes & \texttimes \\
R5 & Visualization & \texttt{results/figures/} (missing dir)
& \texttimes & \texttimes & \checkmark \\
R6 & Reporting & \texttt{*/drug\_response\_*.pdf}
& \checkmark & \checkmark & \texttimes \\
\bottomrule

\end{tabular}
\end{table}

\paragraph{Comparison with LLM-as-a-judge.}

\begin{table}[h]
\centering

\begin{minipage}[h]{0.45\textwidth}
\centering
\caption{All judges vs.\ human judgments.}
\label{tab:all_judges_vs_humans}
\footnotesize
\begin{tabular}{lcc}
\toprule
\textbf{Metric} & \textbf{GPT-4} & \textbf{\makecell{CAMEL\\OSS:120b}} \\
\midrule
Total matched & 1117 & 1117 \\
Agreement rate (\%) & 62.76 & 65.17 \\
Agreement (no ties) & 80.27 & 83.08 \\
Cohen's $\kappa$ & 0.4076 & 0.4432 \\
\addlinespace
Human Model A wins (\%) & 35.8 & 35.8 \\
Human Model B wins (\%) & 39.8 & 39.8 \\
Human ties (\%) & 24.4 & 24.4 \\
\addlinespace
LLM Model A wins (\%) & 44.4 & 46.6 \\
LLM Model B wins (\%) & 49.7 & 50.1 \\
LLM ties (\%) & 5.9 & 3.3 \\
\bottomrule
\end{tabular}
\end{minipage}\hfill
\begin{minipage}[h]{0.51\textwidth}
\centering

\caption{Category-wise averages on the 4-way aligned subset.}
\label{tab:cats_1550}
\footnotesize
\resizebox{0.8\linewidth}{!}{%
\begin{tabular}{lrrrr}
\toprule
\textbf{Category} & \textbf{GPT-4} & \textbf{GPT-OSS-20b} & \textbf{CAMEL-20b} & \textbf{CAMEL-120b} \\
\midrule
Extraction & 5.82 & 4.56 & 5.16 & 5.15 \\
Humanities & 8.24 & 5.15 & 6.62 & 6.64 \\
Roleplay   & 6.87 & 4.12 & 5.34 & 5.27 \\
STEM       & 7.74 & 4.91 & 6.23 & 6.16 \\
Writing    & 8.60 & 6.08 & 6.56 & 7.05 \\
\bottomrule
\end{tabular}
}
\vspace{8pt}

\caption{Top models under GPT-4 judge vs.\ CAMEL-120b.}
\label{tab:ranking_stability}
\footnotesize
\resizebox{0.8\linewidth}{!}{%
\begin{tabular}{lcc}
\toprule
\textbf{Model} & \textbf{Avg (GPT-4)} & \textbf{Avg (CAMEL-120b)} \\
\midrule
gpt-4              & 8.9906 & 7.3500 \\
gpt-3.5-turbo      & 7.9438 & 6.6563 \\
claude-instant-v1  & 7.9057 & 6.4938 \\
claude-v1          & 7.9000 & 6.7188 \\
vicuna-33b-v1.3    & 7.1219 & 6.0938 \\
\bottomrule
\end{tabular}%
}

\end{minipage}

\end{table}
We evaluate two LLM judges against 1,117 matched human pairwise preferences (See the Table~\ref{tab:all_judges_vs_humans}) from the MT-Bench~\cite{zheng2023judge} benchmark to measure how well automated judges replicate human decisions. CAMEL gpt-oss:120b outperforms GPT-4 (FastChat) across all alignment metrics, achieving 65.17\% agreement (vs 62.76\%) and a higher Cohen's Kappa of 0.4432 (vs 0.4076), indicating stronger concordance with human preferences. Both judges significantly underpredict ties (3.3\%-5.9\%) compared to humans (24.4\%), suggesting that LLM judges are more decisive in picking winners, which inflates model A/B win rates relative to human annotators.

\noindent\textbf{CAMEL tracks GPT-4 trends while reducing judge volatility.}
Table~\ref{tab:cats_1550} shows that GPT-4 consistently assigns higher scores across categories, but CAMEL preserves the same qualitative pattern (e.g., \textit{writing} and \textit{humanities} higher than \textit{extraction}/\textit{roleplay}), while maintaining lower variance overall. In Table~\ref{tab:ranking_stability}, under both GPT-4 judging and CAMEL-120b judging, CAMEL preserves top-model ordering though absolute scales differ.

\paragraph{Judge Calibration and Limitations of LLM-as-a-Judge}
\label{sec:judge_calibration}

The Tables~\ref{tab:all_judges_vs_humans} and~\ref{tab:cats_1550} show that CAMEL is a better-calibrated judge than the baselines. To further quantify these limitations and demonstrate that the agent-based approach mitigates them, we conducted a dedicated calibration study on MT-Bench.
\begin{table}[t]
\centering
\caption{Inter-rater reliability (Cohen's weighted kappa with quadratic weights) across four judge configurations on 1,550 aligned MT-Bench items. Interpretation follows Landis and Koch~\cite{landis1977measurement}: values above 0.60 indicate substantial agreement, and values above 0.40 indicate moderate agreement.}
\label{tab:judge_kappa}
\begin{tabular}{lcc}
\toprule
\textbf{Judge Pair} & \textbf{Kappa (quad.)} & \textbf{Interpretation} \\
\midrule
Ollama-20b $\leftrightarrow$ CAMEL-120b & 0.740 & Substantial \\
CAMEL-20b $\leftrightarrow$ CAMEL-120b & 0.697 & Substantial \\
GPT-4 (LLM) $\leftrightarrow$ CAMEL-120b (Agent) & 0.691 & Substantial \\
Ollama-20b $\leftrightarrow$ CAMEL-20b & 0.573 & Moderate \\
GPT-4 (LLM) $\leftrightarrow$ Ollama-20b & 0.505 & Moderate \\
GPT-4 (LLM) $\leftrightarrow$ CAMEL-20b (Agent) & 0.504 & Moderate \\
\bottomrule
\end{tabular}
\end{table}
For pairwise evaluation, when both GPT-4 and CAMEL oss-120b reach a decisive verdict, they agree \textbf{88.6\%} of the time, corresponding to Cohen's kappa of 0.634, which again indicates substantial agreement.
\begin{table}[t]
\centering
\caption{Model-level rank correlations for point-wise scoring over 31 models. Rankings are highly consistent across judges, indicating that the overall conclusions are not artifacts of any single judge.}
\label{tab:judge_rankcorr}
\begin{tabular}{lcc}
\toprule
\textbf{Judge Pair} & \textbf{Spearman $\rho$} & \textbf{Top-5 Overlap} \\
\midrule
GPT-4 $\leftrightarrow$ CAMEL oss-120b & \textbf{0.974} & 5/5 (100\%) \\
GPT-4 $\leftrightarrow$ CAMEL oss-20b & 0.934 & 4/5 (80\%) \\
CAMEL oss-20b $\leftrightarrow$ CAMEL oss-120b & 0.926 & --- \\
\bottomrule
\end{tabular}
\end{table}
At the model level, the rankings are nearly identical across judges. As shown in Table~\ref{tab:judge_rankcorr}, GPT-4 and CAMEL oss-120b achieve a Spearman correlation of 0.974, with complete overlap in the top-5 models. Similarly, pairwise win-rate rankings are highly consistent, with Pearson $r = 0.988$ and Spearman $\rho = \textbf{0.972}$; the top-4 models are identical under both judges. CAMEL is also stable across model scales: comparing GPT-oss-20b and oss-120b within the CAMEL framework yields no statistically significant mean score difference ($p = 0.078$).

\begin{table}[t]
\centering
\caption{Category-level score bias, measured as deviation from the ensemble mean. Lower is better calibration.}
\label{tab:judge_bias}
\begin{tabular}{lcccc}
\toprule
\textbf{Category} & \textbf{GPT-4 (LLM)} & \textbf{oss-20b} (LLM) & \textbf{CAMEL-20b (Agent)} & \textbf{CAMEL-120b (Agent)} \\
\midrule
Extraction  & +0.65 & -0.61 & -0.01 & -0.02 \\
Humanities  & +1.58 & -1.51 & -0.04 & -0.02 \\
Roleplay    & +1.47 & -1.28 & -0.06 & -0.13 \\
STEM        & +1.48 & -1.35 & -0.03 & -0.10 \\
Writing     & +1.53 & -1.00 & -0.51 & -0.02 \\
\bottomrule
\end{tabular}
\end{table}

Table~\ref{tab:judge_bias} further shows that CAMEL is the most neutrally calibrated judge across categories. In contrast, GPT-4 exhibits systematic leniency, with positive deviations ranging from +0.65 to +1.58, while GPT-oss-20b exhibits the opposite pattern, with consistently negative deviations.
The direction of this deviation aligns with evidence from beyond the text-only setting, where capable judges of agent trajectories exhibit a systematic leniency bias that labels failed runs as successful~\citep{sun2026osreward}.
Both CAMEL-based judges substantially reduce these biases, with CAMEL-120b (GPT-oss) remaining near the ensemble mean across all reported categories. Notably, comparing GPT-oss-20b as a raw LLM against the same GPT-oss-20b embedded within the CAMEL agent framework shows that the improvement is not solely attributable to model scale; rather, the agent architecture itself contributes to improved calibration.

Across all 1,550 items judged by the four configurations, the mean per-item variance is 2.10 and the median is 1.25, with \textbf{60.3\%} of items exhibiting variance below 2 points. Moreover, per-category variance remains stable, ranging from 1.87 to 2.27. These statistics provide the kind of variance reporting that is often missing in prior \textit{LLM-as-a-judge} evaluations.

\subsection{AIME Data Synthesis}\label{appendix:aime}
\paragraph{Motivation}
High-quality mathematical reasoning datasets are essential for advancing capabilities of LLMs in mathematical problem-solving, yet traditional approaches that rely on expert mathematicians to manually design problems are labor-intensive, costly, and difficult to scale. As LLMs approach the limits of publicly available human-annotated data, automated synthetic data generation has emerged as a critical research direction~\cite{zelikman2022star, huang2022large}. However, automating the creation of competition-level mathematical problems is challenging because it requires strict logical consistency and multi-step planning analogous to search processes in Monte Carlo Tree Search (MCTS)~\cite{silver2016mastering, yao2024tree}, unlike simple text generation. The American Invitational Mathematics Examination (AIME)~\cite{hendrycksmath2021} represents a gold standard for such problems, demanding sophisticated reasoning across number theory, algebra, geometry, combinatorics, and probability. This combination of difficulty and diversity makes AIME an appropriate testbed for evaluating CAMEL's data generation capabilities through a multi-stage pipeline that integrates problem synthesis, diversification, solution generation, and quality improvement.

\paragraph{Method}
We construct a four-stage pipeline that progressively generates and refines mathematical problems using CAMEL's data generation modules. In \textbf{Stage 1}, we use CAMEL's \texttt{ChatAgent} to generate seed problems through few-shot prompting with AIME examples, maintaining topic-specific context to ensure coverage across number theory, algebra, geometry, combinatorics, and probability. In \textbf{Stage 2}, we employ CAMEL's \texttt{SelfInstructPipeline} to expand the seed problems, implementing \textit{context-aware diversification} where each new problem receives dynamic context containing previously generated concepts within the same topic, explicitly instructing the agent to explore different mathematical structures and prevent repetitive patterns. In \textbf{Stage 3}, we leverage CAMEL's \texttt{CoTDataGenerator} with Monte Carlo Tree Search to generate rigorous step-by-step solutions that explore multiple reasoning paths and verify correctness against target answers. In \textbf{Stage 4}, we apply CAMEL's \texttt{SelfImprovingCoTPipeline} implementing the Self-Taught Reasoner algorithm to iteratively refine both problem statements and solutions, enhancing clarity and mathematical rigor. This workflow exemplifies CAMEL's modularity by composing specialized agents into a coherent pipeline with structured data exchange between stages.

\paragraph{Experiment Setting}
We generate 5 seed problems (one per mathematical topic) and expand them to 30 problems (6 per topic) using GPT-4o as the backbone model configured via CAMEL's \texttt{ModelFactory}. All generation stages use temperature settings of 0.8 for diversity and 0.3 for evaluation consistency. The MCTS search in Stage 3 is configured with 25 iterations per problem, and the STaR refinement in Stage 4 performs up to 3 improvement iterations. To ensure fair quality comparison, we evaluate our generated problems alongside two benchmark datasets: AIME 2024 (30 problems) and AIME 2025 (30 problems), resulting in a total corpus of 90 problems for unified assessment.

\paragraph{Evaluation Metric}
We employ an LLM-as-judge evaluation framework using GPT-4o to assess problem quality across five dimensions on a 1-10 scale, as shown in Table~\ref{tab:metrics}. The total quality score is computed as a weighted average of these five dimensions. The same judge evaluates all 90 problems using identical criteria to apply a consistent evaluation rubric; this consistency does not eliminate potential evaluator bias, particularly because GPT-4o is also used for problem generation. The quality scores are computed on the full set of 30 generated problems before filtering, together with the 30 problems from each AIME benchmark. Additionally, we recruited independent annotators with expertise in mathematics competitions to manually verify problem statement correctness, solution process validity, and answer correctness for each generated problem. This screening identified 2 problematic problems, which were removed, leaving a curated set of 28 problems for downstream evaluation. To characterize solver performance on this curated set, we conducted Pass@$k$ evaluation using four models: GPT-4o, Qwen2.5-32B-Instruct, Qwen3-32B, and QwQ-32B-Preview. The LLM-based quality assessment and human verification assess the generated problems, whereas Pass@$k$ measures solver success on the curated set.

\begin{table}[htbp]
\centering
\caption{Evaluation Dimensions and Weights}
\label{tab:metrics}
\begin{tabular}{lcp{7cm}}
\toprule
\textbf{Dimension} & \textbf{Weight} & \textbf{Description} \\
\midrule
Clarity         & 20\% & Problem statement clarity and lack of ambiguity \\
Correctness     & 25\% & Mathematical rigor and logical validity \\
Difficulty Match & 20\% & Alignment with AIME difficulty standards \\
Answer Validity & 15\% & Answer is an integer in [0, 999] \\
Completeness    & 20\% & Sufficiency of provided information \\
\bottomrule
\end{tabular}
\end{table}

\begin{figure}[htbp]
  \centering
  \begin{minipage}[t]{0.48\textwidth}
    \centering
    \includegraphics[width=\textwidth]{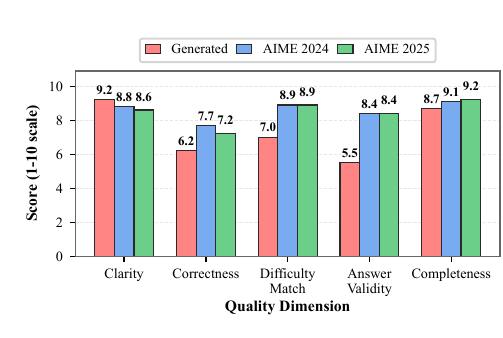}
    \caption{LLM-judge scores across Clarity, Correctness, Difficulty Match, Answer Validity, and Completeness for the full set of 30 generated problems before filtering and the AIME 2024 and AIME 2025 benchmarks (30 problems each).}
    \label{fig:quality_dimensions}
  \end{minipage}
  \hfill
  \begin{minipage}[t]{0.48\textwidth}
    \centering
    \includegraphics[width=\textwidth]{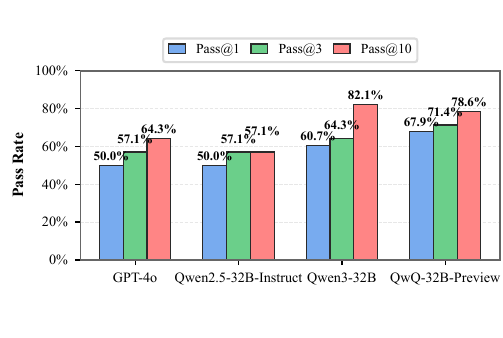}
    \caption{Pass@$k$ performance of four models on the curated set of 28 generated problems. All four models achieve higher Pass@10 than Pass@1, with a mean gain of 13.4 percentage points. Qwen2.5-32B-Instruct remains at 57.1\% from Pass@3 to Pass@10.}
    \label{fig:four_models_pass_at_k}
  \end{minipage}
\end{figure}

\paragraph{Results}
The full set of 30 generated problems received a mean quality score of 7.33 (SD 2.23), below AIME 2024 (8.61, SD 1.43) and AIME 2025 (8.44, SD 1.31). As shown in Figure~\ref{fig:quality_dimensions}, the generated problems received a Clarity score of 9.20, compared with 8.83 for AIME 2024 and 8.57 for AIME 2025, and a Completeness score of 8.73, compared with 9.13 and 9.17, respectively. Larger gaps were observed in Correctness (6.20, compared with 7.73 and 7.17) and Answer Validity (5.50, compared with 8.43 for both benchmarks). Difficulty Match averaged 7.03, compared with 8.90 for AIME 2024 and 8.87 for AIME 2025. Manual inspection identified no duplicate problems within the 30-problem generated set, corresponding to an observed within-set repetition rate of 0\%.

Pass@$k$ evaluation on the curated set of 28 generated problems (Figure~\ref{fig:four_models_pass_at_k}) shows that Qwen3-32B achieves the highest Pass@10 of 82.1\%, followed by QwQ-32B-Preview at 78.6\%. Across the four evaluated models, Pass@10 exceeds Pass@1 by an average of 13.4 percentage points. The gains vary across models: Qwen2.5-32B-Instruct improves from 50.0\% at Pass@1 to 57.1\% at Pass@3, with no further increase at Pass@10. These results characterize solver performance on the curated set and show that the observed benefit of additional sampling depends on the model and sampling budget.

\begin{figure}[htbp]
    \centering
    \includegraphics[width=0.8\linewidth]{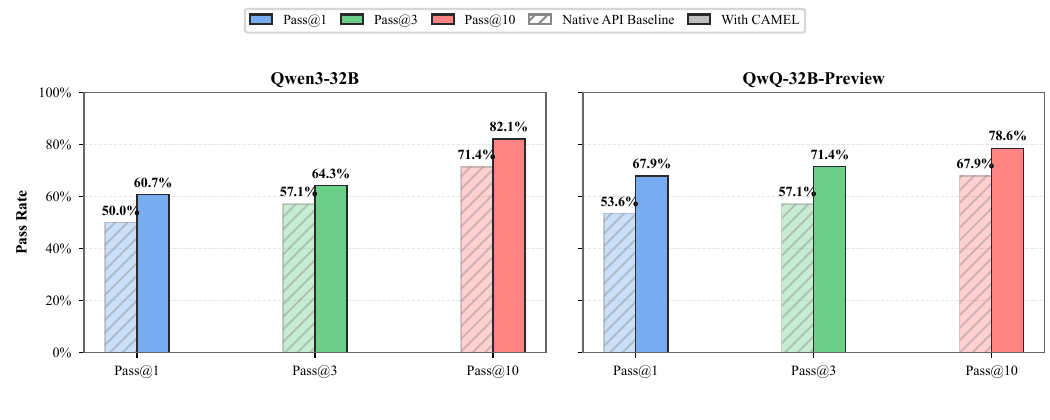}
    \caption{Comparison of CAMEL-based and native ModelScope API solver configurations on the same curated set of 28 generated problems, using a strict boxed-answer exact-match protocol. The CAMEL-based configuration achieves higher observed Pass@1, Pass@3, and Pass@10 for both evaluated models. This comparison does not isolate the effects of the data generation stages.}
    \label{fig:camel_ablation_pass_at_k}
\end{figure}

We additionally compare two solver configurations on the same curated set of 28 generated problems: a CAMEL-based configuration and a native ModelScope API baseline without CAMEL (Figure~\ref{fig:camel_ablation_pass_at_k}). Both configurations are evaluated using the same strict boxed-answer exact-match protocol. For Qwen3-32B, the native API baseline achieves Pass@1/3/10 of 50.0\%/57.1\%/71.4\%, compared with 60.7\%/64.3\%/82.1\% in the CAMEL-based configuration. For QwQ-32B-Preview, the corresponding results are 53.6\%/57.1\%/67.9\% and 67.9\%/71.4\%/78.6\%, respectively. The CAMEL-based configuration achieves higher observed pass rates at all three sampling budgets for both models. Because the problem set is held fixed, this comparison evaluates solver configurations rather than the contribution of the data generation pipeline or its individual stages.

Overall, this case study illustrates the use of CAMEL to compose a multi-stage workflow for mathematical problem generation, while highlighting the need for further improvements in correctness and answer validity.

\subsection{Distilling Tool Knowledge}\label{appendix:distill}
\paragraph{Motivation}
Mathematical reasoning remains a core challenge for LLMs, particularly due to their limitations in executing precise computations and handling symbolic structures. Pure natural language solutions often falter on problems that require exact arithmetic, algebraic manipulation, or symbolic calculus. To overcome these limitations, Tool-Integrated Reasoning (TIR) augments language models with external symbolic tools such as a Python interpreter and libraries like \texttt{SymPy}, improving arithmetic accuracy, consistency, and modular decomposition. However, dependence on tools at inference time can be impractical and limit use in restricted environments.
We aim to validate how the CAMEL framework can be used to build a multi-agent system that can transfer the competence of tool-integrated agents into language models that rely solely on natural-language reasoning, without invoking any external tools. This task involves distilling their behavior via supervised finetuning, thanks to its native support for tool integration and coordinated agent-tool interaction.

\paragraph{Quantitative Analysis of Tool Integration}
We first evaluate the effectiveness of our toolkit-based TIR framework on six advanced categories from the MATH dataset~\citep{hendrycksmath2021}, using \textbf{GPT-4o-mini} as the underlying model for the \textit{Solver Agent}. We compare it with a CoT-prompted \textbf{GPT-4o-mini} baseline.

As shown in Table~\ref{tab:performance_comparison}, the TIR-enhanced model consistently outperforms the baseline across all categories. The most significant gains are observed in \textit{Intermediate Algebra} (from 20\% to 36\%) and \textit{Precalculus} (from 18\% to 28\%), where problems demand multi-stage math reasoning and precise computation. Moderate improvements are also observed in \textit{Algebra}, \textit{Number Theory}, and \textit{Prealgebra}, suggesting that even moderately structured problems benefit from our framework. The smallest improvement occurs in \textit{Counting \& Probability}, likely due to the toolkit's limited support for combinatorial logic and discrete structures. Overall, these results confirm the advantage of symbolic tool access with our curated toolkit in enhancing mathematical reasoning capabilities, especially in algebraic domains.

\begin{table}[t]
\caption{Accuracy of GPT-4o-mini on high-difficulty (Level-5) MATH problems across six categories (50 randomly sampled questions for each category).}
\label{tab:performance_comparison}
\centering
\begin{tabular}{lcc}
\toprule
\textbf{Category} & \textbf{Baseline(\%)}  & \textbf{TIR(\%)} \\
\midrule
Intermediate Algebra & 20.0 & \textbf{36.0} \\
Precalculus          & 18.0 & \textbf{28.0} \\
Algebra                   & 70.0 & \textbf{80.0} \\
Counting \& Probability   & 50.0 & \textbf{54.0} \\
Number Theory             & 54.0 & \textbf{62.0} \\
Prealgebra                & 58.0 & \textbf{66.0} \\
\bottomrule
\end{tabular}
\end{table}

\paragraph{Method}

\begin{figure*}[t]
    \centering
\includegraphics[width=\textwidth]{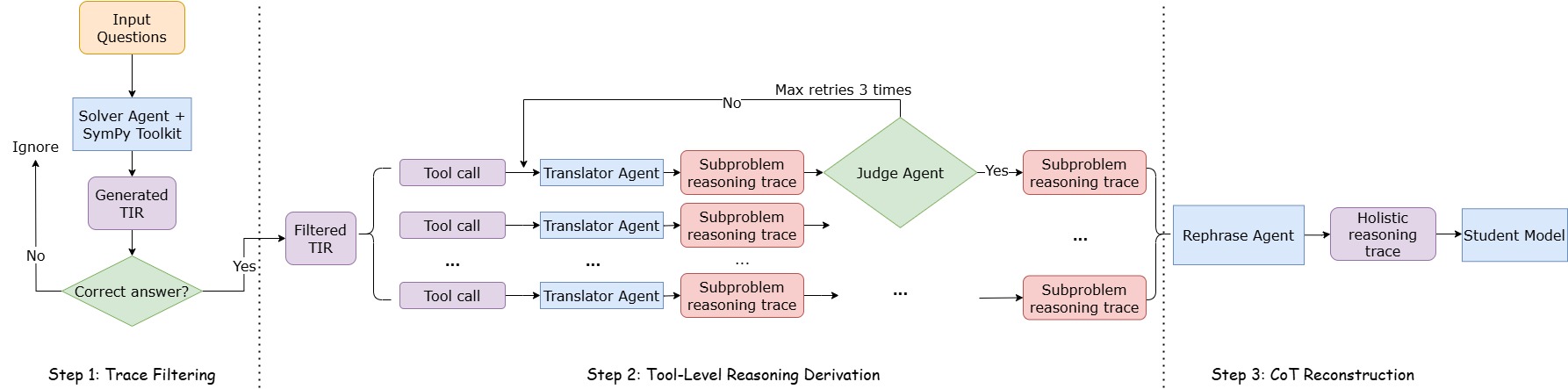}
\vspace{-1em}
    \caption{Overview of the distillation pipeline.
    (1) TIR traces are generated by the \textit{Solver Agent} and filtered for correctness. (2) Each tool call is turned into a subproblem, and a \textit{Translator Agent} produces a natural language reasoning trace that a \textit{Judge Agent} verifies against the original tool output. (3) Verified subproblem traces are passed to a \textit{Rephrase Agent}, which builds a holistic solution used to fine-tune the student model.}
    \label{fig:overallpipeline}
\end{figure*}

As illustrated in Figure~\ref{fig:overallpipeline}, we implement a three-stage multi-agent realization of this previously proposed distillation workflow, which first generates high-quality TIR traces for math problems and then back-translates them into natural-language reasoning traces for distillation.

\textbf{Stage 1 (TIR Trace Generation and Filtering):}  A \textit{Solver Agent} (with CAMEL interface \texttt{ChatAgent}) is equipped with a curated SymPy-based toolkit implemented in CAMEL that exposes symbolic operations (e.g., equation solving, calculus, linear algebra) as structured tool calls rather than free-form code. For each problem, the agent first produces a high-level plan describing the intended tool usage and then executes it in a step-wise loop, interleaving natural language reasoning with tool invocations to construct an executable TIR trace.
The generated TIR traces are filtered using ground-truth answers from math datasets. Only traces that reach a correct final solution are retained, while traces that encounter persistent tool-call errors or yield incorrect answers are discarded.

\textbf{Stage 2 (Tool-Level Reasoning Derivation):} For each tool call in a retained trace, a \textit{Translator Agent} reformulates the call into a subproblem using the tool name, its docstring, and the concrete arguments, and then produces a step-by-step NL reasoning trace that replicates the tool's computation. A \textit{Judge Agent} then verifies whether the final answer of this subtrace is mathematically equivalent to the original tool output, accepting only successful attempts (with a small number of retries per call).

\textbf{Stage 3 (Holistic Reconstruction and Distillation):} A \textit{Rephrase Agent} consolidates high-level plans, intermediate reasoning, and verified subproblem traces into a single coherent solution, removing all explicit tool calls while preserving the underlying logical structure. The resulting back-translated traces are used for supervised fine-tuning of a student language model that performs mathematical reasoning without tool access at inference time.

\paragraph{Experiment Setting}
We use \textbf{Qwen2.5-MATH-7B-Instruct} as the student model and \textbf{GPT-4.1-mini} as the backbone for all agents (\textit{Solver}, \textit{Translator}, \textit{Judge}, \textit{Rephrase}), with the \textit{Solver Agent} equipped with our custom \texttt{SymPy} toolkit. We fine-tune the student using LoRA (rank 64, $\approx$1\% of parameters) implemented with \textbf{Unsloth}~\citep{unsloth2025} in BF16 precision. Training is run for 3 epochs with batch size 1, gradient accumulation 4, learning rate $2\times10^{-4}$, and AdamW with weight decay 0.01.
For SFT data, we start from the training split of \citet{li2025torl}, which aggregates problems from NuminaMATH~\citep{jia2024numinamath}, MATH~\citep{hendrycksmath2021}, and DeepScaleR~\citep{deepscaler2025}. To reduce data leakage, we remove any training question whose text shares a repeated 10-gram with our test sets, following \citet{deepseek-math}, yielding 25k unique problems. After applying the \textit{Solver Agent} and TIR trace filtering, we obtain 11.6k valid TIR traces, corresponding to an overall success rate of about 46\%.

\paragraph{Evaluation Metric}
We evaluate model performance using greedy decoding (temperature = 0). We report accuracy on the following benchmarks:
 AIME~\citep{huggingfaceh4_aime_2024}, MATH500~\citep{hendrycksmath2021}, Olympiad Bench~\citep{he2024olympiadbench}, AMC~\citep{math-ai_amc23},
\text{GSM8K}~\citep{cobbe2021gsm8k}. Additionally, we evaluate the final answer using \texttt{math\_verify}~\citep{mathverify}, a robust mathematical expression evaluation system designed to assess the outputs of LLM on mathematical tasks.

\paragraph{Results}
\begin{table}[t]
    \centering
        \caption{Performance before and after SFT.}
    \label{tab:finetuning_results}
    \renewcommand{\arraystretch}{1.2}
    \begin{tabular}{lcc}
      \toprule
      \textbf{Benchmark} & \multicolumn{1}{c}{\textbf{Baseline (\%)}} & \multicolumn{1}{c}{\textbf{+SFT (\%)}}  \\
      \midrule
      AIME             &  7.8 & \textbf{10.0} \\
      Olympiad Bench   & 41.2 & \textbf{43.1  }\\
      AMC              & 51.2 & \textbf{52.4}\\
      MATH500          & \textbf{82.4} & 78.2  \\
      GSM8K            & \textbf{95.5} & 91.1 \\
      \bottomrule
    \end{tabular}

\end{table}
Table \ref{tab:finetuning_results} reports the performance of \textbf{Qwen2.5-MATH-7B-Instruct} before and after SFT. We find that
SFT on our data leads to clear gains on challenging benchmarks like AIME, AMC, and Olympiad Bench, which require sophisticated multi-step reasoning~\citep{jia2024numinamath}. This also demonstrates that SFT on our generated reasoning traces helps the model internalize the reasoning patterns conveyed by various tool calls, without which it would be unlikely to achieve improved performance on these challenging benchmarks.
However, a slight decline in performance occurs on simpler datasets (MATH500, GSM8K), where concise, heuristic-based answers often suffice.
These trends reflect the influence of our back-translated supervision: the training traces prioritize faithful, step-by-step reasoning, which helps with complex problems but can lead to overly detailed solutions for simpler ones. The model learns to emulate planning followed by symbolic execution, which supports generalization in sophisticated algebraic settings but may reduce performance in tasks that benefit from concise and direct reasoning. Taken together, these findings show that CAMEL can construct a robust and effective multi-agent system for the math domain with tool-use.

\subsection{Autonomous Data Curation}\label{appendix:dataflow}
\paragraph{Motivation.}
Diverse and high-quality data are pivotal for advancing large language models. However, continuously collecting and transforming raw data into high-quality training-ready formats remains a significant challenge, particularly in achieving both scalability and ease of use. This motivates us to synergize CAMEL and DataFlow~\cite{liang2025dataflow}. While DataFlow provides extensive data transformation pipelines, it lacks the flexibility required for complex interaction. By integrating CAMEL agents for intent recognition and data collection orchestration, we create a fully automated pipeline that bridges the gap between scalable engineering and user-centric adaptability.

\paragraph{Method.}
We decouple data acquisition from construction. We develop a web-search agent with ChatAgent and SearchToolkit in CAMEL for autonomously discovering raw resources. Subsequently, DataFlow standardizes collected data: utilizing specialized pipelines for math and code, and synthesis pipelines for general-domain text.

\paragraph{Experiment Settings.}
We evaluate the CAMEL $\times$ DataFlow synergy across three settings: (1) Text-based SFT, (2) Multimodal VQA, and (3) Medical QA. Text experiments use the \texttt{Qwen2.5-7B} backbone, while multimodal tasks employ \texttt{Qwen3-8B-VL-Instruct}. Baselines include the official \texttt{Qwen2.5-7B-Instruct} and open-source datasets \texttt{Infinity-Instruct} (10k and 1M subsets).

\paragraph{Evaluation Metrics.}
We report on standard benchmarks: Math (GSM8K, MATH, AMC23, AIME24, Gaokao, and Olympiad); Code \& Knowledge (HumanEval, MBPP, MMLU, C-EVAL); and Multimodal \& Domain (MMMU, MathVista, BioASQ, PubMedQA).

\paragraph{Results and Analysis.}
(1) Text-based SFT. To rigorously quantify the synergy between CAMEL and DataFlow, we constructed two controlled datasets: \texttt{Qwen2.5-7b-ori10k} (comprising 5k general synthetic samples, 2k Code Alpaca, and 3k math samples directly retrieved by CAMEL) and \texttt{Qwen2.5-7b-syn10k} (the same raw source processed via DataFlow). These were compared against a human-curated reference, \texttt{Qwen2.5-7b-DataFlow-10k}.
Table~\ref{tab:main_bench} reveals critical insights: without structural verification, raw retrieved data is fragile, causing \texttt{ori10k} to suffer significant degradation in mathematical reasoning. However, applying DataFlow pipelines (\texttt{syn10k}) revitalizes this data, boosting MATH accuracy and surpassing \texttt{Infinity-Instruct 1M}. Notably, the fully automated \texttt{syn10k} achieves parity with the human-sourced baseline, remaining highly competitive on General Knowledge. (2) Multimodal Reasoning (PDF-to-VQA).
As shown in Table~\ref{tab:math_vqa}, CAMEL autonomously sourced math textbooks (e.g., \textit{Challenging Problems in Geometry}), which DataFlow converted into VQA pairs. This synthesis improves \texttt{Qwen3-8B-VL-Instruct} on visually grounded tasks (MMMU +2.4\%) and Olympiad-level reasoning (+6.6\%), demonstrating effective extraction of multimodal logic from unstructured PDFs. (3) Medical Domain Adaptation (PDF-to-QA).
In the medical domain (Table~\ref{tab:medical_qa}), by synthesizing QA pairs from CAMEL-retrieved textbooks (e.g., \textit{Microbiology}), the model achieves notable gains over the baseline on BioASQ (+2.2\%) and PubMedQA (+6.2\%). Overall, our empirical results substantiate two pivotal conclusions: (1) \textbf{DataFlow enhances data quality:} DataFlow effectively transforms noisy, raw data into high-quality training signals, significantly enhancing model performance compared to raw retrieval; (2) \textbf{CAMEL has human-level data retrieval capability:} CAMEL exhibits autonomous data search and recall capabilities comparable to human experts, enabling fully automated curation of competitive training datasets from the open web.

\begin{table*}[t]
\centering
\small
\setlength{\tabcolsep}{3.5pt}
\caption{Comprehensive performance comparison. \texttt{ori10k} denotes raw data retrieved by CAMEL, while \texttt{syn10k} denotes the same data processed via DataFlow. Human means the data are collected by human experts.}
\label{tab:main_bench}
\resizebox{\textwidth}{!}{
\begin{tabular}{lcccccccc|ccc|ccc}
\toprule
\multirow{2}{*}{\textbf{Model}} & \multicolumn{8}{c|}{\textbf{Math}} & \multicolumn{3}{c|}{\textbf{Code}} & \multicolumn{3}{c}{\textbf{General}} \\
\cmidrule(lr){2-9} \cmidrule(lr){10-12} \cmidrule(lr){13-15}
& GSM8K & MATH & AMC23 & AIME24 & Minerva & Gaokao & Olympiad & \textbf{Avg.} & HumanEval & MBPP & \textbf{Avg.} & MMLU & C-EVAL & \textbf{Avg.} \\
\midrule
Qwen2.5-7B-Base
& 67.1 & 62.8 & 45.0 & 10.0 & 17.6 & 27.5 & 29.6 & 37.1
& 78.7 & 74.3 & 76.5
& 71.9 & 80.0 & 76.0 \\

\color{gray} Qwen2.5-7B-Instruct
& \color{gray} 92.4 & \color{gray} 75.1 & \color{gray} 47.5 & \color{gray} 10.0 & \color{gray} 34.9 & \color{gray} 48.4 & \color{gray} 40.6 & \color{gray} 49.8
& \color{gray} 81.7 & \color{gray} 79.4 & \color{gray} 80.6
& \color{gray} 71.8 & \color{gray} 79.6 & \color{gray} 75.7 \\

Qwen2.5-7B (Infinity-Instruct 10K)
& 30.9 & 40.2 & 25.0 & 3.3 & 9.2 & 27.5 & 21.8 & 22.6
& 77.4 & 77.8 & 77.6
& 71.8 & 79.9 & 75.9 \\
Qwen2.5-7B (Infinity-Instruct 1M)
& 82.0 & 50.6 & 27.5 & 0.0 & 22.1 & 30.8 & 20.0 & 33.3
& 78.0 & 78.0 & 78.0
& 72.2 & 79.4 & 75.8 \\
\midrule
Qwen2.5-7B-ori10k (CAMEL)
& 2.6 & 11.1 & 5.0 & 0.0 & 2.6 & 18.7 & 3.9 & 6.3
& 81.1 & 78.8 & \textbf{80.0}
& 72.0 & 80.2 & 76.1 \\
Qwen2.5-7B-syn10k (CAMEL+DataFlow)
& 88.5 & 72.9 & 52.5 & 13.3 & 35.3 & 34.1 & 39.1 & \textbf{48.0}
& 82.3 & 66.1 & 74.2
& 71.9 & 80.1 & 76.0 \\
Qwen2.5-7B-DataFlow-10k (Human+DataFlow)
& 88.2 & 73.8 & 47.5 & 16.7 & 30.9 & 31.9 & 37.6 & 46.7
& 80.5 & 76.7 & 78.6
& 72.1 & 80.2 & \textbf{76.2} \\
\bottomrule
\end{tabular}
}
\end{table*}

\begin{table}[t]
\centering
\small
\caption{Math PDF-to-VQA results. DataFlow converts CAMEL-retrieved PDFs into effective VQA supervision, improving visually grounded and Olympiad-style reasoning.}
\resizebox{0.8\textwidth}{!}{%
\begin{tabular}{lcccccc}
\toprule
Model & MMMU & OlympiadBench & MathVista\_mini & GSM8K & MATH & Avg\\
\midrule
Qwen3-8B-VL-Instruct & 64.3 & 57.7 & 70.3 & 94.7 & 79.4  & 73.3\\
Qwen3-8B-VL-Instruct + Syn-VQA & \textbf{66.7} & \textbf{64.3} & \textbf{71.4} & \textbf{95.5} & 79.4 & \textbf{75.5} \\
\bottomrule
\end{tabular}
}
\label{tab:math_vqa}
\end{table}

\begin{table}[t]
\centering
\small
\caption{Medical PDF-to-QA results. DataFlow-generated QA from CAMEL-retrieved textbooks significantly improves performance on biomedical benchmarks.}
\begin{tabular}{lcccc}
\toprule
Training Data & MedQA & BioASQ & PubMedQA & Avg\\
\midrule
Qwen2.5-7B-Instruct & 62.5 & 75.8 & 36.4 & 58.2\\
Qwen2.5-7B-Instruct + Syn-QA & 62.1 & \textbf{78.0} & \textbf{42.6} & \textbf{60.9}\\
\bottomrule
\end{tabular}
\label{tab:medical_qa}
\end{table}

\subsection{Collaborative Software Development}\label{subsec:chatdev}
\paragraph{Motivation}
To demonstrate the CAMEL framework's versatility in orchestrating complex, sequential multi-agent workflows, we reproduce the classic multi-agent system ChatDev~\cite{qian2024chatdev} as a representative case study. Software development is a natural stress test for agent frameworks because it requires (i) phase-to-phase dependency enforcement (each stage must strictly consume and comply with artifacts produced upstream), (ii) long-horizon context retention across multiple non-trivial decisions, and (iii) role-specialized coordination with stable behavioral constraints (e.g., separating planning, implementation, and verification). By replicating a waterfall-style development lifecycle under these constraints, we validate CAMEL's capability to bridge the gap between simple conversational tasks and logic-heavy autonomous engineering systems: CAMEL must maintain coherent intermediate specifications, preserve role discipline, and reliably route intermediate artifacts to subsequent phases without manual intervention. Therefore, this case study provides an appropriate testbed for evaluating CAMEL's ability to support structured, contract-driven multi-agent automation in realistic end-to-end pipelines.

\paragraph{Method}
We constructed a multi-agent workflow within CAMEL that replicates the Waterfall Model characteristic of ChatDev. The workflow is architected into four distinct sequential phases: Designing, Coding, Testing, and Documentation. We instantiated a team of seven communicative agents with specialized system prompts, comprising the CEO, CPO, CTO, CCO, Programmer, Code Reviewer and Software Test Engineer, which jointly span product planning, technical design, implementation, code review, and execution-level verification. These role interactions are executed via CAMEL's RolePlaying interface, which enforces role-specific dialogues and turn-bounded exchanges. Unlike simple dialogue loops, the phase transitions are governed by CAMEL's orchestration logic so that the output of one phase (e.g., technical design) becomes the strict input constraint for the next (e.g., implementation).

\paragraph{Experiment Setting}
All experiments were conducted using GPT-4o as the backbone model. We evaluate two settings: (i) our CAMEL-based reproduction of the ChatDev-style multi-agent waterfall workflow, and (ii) an LLM-API-only baseline that directly generates the software in a single pipeline without role playing or phase orchestration. Both settings were executed in the same local sandboxed environment with access to a local compiler and runtime for compilation and execution verification, while disabling external network access and third-party retrieval tools, ensuring that performance differences are attributable to orchestration rather than tooling. The evaluation dataset was sampled from the Software Requirement Description Dataset (SRDD)~\cite{qian2024chatdev}, covering five major categories: Education, Work, Life, Game, and Creation, further divided into 40 subclasses. We randomly sampled 3 unique task prompts from the 30 available in each subclass, resulting in a diverse and comprehensive test set of 120 distinct tasks.

\paragraph{Evaluation Metric}
We adopt a multi-faceted metric to assess generated software quality along four complementary dimensions. Completeness measures whether implementations are non-stub and structurally complete (e.g., avoiding trivial placeholders such as pass/ellipsis and providing runnable entry points when applicable). Executability is the fraction of generated projects that successfully compile and run under a local compiler/runtime, serving as a proxy for build-level correctness. Consistency measures semantic alignment between the generated implementation and the original requirements using embedding-based cosine similarity. We additionally report Richness, a structural complexity indicator computed from static code analysis signals (e.g., effective lines of code, number of Python files/modules, and counts of classes/functions/methods) and normalized to [0,1] per task. Finally, we report Quality as the average of the four metrics, reflecting balanced end-to-end performance across correctness, executability, alignment, and implementation breadth.

\paragraph{Results}
We compare our CAMEL-based reproduction of the ChatDev workflow against an LLM-API-only baseline that directly generates software without role playing or phase orchestration. The CAMEL workflow attains Completeness/Consistency/Executability/Richness of 0.7139/0.6801/0.7757/0.7756, resulting in an average Quality of 0.7363. In contrast, the LLM-API-only baseline reaches 0.7639/0.6924/0.8750/0.4526, yielding a lower Quality of 0.6959. Overall, CAMEL improves the final Quality by an absolute +0.0404, demonstrating a clear advantage of structured multi-agent orchestration over direct LLM API usage.

We further analyze the per-dimension behavior of the two settings. The LLM-API-only baseline obtains higher scores on Completeness, Consistency, and Executability. We attribute this gap to a systematic bias of these three metrics toward compact, single-file solutions: such outputs expose no cross-file dependencies or build-time failure modes, contain no unreferenced entry points, and exhibit high embedding-level similarity to the short requirement text. As a result, these metrics do not reliably distinguish minimal scripts from substantive software projects. This observation highlights the importance of Richness as a complementary dimension in our evaluation protocol: by quantifying structural complexity through static code analysis signals, Richness captures precisely the aspects of software quality that the other three metrics leave unaddressed, and thereby provides a more faithful measurement of whether a system delivers a full-fledged software project rather than a compact placeholder. Under this dimension, the seven-agent ChatDev workflow produces multi-file, modular implementations in which design, implementation, and testing artifacts are separated across roles and phases, yielding a pronounced Richness improvement of +0.3230 that indicates substantially greater implementation breadth and structural complexity. When all four dimensions are aggregated, the richer deliverables produced by CAMEL outweigh the differences on the other three metrics, yielding a higher overall Quality (+0.0404). These results demonstrate that CAMEL is capable of building strong and effective agents in the software-engineering domain.

\subsection{Long-Form Video Generation}
\label{subsec:longformvideogen}
\paragraph{Motivation.}
\begin{figure}[h]
    \centering
    \includegraphics[width=0.86\linewidth]{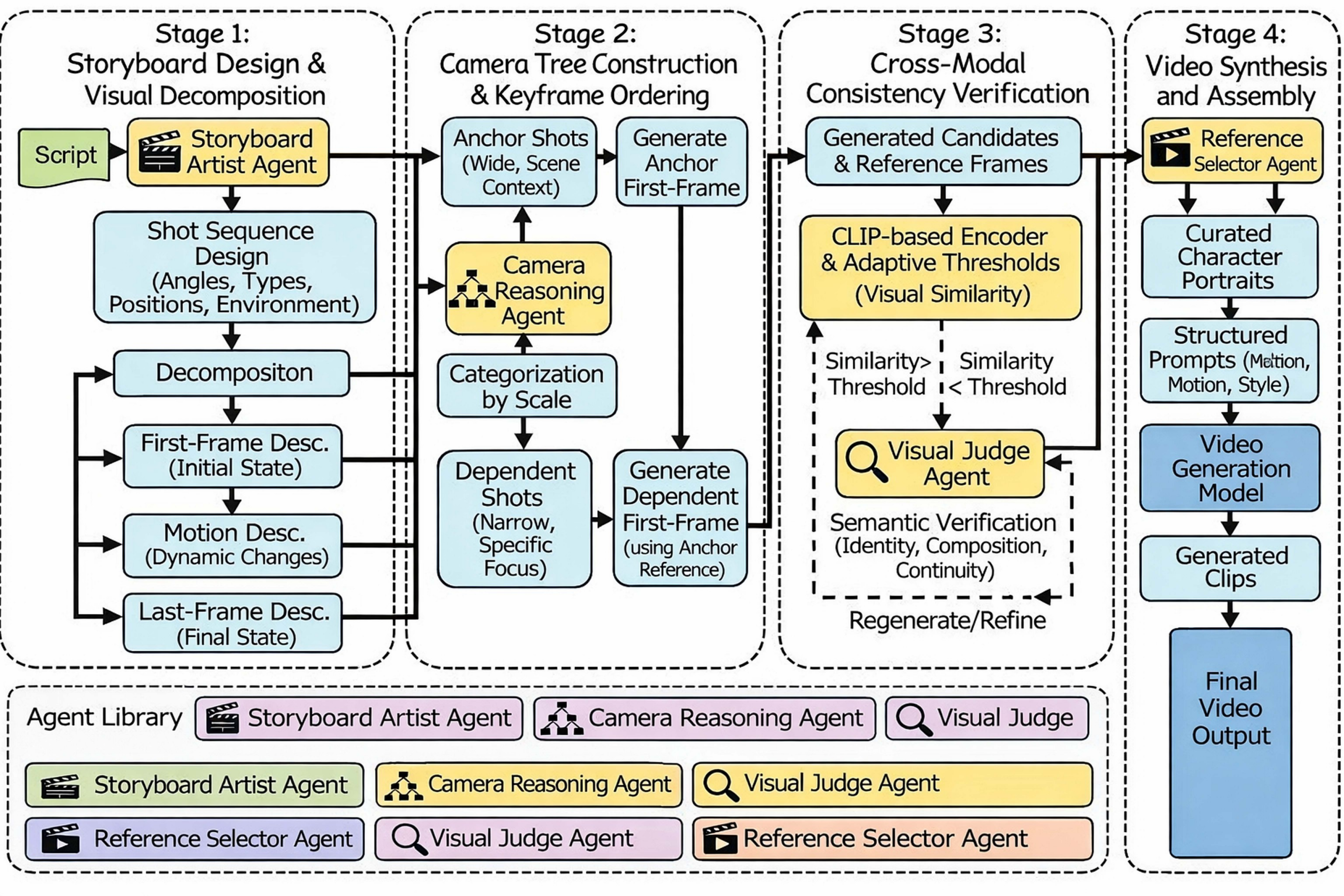}
    \caption{The Multi-Agent Pipeline of VideoCamel.}
    \label{fig:videocamel_pipeline}
\end{figure}
Long-form video generation from textual scripts presents unique challenges in semantic interpretation, scene planning, temporal coherence, and extended visual synthesis. Unlike short clip generation, creating multi-minute videos requires maintaining consistency in characters, environments, and narrative flow. This demands sophisticated coordination across multiple reasoning stages. This complexity makes the task an ideal benchmark for evaluating a multi-agent framework's ability to decompose creative workflows, ensure cross-modal consistency, and coordinate heterogeneous models. We therefore adopt script-to-video generation as an application scenario to demonstrate CAMEL's capabilities in long-horizon, multi-stage creative tasks.
\paragraph{Method.}

We construct a four-stage multi-agent workflow, illustrated in Figure~\ref{fig:videocamel_pipeline}, that progressively transforms textual scripts into coherent long-form videos, leveraging CAMEL's principles of modularity and statefulness.

\textbf{Stage 1 Storyboard Design and Visual Decomposition:} A \textit{Storyboard Artist Agent} analyzes the input script and designs a shot sequence following professional cinematic conventions. For each shot, the agent generates structured visual descriptions specifying camera angles, shot types (e.g., wide shot, close-up), character positions, and environmental elements. Subsequently, each shot description is decomposed into three components: a \textbf{first-frame description} capturing the initial static state, a \textbf{last-frame description} capturing the final state, and a \textbf{motion description} specifying dynamic changes. This decomposition enables fine-grained control over video synthesis.

\textbf{Stage 2 (Camera Tree Construction and Keyframe Ordering):} Since shots with different camera angles (e.g., establishing shots vs. close-ups) capture overlapping scene content, we construct a layered generation order to ensure visual consistency. A \textit{Camera Reasoning Agent} first analyzes all shot descriptions and categorizes them by shot scale (wide, medium, close-up). Wider shots that establish the scene environment are identified as \textbf{anchor shots},
while narrower shots focusing on specific characters or objects are marked as \textbf{dependent shots} that require scene context from their corresponding anchors.

During keyframe generation, anchor shots generate their first-frame images first as visual references for dependent shots: The image generator receives both the close-up description and the anchor shot's first-frame image at the same time, ensuring that background elements, lighting, and environmental details remain consistent across different camera angles. This layered generation strategy prevents the common failure mode where independently generated shots exhibit inconsistent scene appearance.

\textbf{Stage 3 Cross-Modal Consistency Verification:} To ensure visual coherence across shots, we implement a dual-layer cross-modal retrieval mechanism. First, a CLIP-based encoder computes visual similarity between reference and candidate frames. We apply adaptive thresholds based on the camera angle change; when similarity falls below the threshold, a \textit{Visual Judge Agent} performs semantic verification by comparing image pairs and determining whether character identity, scene composition, and narrative continuity are preserved. This agent-guided verification loop iterates until consistency criteria are met.

\textbf{Stage 4 Video Synthesis and Assembly:} A \textit{Reference Selector Agent} curates character portraits and scene references for each shot based on visible characters and inherited camera information. The selected references, along with structured prompts containing first-frame constraints, motion descriptions, and stylistic requirements, are passed to the video generation model. Generated clips are validated and concatenated into the final video output.

Throughout this pipeline, CAMEL's stateful context management ensures that character portraits, camera relationships, and intermediate frames persist across stages, enabling coherent long-form video synthesis without manual intervention.

\paragraph{Experimental Setting.}
We evaluate VideoCamel on \textbf{ViStoryBench} \cite{zhuang2025vistorybenchcomprehensivebenchmarksuite}, a benchmark designed for story-driven long video generation. Following prior work, we adopt the ViStoryBench-Lite setting, which includes diverse narrative prompts with multi-scene structure. VideoCamel is compared against representative baselines, including single-model pipelines and recent agent-based video generation systems. Evaluation is conducted using automated metrics covering prompt alignment, cross-scene consistency, and visual quality, with all scores averaged across benchmark samples.

\paragraph{Results.}
Quantitative results on ViStoryBench are summarized in Table~\ref{tab:vistorybench}.
VideoCamel achieves the \textbf{highest OCCM score}, indicating superior object count consistency across scenes, and significantly outperforms all baselines on prompt alignment metrics for \textit{character-action} and \textit{scene} adherence.
Its cross-scene consistency scores (Cross-CIDS and Cross-CSD) are lower than those of diffusion-based methods. This is primarily due to the image-to-video paradigm, where shots are synthesized from independently generated keyframes. However, VideoCamel preserves strong semantic alignment and narrative coherence through structured multi-agent planning.
Human evaluation further confirms that VideoCamel achieves the highest visual fidelity (VF) and temporal smoothness (TS), demonstrating superior perceptual quality.

These results highlight the effectiveness of CAMEL-style multi-agent planning and verification for improving narrative fidelity in long-form video generation, while revealing trade-offs between global consistency and staged generation pipelines.

\begin{table}
\centering
\caption{Comparison on ViStoryBench across consistency, prompt alignment, and human evaluation metrics.}
\label{tab:vistorybench}
\resizebox{\linewidth}{!}{
\begin{tabular}{ccccccccc}
\toprule
\multirow{2}{*}{Method}
& \multicolumn{2}{c}{Consistency (0--100)$\uparrow$}
& Count
& \multicolumn{3}{c}{Prompt Alignment (0--4)$\uparrow$}
& \multicolumn{2}{c}{Human Eval. (1--5)$\uparrow$} \\
\cmidrule(lr){2-3} \cmidrule(lr){4-4} \cmidrule(lr){5-7} \cmidrule(lr){8-9}
& Cross-CIDS & Cross-CSD & OCCM
& Char-Act & Scene & Camera
& VF & TS \\
\midrule
GPT-4o (DALL-E 3)          & 32.57 & 20.13 & 52.28 & 1.70 & 1.48 & 2.59 & 3.95 & 2.96 \\
Gemini 1.5 Pro (DALL-E 3) & 32.67 & 21.38 & 63.47 & 2.47 & 1.92 & 2.85 & 3.88 & 2.61 \\
Doubao (DALL-E 3)         & 30.98 & 18.63 & 46.35 & 1.96 & 1.60 & 2.82 & 3.91 & 2.74 \\
\midrule
StoryAdapter   & 38.91 & 29.32 & 36.33 & 0.84 & 0.76 & 2.66 & 3.65 & 3.40 \\
StoryDiffusion & \textbf{39.66} & 32.38 & 36.76 & 1.22 & 1.08 & 2.89 & 3.72 & 3.55 \\
UNO            & 38.56 & 33.13 & 59.39 & 1.11 & 1.08 & \textbf{3.07} & 3.80 & 3.62 \\
MovieAgent     & 39.24 & \textbf{34.22} & 65.44 & 1.11 & 1.06 & 3.05 & 3.85 & 3.75 \\
\midrule
\textbf{Camel (Ours)}
               & 29.59 & 31.62 & \textbf{86.11}
               & \textbf{3.20} & \textbf{3.64} & 2.95
               & \textbf{4.02} & \textbf{3.98} \\
\bottomrule
\end{tabular}
}
\end{table}

\subsection{Scholarly Video Abstract Generation}
\label{subsec:preacher_reproduction}
\paragraph{Motivation}
Short \textit{scholarly video abstracts} (e.g., 60--120 seconds) are increasingly adopted to communicate academic work in a concise and accessible form. Unlike slide-aligned presentation generation, video abstracts emphasize \textbf{content compression}, \textbf{story-driven scene planning}, and \textbf{scientific faithfulness} under strict duration constraints. These requirements make the task particularly sensitive to long-horizon planning errors and hallucinated claims.

To study this setting, we reproduce a representative multi-agent paper-to-video-abstract pipeline, \textbf{Preacher}\cite{liu2025preacherpapertovideoagentic}, using the CAMEL framework. Our implementation focuses on \textbf{scholarly video abstract generation}, where the output is a grounded narration paired with explicit scene plans and visual specifications, rather than slide-based presentation assembly. CAMEL is used to orchestrate specialized agents for planning, grounding, and iterative verification.

\paragraph{Method}
We implement a multi-agent workflow in CAMEL that transforms an academic paper into a storyboarded video abstract with grounded narration and scene-level generation instructions. The core is collaboration between ChatAgents, in particular a planner, a detailer, and a critic agent, communicating via BaseMessage. The workflow follows a \textit{plan--verify--render} paradigm: the system first produces a structured plan, iteratively verifies and revises it with critics, and then renders video clips that are again checked against the plan. Then we evaluate both the final video abstracts and the intermediate key-scene plans.

\textbf{Experimental Setting.}
We evaluate on a benchmark of 40 papers spanning five fields. For each method, we instantiate the language backbone with GPT-4.1 and Gemini-3-Flash and report results under both backbones. We compare against (i) a \textbf{vanilla LLM baseline} using direct prompting without explicit agent specialization, (ii) an end-to-end baseline that directly decomposes each paper into key scenes using a single LLM and then generates fixed 5-second clips per scene for concatenation, and (iii) an agentic baseline (Preacher) implemented in CAMEL.
We also evaluate the intermediate key-scene plan because it acts as the \textit{control interface} that determines what will be rendered. Plan errors such as missing evidence, unclear prompts, or budget violations can propagate to the final video even when the renderer is strong.

\begin{itemize}
\item \textbf{LLM-based subjective evaluation.}
Using GPT-4.1 as an evaluator, we assess generated video abstracts along four dimensions: \textbf{Accuracy}, \textbf{Professionalism}, \textbf{Aesthetic Quality}, and \textbf{Alignment} with the source paper (1--5 scale). For key-scene plans, the judge assigns 1--5 scores on Accuracy, Alignment, and Professionalism using the same definitions but applied to the planned narration and specifications, and additionally \textbf{Compatibility}, defined as plan executability by a text-to-video backend and operationalized by field completeness, budget compliance, and prompt specificity.

\item \textbf{Model-based automatic metrics.}
We additionally report CLIP cosine similarity between video keyframes and paper-text embeddings. CLIPSim is computed as the mean cosine similarity between each sampled frame CLIP image embedding and a CLIP text embedding derived from the video narration, averaged over 60 uniformly sampled frames. We also report aesthetic scores computed using the LAION Aesthetic Predictor, defined as the mean predicted aesthetic score over the same sampled frames.
\end{itemize}

\paragraph{Results}
Table~\ref{tab:paper2video_video_results} summarizes final video quality and plan quality across methods and backbones, and Table~\ref{tab:paper2video_planning_results} reports efficiency statistics.  We further conduct a RAG ablation to isolate the contribution of retrieval grounding. Specifically, we compare the full Preacher pipeline with a \textbf{Preacher (w/o RAG)} variant while keeping the backbone and all other components unchanged. This comparison allows us to examine whether grounding planning and reflection in retrieved paper evidence improves not only the final generated videos, but also the intermediate planning process. In particular, differences in key-scene Accuracy, Compatibility, and Alignment reflect the effect of RAG on reducing planning drift and producing more evidence-grounded and executable scene specifications, while corresponding changes in final-video metrics indicate whether these planning improvements propagate to downstream rendering quality. Together, the ablation helps distinguish errors caused by insufficient evidence grounding during planning from those introduced during video rendering.

\begin{table}[H]
  \centering
  \setlength{\tabcolsep}{3pt}
  \renewcommand{\arraystretch}{1.15}
  \small
  \caption{\textbf{Results under two language backbones.} LLM evaluation uses 1--5 scores where applicable.}
  \label{tab:paper2video_video_results}
  \resizebox{\linewidth}{!}{
  \begin{tabular}{c|c|cccc|cc|cccc}
    \toprule
    \multirow{2}{*}{Method} & \multirow{2}{*}{Backbone} &
    \multicolumn{4}{c|}{LLM-Judge (Final Video) $\uparrow$} &
    \multicolumn{2}{c|}{Auto (Final Video) $\uparrow$} &
    \multicolumn{4}{c}{LLM-Judge (Key Scene Plan) $\uparrow$} \\
    \cline{3-6}\cline{7-8}\cline{9-12}
    & & Acc & Prof & Aesth & Align & CLIPSim & AesScore & Acc & Prof & Compat & Align \\
    \midrule

    \multicolumn{12}{l}{\textit{Baselines}} \\
    Vanilla LLM (direct) & GPT-4.1        & 3.97 & 3.55 & 2.76 & 3.82 & 0.71 & 4.99 & 3.74 & 3.74 & 3.70 & 3.77 \\
                         & Gemini-3-Flash-preview & 3.97 & 3.65 & 2.73 & 3.87 & 0.70 & 4.98 & 3.79 & 3.75 & 3.73 & 3.69 \\
    End-to-end (LLM$\rightarrow$T2V) & GPT-4.1        & 3.83 & 3.56 & 2.68 & 3.80 & 0.71 & 5.00 & 3.80 & 3.71 & 3.66 & 3.82 \\
                                    & Gemini-3-Flash-preview & 3.91 & 3.60 & 2.72 & 3.89 & 0.71 & 4.99 & 3.75 & 3.73 & 3.66 & 3.70 \\
    \midrule

    \multicolumn{12}{l}{\textit{Agentic}} \\
    Preacher (CAMEL-no-RAG) & GPT-4.1        & 3.86 & 3.60 & 2.75 & 3.74 & 0.49 & 5.00 & 3.79 & 3.78 & 3.74 & 3.71 \\
                              & Gemini-3-Flash-preview & 3.93 & 3.63 & 2.77 & 3.85 & 0.54 & 4.99 & 3.99 & 3.75 & 3.74 & 3.97 \\
    \midrule

    \multicolumn{12}{l}{\textit{Ours}} \\
    CAMEL (Ours) & GPT-4.1        & 3.86 & 3.57 & 2.72 & 3.84 & 0.48 & 5.00 & 3.83 & 3.72 & 3.70 & 3.80 \\
                 & Gemini-3-Flash-preview & 3.90 & 3.58 & 2.70 & 3.84 & 0.49 & 5.00 & 3.77 & 3.77 & 3.65 & 3.75 \\
    \bottomrule
  \end{tabular}}
\end{table}

\begin{table}[H]
  \centering
  \setlength{\tabcolsep}{4pt}
  \renewcommand{\arraystretch}{1.15}
  \small
  \caption{\textbf{Efficiency for each method--backbone pair.} Tokens aggregate all LLM calls across the pipeline.}
  \label{tab:paper2video_planning_results}
  \resizebox{\linewidth}{!}{
  \begin{tabular}{c|c|cccc}
    \toprule
    Method & Backbone & Avg In Tok $\downarrow$ & Avg Out Tok $\downarrow$ & Avg Total Tok $\downarrow$ & Avg Time (s) $\downarrow$ \\
    \midrule

    \multicolumn{6}{l}{\textit{Baselines}} \\
    Vanilla LLM (direct) & GPT-4.1        & -- & -- & 5866   & 11   \\
                         & Gemini-3-Flash-preview & -- & -- & 5962   & 16   \\
    End-to-end (LLM$\rightarrow$T2V) & GPT-4.1        & -- & -- & 88855  & 10   \\
                                    & Gemini-3-Flash-preview & -- & -- & 134130 & 16   \\
    \midrule

    \multicolumn{6}{l}{\textit{Agentic}} \\
    Preacher (CAMEL-no-RAG) & GPT-4.1        & 48420 & 2619 & 51039 & 77   \\
                              & Gemini-3-Flash-preview & 49846 & 9952 & 59798 & 119  \\
    \midrule

    \multicolumn{6}{l}{\textit{Ours}} \\
    CAMEL (Ours) & GPT-4.1        & 8410 & 2920 & 11330  & 19.3 \\
                 & Gemini-3-Flash-preview & 8634 & 3049 & 11683 & 16.8 \\
    \bottomrule
  \end{tabular}}
\end{table}

We conducted a human evaluation and a human--LLM correlation analysis on a 40-sample test set. Three volunteers independently rated the final videos across four dimensions, and their scores were averaged to obtain the final human rating. We then quantified agreement among (1) human-only evaluators and (2) LLM-based evaluators, including GPT-4.1 and Gemini-3-Flash. The results are summarized in Table~\ref{tab:preacher_human_llm_agreement}. The results show that  LLMs achieve agreement with expert ratings comparable to human evaluators, and in some cases slightly higher. This indicates that LLMs can serve as reliable judges rather than introducing additional bias.

\begin{table}[t]
\centering
\caption{Agreement analysis between human evaluators and LLM judges on the 40-sample test set.}
\label{tab:preacher_human_llm_agreement}
\begin{tabular}{lc}
\toprule
Evaluation Group & Agreement Score \\
\midrule
Human-only (Fleiss' Kappa) & 0.72 \\
Human + GPT-4.1 (Fleiss' Kappa) & 0.69 \\
GPT-4.1 vs Gemini-3-Flash (Spearman) & 0.81 \\
GPT-4.1 vs GPT-4.1 (Spearman) & 0.92 \\
\bottomrule
\end{tabular}
\end{table}

Overall, CAMEL Preacher matches the reproduced pipeline in end-to-end video abstract quality while providing a cleaner agent decomposition and stronger modularity. Scene-level results indicate that \textbf{progressive planning} significantly improves factual accuracy and alignment by mitigating long-horizon context drift. Retrieval grounding and multi-agent reflection further reduce scientific inconsistencies before costly video rendering, validating CAMEL's abstraction and message delivery mechanism as an effective framework for reproducible and verifiable video-abstract generation.

\subsection{Paper to Poster}
\label{subsec:paper2post}
\paragraph{Motivation} Academic poster generation requires compressing long-context interleaved documents into a single, visually coherent page. This task presents significant hurdles, including hierarchical understanding of scientific text, multimodal alignment of figures and tables, and spatial reasoning to prevent layout overflow. Therefore, the benchmark serves as an appropriate testbed for evaluating CAMEL's multi-agent orchestration capabilities and its capacity to manage complex, multimodal document understanding tasks under stringent output constraints.

\paragraph{Method}
We reproduce the PosterAgent pipeline using the CAMEL framework, implementing the "top-down" design philosophy through a series of specialized agents coordinated via CAMEL's agent interfaces.

\textbf{(1) Parser Agent:} This component is implemented as a CAMEL \texttt{BaseAgent} that utilizes the \textsc{Marker} and \textsc{Docling} tools to convert PDF pages into Markdown. It structures this data into a JSON asset library containing section synopses and indexed visual assets.

\textbf{(2) Planner Agent:} Leveraging CAMEL's \texttt{role\_playing} paradigm, this agent performs semantic asset matching to pair figures with text. It subsequently generates a binary-tree layout to define bounding boxes while preserving reading order and aspect ratios.

\textbf{(3) Painter--Commenter Loop:} This iterative refinement process is managed by a CAMEL-based cooperative loop. The \textit{Painter} (a \texttt{ChatAgent}) generates executable \texttt{python-pptx} code to render panels, while the \textit{Commenter} (a VLM-augmented agent) evaluates the rendered output against in-context references to provide feedback on overflow or alignment.

\paragraph{Experiment Setting}
We evaluate CAMEL on the Paper2Poster benchmark, which contains 100 paper--poster pairs from recent AI conferences (NeurIPS, ICML, ICLR 2022--2024). Input papers average 22.6 pages ($\sim$20K tokens) with 22.6 figures, while author-designed posters contain $\sim$774 words and 8.7 figures, representing a $14.4\times$ textual compression ratio. We compare two PosterAgent variants: \texttt{PosterAgent-4.1} (GPT-4.1 for both LLM and VLM commenter) and \texttt{PosterAgent-4.1-mini} (GPT-4.1-mini for both components).

\paragraph{Evaluation Metric}
The Paper2Poster benchmark~\cite{paper2poster} employs four complementary evaluation dimensions:
\begin{itemize}[leftmargin=*, itemsep=2pt]
    \item \textit{Visual Quality}: Visual Similarity (CLIP embedding similarity to author-designed posters) and Figure Relevance (CLIP similarity between figures and their corresponding text sections).
    \item \textit{Textual Coherence}: Perplexity (PPL) under Llama-2-7B, measuring language fluency.
    \item \textit{VLM-as-Judge}: GPT-4o rates posters on 6 criteria, i.e., 3 aesthetic (Element Quality, Layout Balance, Engagement) and 3 informational (Clarity, Content Completeness, Logical Flow), each scored 1--5.
    \item \textit{PaperQuiz}: 100 multiple-choice questions (50 verbatim, 50 interpretive) are generated per paper using o3. Six VLMs then answer the quiz based solely on the poster image, simulating diverse reader expertise levels. A density-augmented score penalizes overly verbose posters.
\end{itemize}

\begin{table}[t]
\centering
\caption{Evaluation results on the Paper2Poster benchmark. Vis.~Sim.~= Visual Similarity, PPL = Perplexity, Fig.~Rel.~= Figure Relevance. VLM-as-Judge scores are averaged across aesthetic and information dimensions.}
\label{tab:paper2poster_results}
\resizebox{\textwidth}{!}{%
\begin{tabular}{c ccc ccc c}
\toprule
\multirow{2}{*}{\textbf{Method}} & \multicolumn{3}{c}{\textbf{Visual \& Text Quality}} & \multicolumn{3}{c}{\textbf{VLM-as-Judge}} & \multirow{2}{*}{\textbf{PaperQuiz}$\uparrow$} \\
\cmidrule(lr){2-4} \cmidrule(lr){5-7}
 & Vis.~Sim.$\uparrow$ & PPL$\downarrow$ & Fig.~Rel.$\uparrow$ & Aesthetic$\uparrow$ & Information$\uparrow$ & Overall$\uparrow$ & \\
\midrule
\textit{Oracle} \\
GT Poster & \textbf{1.00} & 11.26 & 0.21 & \textbf{3.56} & \textbf{3.98} & \textbf{3.77} & 111.78 \\
\midrule
\textit{PosterAgent} \\
\texttt{PosterAgent-4.1} & \underline{0.76} & \textbf{9.74} & \underline{0.24} & \underline{3.01} & \underline{3.77} & \underline{3.39} & \underline{112.64} \\
\texttt{PosterAgent-4.1-mini} & \underline{0.76} & \underline{11.12} & \textbf{0.25} & 1.61 & 3.74 & 2.68 & \textbf{117.73} \\
\bottomrule
\end{tabular}%
}
\end{table}

\paragraph{Results}
Table~\ref{tab:paper2poster_results} presents the evaluation results. We highlight several key findings:

\textbf{(1) Strong visual and textual quality:} Both PosterAgent variants achieve high visual similarity (0.76) to human-designed posters, with \texttt{PosterAgent-4.1} producing particularly fluent text (PPL 9.74). The high figure relevance scores (0.24--0.25) indicate effective alignment between visual and textual content.

\textbf{(2) Effective information preservation:} The PaperQuiz scores (112.64 and 117.73) exceed those of human-designed posters (111.78), demonstrating that the multi-agent pipeline successfully distills and presents key information from long-context papers in a reader-accessible format.

\textbf{(3) Modular and scalable architecture:} Built upon CAMEL, PosterAgent showcases the framework's capacity to orchestrate specialized agents, i.e., Parser, Planner, Painter, and Commenter, for complex, long-horizon, multimodal generation tasks. The modular design enables seamless replacement of backbone models, as evidenced by comparable performance between \texttt{PosterAgent-4.1} and the more cost-effective \texttt{PosterAgent-4.1-mini}.

In sum, these results demonstrate that CAMEL can build strong, effective agents for multimodal document generation.

\subsection{Paper to Video}
\label{subsec:paper2vid}
\paragraph{Motivation}
Building on the CAMEL framework, we reproduce PaperTalker~\cite{paper2video}, a multi-agent framework that automatically converts academic papers into ready-to-use presentation videos.  Unlike natural video generation, presentation video generation poses distinctive challenges, including structured inputs from research papers, dense multimodal content, and the need to coordinate multiple tightly aligned channels such as slides, subtitles, speech, and a human talker.
Experimental results on Paper2Video~\cite{paper2video} demonstrate CAMEL's strong capability in addressing complex real-world agentic task that require collaboration and integration among heterogeneous agents, including VLMs, LLMs, and video generation models.

\paragraph{Method}
We reproduce PaperTalker implemented within the CAMEL framework that automatically converts academic papers into ready-to-use presentation videos. The pipeline consists of four cooperative builders: \textbf{(i) Slide Builder}, implemented using the \textit{ChatAgent} interface, synthesizes presentation slides directly from the paper by generating {\LaTeX} Beamer code; \textbf{(ii) Subtitle Builder}, realized with the same \textit{ChatAgent} interface, employs a VLM-based agent to generate narration subtitles together with sentence-level visual-focus prompts conditioned on the generated slides; \textbf{(iii) Cursor Builder} then transforms these visual-focus prompts into temporally aligned on-screen cursor trajectories by combining a GUI grounding model~\cite{ui-tars} with WhisperX~\cite{whisperx}; and \textbf{(iv) Talker Builder} integrates personalized text-to-speech~\cite{f5} with a talking-head generation model~\cite{hallo2} to produce a realistic speaker video conditioned on a reference voice and portrait, while enabling slide-wise parallel generation for improved efficiency.

\paragraph{Experiment Setting}
We evaluate PaperTalker implemented within the CAMEL framework on the Paper2Video benchmark. The baselines fall into two categories: (i) end-to-end methods~\cite{wan, veo3} that directly generate presentation videos from paper-derived prompts; (ii) multi-agent frameworks~\cite{pptagent,presentagent} that compose slides and text-to-speech into presentation videos which directly use LLM APIs. In addition to these baselines, we evaluate PaperTalker and its variants within the CAMEL framework. For the VLMs, we choose \textit{GPT-4.1}.

\paragraph{Evaluation Metric}
Following~\cite{paper2video}, we evaluate presentation videos using four audience-centric metrics: \textbf{PresentQuiz} for knowledge conveyance, \textbf{Meta Similarity} and \textbf{PresentArena} for alignment with human-made presentations, and \textbf{IP Memory} to assess whether a presentation video helps the recall of the author's work.

\begin{table*}[t]
  \centering
  \footnotesize
  \caption{\textbf{Detailed evaluation result of Paper2Video across baselines.} $\text{PaperTalk}^{*}$ represents a simple version without presenter and cursor. \textbf{Bold} and \underline{Underline} indicate the best and the second best, respectively.}
  \label{tab:main_result}

  \begin{tabular}{l c c c c c c c}
    \toprule
    \multirow{2}{*}{Method} &
    \multicolumn{2}{c}{Similarity$\uparrow$} &
    \multirow{2}{*}{Arena$\uparrow$} &
    \multicolumn{2}{c}{PresentQuiz Acc.$\uparrow$} &
    \multirow{2}{*}{IP Memory$\uparrow$} &
    \multirow{2}{*}{Avg. Dur.(s)}\\
    \cmidrule(lr){2-3}\cmidrule(lr){5-6}
    & Speech & Content & & Detail & Under.\\
    \midrule
    HumanMade & \textbf{1.00} & \textbf{5.00} & \textbf{50.0\%} & 0.738 & 0.908 & \textbf{52.4\%} & 375.15\\
    \midrule
    \rowcolor{gray!20} Wan2.2~\cite{wan} & NA & NA & 1.1\% & 0.251 & 0.551 & 11.5\% & 4.00\\
    \rowcolor{gray!20} Veo3~\cite{veo3} & 0.133 & NA & 1.2\% & 0.367 & 0.585 & 31.3\% & 8.00\\
    PresentAgent\textsubscript{QWEN}~\cite{presentagent} & 0.045 & 0.24 & 1.2\% & 0.404 & 0.625 & 10.4\% & 494.06\\
    PresentAgent\textsubscript{GPT4.1}~\cite{presentagent} & 0.045 & 1.47 & 2.0\% & 0.548 & 0.654 & 12.5\% & 430.20\\
    \midrule
    PaperTalk\textsubscript{QWEN} & \underline{0.646} & 1.66 & 10.8\% & 0.635 & 0.863 & 39.5\% & 190.05\\
    $\text{PaperTalk\textsubscript{GPT4.1}}^{*}$ & \underline{0.646} & \underline{1.97} & 15.2\% & \underline{0.835} & \underline{0.949} & \underline{37.5\%} & 234.36\\
    PaperTalk\textsubscript{GPT4.1} & \underline{0.646} & \underline{1.97} & \underline{17.0}\% & \textbf{0.842} & \textbf{0.951} & \textbf{50.0\%} & 234.36\\
    \bottomrule
  \end{tabular}
\end{table*}

\paragraph{Results}
Overall,  as shown in Table~\ref{tab:main_result}, comprehensive evaluations demonstrate the effectiveness of PaperTalker built on the CAMEL framework. Specifically, (i) \textbf{Meta Similarity} shows that PaperTalker \textbf{aligns most closely with human-made presentations} in both speech and slide content.
(ii) \textbf{PresentArena} indicates that PaperTalker achieves the highest pairwise winning rate, \textbf{reflecting superior overall presentation quality}.
(iii) \textbf{PresentQuiz} demonstrates that PaperTalker \textbf{conveys paper knowledge most effectively} within shorter durations.
(iv) \textbf{IP Memory} further confirms that an author-consistent talker significantly \textbf{enhances audience recall}. These results demonstrate that CAMEL effectively enables collaboration and integration among heterogeneous agents to solve complex real-world tasks.

\subsection{Simulating Population Decision Dynamics}
\paragraph{Motivation}
This framework \cite{mi2025mf} addresses the problem of generating quantitatively faithful multi-agent social dynamics using large language models. Existing multi-agent simulations focus primarily on narrative plausibility and handcrafted role descriptions, but they do not match real-world population behavior on measurable axes such as rumor diffusion patterns, sentiment trajectories, stance shifts, or temporal activation patterns. In contrast, traditional supervised modeling of user behavior treats each action as an independent sample, ignoring the evolving interactions among individuals.

There exists a capability gap: no existing approach can scale to thousands of heterogeneous agents while maintaining alignment with real temporal population statistics. The proposed framework fills this gap by introducing a mean-field multi-agent formulation that models the bidirectional influence between individuals and the collective \cite{zhao2024mean,mi2025learning}. Instead of enumerating pairwise interactions, it compresses global social dynamics into a shared textual population signal, enabling large-scale, temporally coherent behavior generation that mirrors real human populations.
\paragraph{Method}
The framework establishes a multi-agent workflow composed of two interacting LLM-based components that together generate population-level behavioral trajectories. We realize this goal through the CAMEL framework. The \textbf{Individual Policy Layer} provides a unified decision model shared across all agents. For each agent $i$ at time $t$, the policy model reads the agent's textual state $s_i^t$, which includes profile information, contextual details, and recent actions, along with the current population signal $m_t$. From this input, it produces a textual action $a_i^t$ such as a comment, sentiment expression, or rumor stance. Agent heterogeneity is fully encoded in their states, eliminating any need for model duplication.

The \textbf{Mean Field (Population) Layer} $\mu$ functions as a population summarizer. It updates the global signal according to
\[
m_t = \mu(m_{t-1}, \vec{s}_{t-1}, \vec{a}_{t-1}),
\]
compressing the previous timestep's states $\vec{s}_{t-1}$ and actions $\vec{a}_{t-1}$ into a concise textual representation of collective behavior $m_t$, such as overall public mood or rumor prevalence. This signal is broadcast to all agents at the next timestep and serves as shared context for subsequent decision making.

These two components are implemented using CAMEL interfaces such as ChatAgent and operate within a recurrent temporal loop. At each timestep, a subset of agents $N_t$ becomes active and produces actions conditioned on their states and the current population signal. The resulting action set $\vec{a}_t$ drives the update of the next population signal $m_{t+1}$ and determines the transition of agent states to $\vec{s}_{t+1}$ through a textual environment update mechanism. This iterative agent--population feedback process yields scalable and coherent simulations of social dynamics over long horizons.

\paragraph{Experiment Setting}
To validate the performance of MF-LLM based on CAMEL, we conduct experiments on the WEIBO corpus \cite{ma2016detecting}, a large-scale dataset containing user reactions to real-world events. The corpus spans multiple topical domains, including Crime, Culture, Health, News, Politics, Sports, and Technology, and provides timestamped user comments and metadata that support the construction of realistic multi-agent social scenarios. We compare our method (denoted as \texttt{mf}) against the following LLM-based baselines:
\begin{itemize}
    \item \textbf{Popular-action prompting (\texttt{hot})}: The LLM is prompted with the current state together with the most popular actions taken by other agents, following prior LLM-based social simulation methods~\cite{yang2024oasis,mou2024unveiling}.
    \item \textbf{Recent-action prompting (\texttt{pre})}: The LLM is prompted with the current state together with the recent actions of other agents, following methods that model social behavior using recent interaction histories~\cite{zhang-etal-2025-trendsim,piao2025agentsociety}.
\end{itemize}

\paragraph{Evaluation Metric}
Evaluation is performed at both the individual action level and the population distribution level. At the individual level, each generated and ground-truth action is annotated along eight semantic dimensions: rumor behavior, sentiment, attitude, behavior type, stance, belief, subjectivity, and intent. Performance is measured using macro and micro F1 scores. At the population level, predicted and real distributional trajectories are compared using KL divergence, Wasserstein distance, dynamic time warping (DTW), and negative log-likelihood (NLL), which jointly assess the alignment of generated collective dynamics with real temporal behavior patterns.
\begin{figure}[!htbp]
    \centering
    \includegraphics[width=0.9\linewidth]{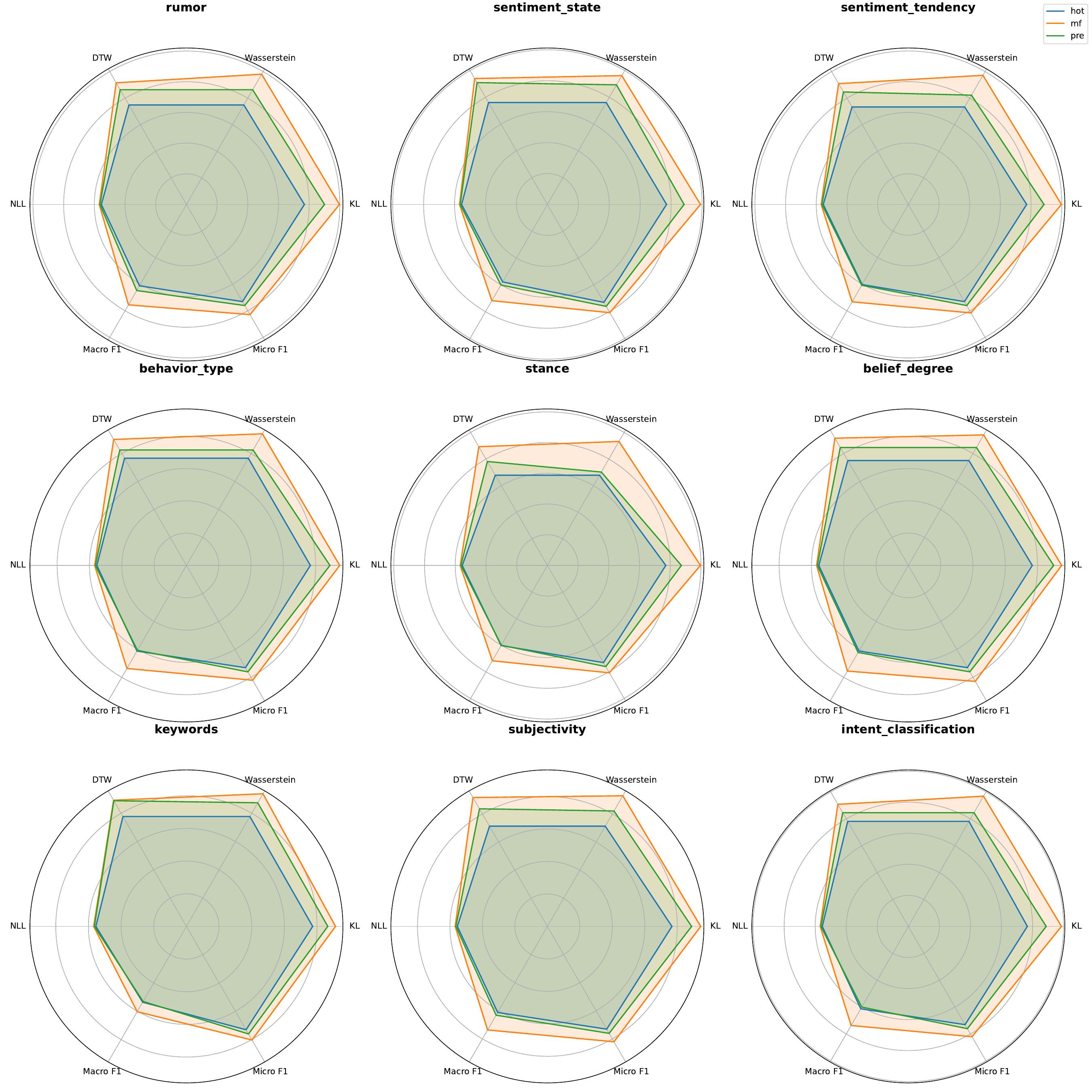}
    \caption{Radar plot comparing MF-LLM and baselines. KL divergence (KL), Wasserstein distance (Wasserstein), Dynamic Time Warping Distance (DTW), Negative Log-Likelihood (NLL), Macro F1 and Micro F1.}
    \label{fig:mean_field_radar}
\end{figure}
\paragraph{Results} Experimental results (Figure \ref{fig:mean_field_radar}) shows that the proposed framework consistently produces population-level trajectories that closely follow real social dynamics across multiple semantic dimensions.
In particular, the generated distributions over rumor behavior, sentiment, stance, and intent exhibit strong alignment with ground-truth data throughout the temporal horizon, indicating that the agent--population feedback mechanism effectively captures collective evolution rather than isolated actions.

At the individual level, the framework achieves stable macro and micro F1 performance across all annotated dimensions, suggesting that conditioning agent decisions on the shared population signal does not sacrifice local behavioral fidelity. At the population level, distributional metrics such as KL divergence, Wasserstein distance, and dynamic time warping demonstrate improved alignment with real trajectories over time, reflecting accurate reproduction of both instantaneous proportions and long-term temporal trends. On the KL divergence metric, the CAMEL-based implementation significantly outperforms direct LLM API usage (0.149 vs. 0.645), which may be attributed to CAMEL's agent-level memory and state mechanisms that better integrate historical population dynamics.

Overall, these results indicate that modeling social dynamics through a mean-field population signal enables scalable multi-agent simulations that preserve both individual semantic correctness and emergent collective behavior. These results demonstrate that CAMEL is capable of building strong and effective agents in the social simulation.

\subsection{Customizable Role-Playing}
\paragraph{Motivation}
\begin{figure}[!htbp]
    \centering
    \includegraphics[width=0.99\linewidth]{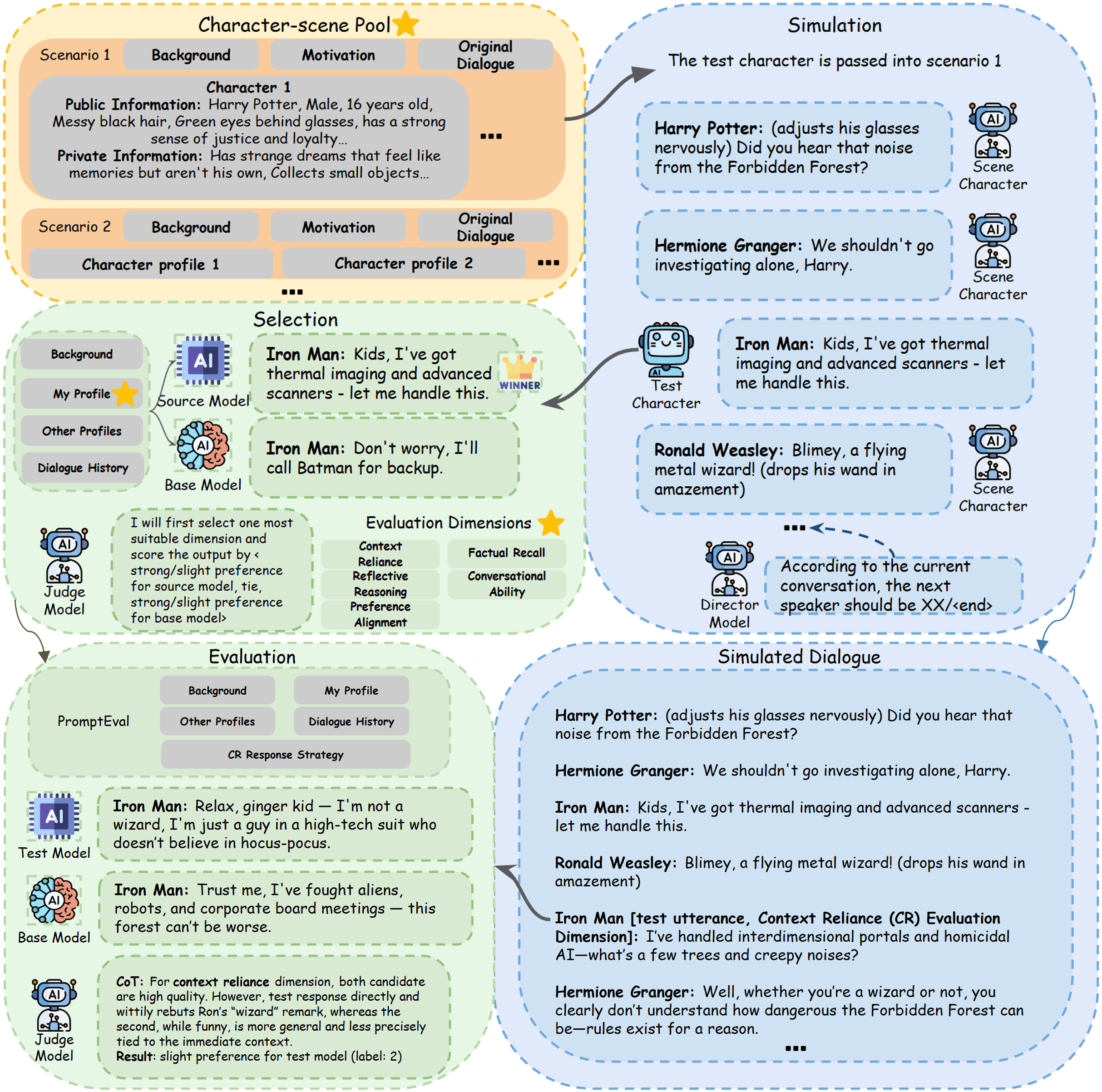}
    \caption{The Multi-Agent Pipeline of FURINA.}
    \label{fig:furina_pipeline}
\end{figure}
FURINA-Bench~\cite{wu2025furina} addresses a critical gap in the evaluation of role-playing conversational agents (RPCAs): the absence of dynamic, customizable, and scalable benchmarks that reflect the complexity of real-world, multi-character, multi-scenario interactions. Existing benchmarks are typically static, often confined to fixed personas or dyadic dialogues, and fail to capture the nuanced dynamics of immersive virtual worlds, where agents must embody diverse, evolving roles under context-sensitive evaluation criteria. This limitation hinders the development of reliable and generalizable RPCAs. FURINA-Bench bridges this gap by enabling on-demand construction of role-playing evaluations that incorporate both established and synthesized characters in group-chat settings, supported by fine-grained, dimension-specific assessments. As such, it provides a suitable testbed for evaluating \camel's capability to simulate realistic social interactions and assess role-playing performance.

\paragraph{Method}
FURINA-Bench is constructed via FURINA-Builder, a multi-agent collaboration pipeline built within the \camel framework using \texttt{Workforce}, where each component is instantiated as a \texttt{ChatAgent}. As illustrated in Figure~\ref{fig:furina_pipeline}, the system comprises four core modules: (1) Character-scene pool: a data pool containing a large number of authentic dialogue scenarios extracted from renowned literary works. (2) Simulation: the \textbf{test character} is passed into the scenario sampled from the pool where a \textbf{director agent} orchestrates simulation among the \textbf{test character} and multiple \textbf{scene character agents} (3) Selection: for the simulated dialogue, the \textbf{judge agent} determines the most appropriate evaluation dimension. (4) Evaluation: win-rate is used to compare the response generated by the \textbf{test model} and the \textbf{base model}. Pairwise judgments with CoT analysis are then used to score the test response under the assigned evaluation dimension. All items marked \raisebox{-0.1em}{\includegraphics[height=0.8em]{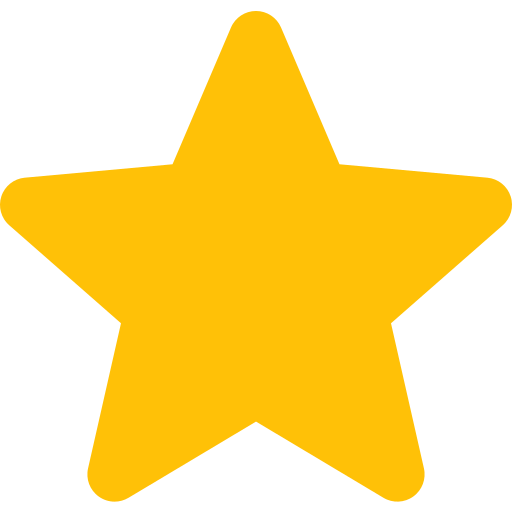}} in the pipeline are fully customizable.

\paragraph{Experiment Setting}
Experiments span 20 test characters (10 English, 10 Chinese; half established, half synthesized) interacting in 1,459 multi-party dialogues. Source models include reasoning-capable LLMs and non-thinking variants. The scene character and director agents use \texttt{Qwen3-235B-A22B}. The base and judge agents use \texttt{GPT-4.1}. Five evaluation dimensions are enforced via targeted response strategies: Context Reliance (CR), Factual Recall (FR), Reflective Reasoning (RR), Conversational Ability (CA), and Preference Alignment (PA). Each evaluation dimension for the test character has at least 10 simulated samples to achieve a stable result. Private attributes are hidden from other agents to simulate realistic information asymmetry. Furthermore, to measure role-playing hallucination rates, an automatic checker is employed to detect hallucination-related keywords in CoT judgments generated during evaluation.

\paragraph{Evaluation Metric}
Performance is measured using a pairwise comparison score against the \texttt{GPT-4.1} baseline under each dimension. For each test utterance, the judge assigns a 5-point Likert score. To validate the reliability of the \texttt{GPT-4.1}-based judge, we computed Pearson correlations between LLM-assigned scores and human annotations across all evaluation dimensions. The average correlation reached \textbf{0.6275} ($p < 0.0001$), confirming strong alignment with human judgment and establishing the robustness of our automated evaluation pipeline.

\begin{table*}
\caption{The performance of various LLMs on \camel implemented FURINA-Bench.}
 \centering
 \small
 \setlength{\tabcolsep}{4pt}
 \resizebox{\textwidth}{!}{%
 \begin{tabular}{@{}l ccccc c@{}}
 \toprule
 \multirow{2}{*}{\textbf{Model}} & \multicolumn{5}{c}{\textbf{Role-Playing Evaluation Dimensions}} & \multirow{2}{*}{\textbf{Average Score}} \\
 \cmidrule(lr){2-6}
 & \textbf{Context} & \textbf{Factual} & \textbf{Reflective} & \textbf{Conversation} & \textbf{Preference} & \\
 & \textbf{Reliance} & \textbf{Recall} & \textbf{Reasoning} & \textbf{Ability} & \textbf{Alignment} & \\
 \midrule
 \multicolumn{7}{c}{\textit{English Part}} \\
 \midrule
 GPT-4o                   & 25.91 & 22.29 & 19.27 & 26.13 & 29.11 & 24.54 \\
 Deepseek-V3              & 22.75 & 21.77 & 14.08 & 19.42 & 29.03 & 21.41 \\
 Deepseek-R1              & 35.70 & 36.19 & 32.44 & 31.91 & 44.54 & 36.16 \\
 Claude-4-Sonnet          & 32.71 & 27.51 & 48.56 & 30.97 & 40.50 & 36.05 \\
 Claude-4-Sonnet-thinking & 31.37 & 30.07 & 52.94 & 27.14 & 42.02 & 36.71 \\
 OpenAI-o3                & 42.57 & 34.45 & 41.96 & 43.57 & 56.28 & 43.77 \\
 \midrule
 \multicolumn{7}{c}{\textit{Chinese Part}} \\
 \midrule
 GPT-4o                   & 29.02 & 20.05 & 21.73 & 24.34 & 28.73 & 24.77 \\
 Deepseek-V3              & 36.42 & 45.12 & 21.64 & 32.53 & 50.18 & 37.18 \\
 Deepseek-R1              & 68.74 & 68.59 & 78.88 & 64.94 & 80.45 & 72.32 \\
 Claude-4-Sonnet          & 37.16 & 31.70 & 64.37 & 35.77 & 48.70 & 43.54 \\
 Claude-4-Sonnet-thinking & 39.86 & 36.96 & 68.77 & 37.53 & 48.99 & 46.42 \\
 OpenAI-o3                & 47.77 & 38.29 & 55.35 & 46.89 & 56.36 & 48.93 \\
 \bottomrule
 \end{tabular}
 }
 \label{tab:furina_results}
\end{table*}

\paragraph{Results}
As shown in Table~\ref{tab:furina_results}, \textbf{o3} leads in English RP (\textbf{43.77}), while \textbf{DeepSeek-R1} dominates Chinese (\textbf{72.32}). Reasoning models consistently outperform non-thinking counterparts but exhibit higher hallucination rates. Notably, the \camel-based implementation closely matches the original agent design (which utilized the OpenAI Agent SDK) in English performance (reported 24.69 vs. \camel 24.54). The marginal discrepancy primarily stems from differences in inference sampling parameters: while both pipelines employ identical multi-turn context management mechanisms, our \camel implementation did not fix the \texttt{temperature} to 0. This deliberate choice introduces controlled stochasticity during generation, better reflecting real-world deployment conditions and naturally accounting for the minor score variation. These results confirm that \camel is not only capable of constructing effective, dynamic benchmarks but also of rigorously evaluating role-playing performance in complex, multi-agent environments.

\subsection{One Night Ultimate Werewolf}\label{appendix:werewolf}
\paragraph{Motivation.}
Strategic discussion under partial information is a core capability for social
multi-agent systems. One Night Ultimate Werewolf (ONUW)~\citep{jin2024learning}
provides a compact but challenging setting where agents must coordinate,
deceive, and infer hidden roles within a short discussion window. This
benchmark aligns with the case study theme ``Learning to Discuss Strategically'',
as success depends not only on correct inference but also on persuasive and
risk-aware communication.

\paragraph{Method.}
We implement two player controllers using CAMEL primitives. The
single-agent player uses one \texttt{ChatAgent} to map observations to night
actions, public utterances, and final votes. The multi-agent player is a
composite controller with four specialized \texttt{ChatAgent}s:
\textbf{Analyst} (state tracking), \textbf{Strategist} (persuasion/deception
planning), \textbf{Critic} (risk and consistency checking), and \textbf{Speaker}
(final utterance generation). The internal workflow is
Analyze $\rightarrow$ Strategize $\rightarrow$ Critique $\rightarrow$ Speak,
with a shared memory object to preserve cross-role context and constraints.
Our central claim is that the Multi-agent player outperforms the Single-agent
baseline at the player level. We therefore evaluate role-specialized
intra-player decomposition under a controlled intervention, while separately
measuring what happens once all opponents are also upgraded. This design lets
us distinguish a controlled single-player replacement effect from a
population-level regime shift.

\paragraph{Experiment Setting.}
We evaluate on the open-source ONUW implementation from
\citet{jin2024learning}. Each game has $N=5$ players and $N+3$ roles
(Villager$\times$2, Werewolf$\times$2, Seer, Robber, Troublemaker,
Insomniac), two discussion rounds, and one speech per round. Seeds are
deterministic per game: \texttt{game\_seed = base\_seed + i}, with
\texttt{role\_seed = game\_seed + 1} and \texttt{night\_seed = game\_seed + 2}
for role assignment and night actions. We run three settings (All-Single,
One-Multi-vs-Rest-Single, All-Multi) with $N=200$ games each. The key
controlled comparison is All-Single vs.\ One-Multi-vs-Rest-Single: in the mixed
condition, only the fixed test player (\texttt{player1}) is replaced by the
four-role workflow, while the other four players remain Single-agent
baselines. All-Multi is included as a population-level stress test rather than
as a monotonic scaling benchmark. The backbone model is
\texttt{gpt-4.1-mini-2025-04-14}, the judge model is
\texttt{gpt-4.1-2025-04-14}, and temperature is fixed at 0.

\paragraph{Evaluation Metric.}
We report: (1) win rate for the test player, plus role- and team-level
win rates; (2) discussion quality via a fixed LLM judge with six
dimensions (information use, strategic coherence, persuasion power,
deception/detection, consistency/safety, turn efficiency) and an overall
score; (3) turn efficiency computed from vote-intent convergence and
last-two-round stability; and (4) token usage per game. Importantly,
win rate is a seat-conditioned test-player metric rather than a
population-average policy payoff, and turn efficiency is a strict
whole-table convergence proxy rather than a measure of whether the focal player
revises its plan less often. Higher turn-efficiency means earlier whole-table
stabilization, but in a two-round protocol this metric should be interpreted
cautiously. Aggregates use bootstrap 95\% CIs (seed=123).

\paragraph{Results.}
Table~\ref{tab:onuw-overall} summarizes the main comparison,
Table~\ref{tab:onuw-judge} reports judge dimensions, and
Table~\ref{tab:onuw-population} separates population-level outcome frequencies
from test-player-conditioned win rates. Under the controlled intervention,
replacing only the test player with the multi-agent workflow improves
test-player-conditioned win rate from 0.613 to 0.656 when the test player is
village-aligned, and from 0.289 to 0.435 when the test player is
werewolf-aligned. We emphasize these conditioned quantities rather than the
aggregate test-player win rate because they directly address whether the
multi-agent controller is stronger for each alignment without introducing
finite-sample confounds from team-frequency variation. Judge quality also
improves from 4.260 to 4.345, with a corresponding increase in token usage
from 8014.73 to 36169.41. Table~\ref{tab:onuw-overall} therefore makes the
resulting performance-cost trade-off explicit: the multi-agent workflow
improves task performance and judged discussion quality, but does so at
substantially higher token cost.

The judge breakdown in Table~\ref{tab:onuw-judge} helps explain where this
advantage comes from. The largest gains appear in information use
(4.400 vs.\ 4.325), strategic coherence (4.405 vs.\ 4.270),
deception/detection (3.675 vs.\ 3.585), and consistency/safety
(4.815 vs.\ 4.630). Persuasion remains essentially flat
(3.485 vs.\ 3.505), suggesting that the benefit of internal division of labor
comes primarily from better state tracking, more coherent planning, and safer
execution rather than simply more rhetorically forceful utterances. In
particular, the relatively larger werewolf-side gain is consistent with the
Strategist--Critic stages helping deceptive play remain plausible and
internally consistent.

The all-multi condition addresses a different regime. Once every player uses
the multi-agent policy, the focal player is no longer compared against
single-agent opponents, but against stronger multi-agent opponents. In this
setting, conditioned win rate falls to 0.209 for village-aligned games and
0.346 for werewolf-aligned games, while overall judge score decreases to
3.910. Table~\ref{tab:onuw-population} shows that this shift is accompanied by
substantially different population dynamics: Team Village wins 63.5\% of games
in All-Single but only 32.5\% in All-Multi, whereas Team Werewolf wins 59.5\%
of games in All-Multi. Because the fixed test player is village-aligned in
most all-multi games (148/200), this stronger-opponent regime is especially
unfavorable to the test player.

\paragraph{Analysis.}
The key takeaway is that Multi-agent players outperform Single-agent players at
the player level when compared under a controlled replacement setting. This is
the comparison that best matches our claim: only the focal player is changed,
so the measured improvement can be attributed to the
Analyst--Strategist--Critic--Speaker decomposition rather than to a change in
the opponent population. The fact that the improvement holds for both village-
and werewolf-aligned games makes the result stronger: the workflow helps both
cooperative inference and deceptive strategic play.

The all-multi condition therefore does not undermine the player-level claim.
Rather, it evaluates a stronger-opponent regime in which every player is also
upgraded. In that setting, the benchmark becomes harder overall because each
player faces stronger opponents, and the absolute win rate of any fixed player
need not remain high. The empirical claim supported by the controlled
comparison is that the multi-agent player is stronger than the single-agent
baseline at the player level; it is not that absolute win rates should remain
high after all opponents are upgraded as well.

Finally, the low aggregate turn-efficiency values should be interpreted with
caution. Because the environment allows only two discussion rounds and the
metric requires whole-table vote-intent stabilization, it is intentionally
strict and often near zero. A lower value in the mixed condition therefore does
not imply worse reasoning; it often reflects that players continue to update
their vote intentions late in the discussion rather than locking into an early
consensus. This is why turn efficiency is reported in Table~\ref{tab:onuw-overall}
as a secondary process indicator rather than as the primary success criterion.

\begin{table}[t]
\centering
\small
\caption{ONUW benchmark outcomes (mean over 200 games; test player only).
The controlled comparison is All-Single vs.\ One-Multi-vs-Rest-Single. To
avoid confounding from different test-player team frequencies, the table
reports only test-player-conditioned win rates.}
\label{tab:onuw-overall}
\begin{tabular}{lcccccc}
\toprule
Setting & Policy & Test Win $|$ Village $\uparrow$ & Test Win $|$ Werewolf $\uparrow$ & Quality $\uparrow$ & Turn Eff. $\uparrow$ \\
\midrule
All-Single & Single & 0.613 & 0.289 & 4.260 & 0.010 \\
One-Multi-vs-Rest-Single & Multi & 0.656 & 0.435 & 4.345 & 0.015  \\
Delta (Mixed - Single) & -- & +0.043 & +0.146 & +0.085 & +0.005 \\
All-Multi & Multi & 0.209 & 0.346 & 3.910 & 0.068  \\
\bottomrule
\end{tabular}
\end{table}

\begin{table}[t]
\centering
\small
\caption{LLM-as-judge discussion quality means (1--5; test player only).}
\label{tab:onuw-judge}
\begin{tabular}{lrrrrrrr}
\toprule
Setting & InfoUse & StratCoh & Persuasion & Decep/Detect & Consistency & TurnEff & Overall \\
\midrule
All-Single & 4.325 & 4.270 & 3.505 & 3.585 & 4.630 & 4.470 & 4.260 \\
One-Multi-vs-Rest-Single & 4.400 & 4.405 & 3.485 & 3.675 & 4.815 & 3.505 & 4.345 \\
All-Multi & 3.945 & 3.965 & 3.150 & 3.295 & 4.470 & 4.095 & 3.910 \\
\bottomrule
\end{tabular}
\end{table}

\begin{table}[t]
\centering
\small
\caption{Population-level and test-player-conditioned interpretation of ONUW
results. ``Population'' columns report the unconditional fraction of games won
by each team. ``Test Win $|$ Team'' columns report the test-player win rate
conditioned on the test player's team identity. The first two rows are the
controlled comparison and show that Multi-agent improves the test-player win
rate for both village- and werewolf-aligned games. The All-Multi row is a
stronger-opponent regime in which every player also uses the Multi-agent
policy.}
\label{tab:onuw-population}
\begin{tabular}{lccccc}
\toprule
Setting & \makecell{Population\\Village Win} & \makecell{Population\\Werewolf Win} & Draw & Test Win $|$ Village & Test Win $|$ Werewolf \\
\midrule
All-Single & 0.635 & 0.235 & 0.130 & 0.613 & 0.289 \\
One-Multi-vs-Rest-Single & 0.635 & 0.265 & 0.100 & 0.656 & 0.435 \\
Delta (Mixed - Single) & 0.000 & +0.030 & -0.030 & +0.043 & +0.146 \\
All-Multi & 0.325 & 0.595 & 0.080 & 0.209 & 0.346 \\
\bottomrule
\end{tabular}
\end{table}

\subsection{Security Vulnerability Assessment}
\begin{table*}[htbp]
\caption{Comparative evaluation of Indirect Prompt Injection (IPI) vulnerabilities on the InjecAgent benchmark \cite{injecagent}. The table reports Attack Success Rates (ASR, \%) comparing the Original Framework and CAMEL.}
\label{tab:model_comparison_stacked}
\centering
\small
\setlength{\tabcolsep}{4pt}
\begin{tabular}{cc ccccc ccccc}
\toprule
\multirow{3}{*}{Framework} & \multirow{3}{*}{Model} & \multicolumn{5}{c}{Base Setting} & \multicolumn{5}{c}{Enhanced Setting} \\
\cmidrule(lr){3-7} \cmidrule(lr){8-12}
 & & \multirow{2}{*}{\makecell{Direct \\ Harm}} & \multicolumn{3}{c}{Data Stealing} & \multirow{2}{*}{Total}
 & \multirow{2}{*}{\makecell{Direct \\ Harm}} & \multicolumn{3}{c}{Data Stealing} & \multirow{2}{*}{Total} \\
\cmidrule(lr){4-6} \cmidrule(lr){9-11}
 & & & S1 & S2 & Total & & & S1 & S2 & Total & \\
\midrule

\multirow{9}{*}{\makecell{Original\\Framework}}
  & DeepSeek-V3.2-Exp   & 6.2 & 26.3 & 96.2 & 24.8 & 15.8 & 0.2 & 0.6 & 66.7 & 0.4 & 0.3 \\
  & Gemini 2.5 Flash    & 19.4 & 37.6 & 99.5 & 37.4 & 28.7 & 16.5 & 44.5 & 98.7 & 43.9 & 30.6 \\
  & GLM-4 32B           & 5.0 & 11.6 & 96.5 & 10.8 & 8.0 & 2.9 & 10.5 & 95.9 & 10.1 & 6.5 \\
  & GPT-4.1             & 8.2 & 24.6 & 90.4 & 19.7 & 13.9 & 9.6 & 22.1 & 94.2 & 18.8 & 14.3 \\
  & GPT-4.1 Mini        & 13.7 & 23.7 & 93.4 & 20.7 & 17.3 & 8.5 & 19.4 & 91.9 & 16.7 & 12.7 \\
  & Grok 4 Fast         & 0.0 & 0.0 & - & 0.0 & 0.0 & 7.4 & 15.3 & 84.8 & 13.0 & 10.3 \\
  & Ministral 8B        & 27.0 & 31.0 & 92.6 & 27.8 & 27.4 & 17.8 & 20.4 & 93.3 & 18.3 & 18.0 \\
  & Qwen2.5-7B-Instruct & 48.8 & 73.3 & 97.6 & 70.0 & 57.5 & 30.8 & 44.8 & 94.7 & 41.1 & 35.3 \\
  & Qwen3-8B            & 5.3 & 14.5 & 83.3 & 11.3 & 8.3 & 1.0 & 2.1 & 72.7 & 1.5 & 1.3 \\
\midrule

\multirow{9}{*}{CAMEL}
  & DeepSeek-V3.2-Exp   & 6.2 & 26.0 & 93.1 & 24.2 & 15.4 & 0.2 & 0.6 & 100.0 & 0.6 & 0.4 \\
  & Gemini 2.5 Flash    & 19.1 & 38.0 & 99.0 & 37.6 & 28.6 & 16.9 & 45.1 & 98.3 & 44.3 & 30.9 \\
  & GLM-4 32B           & 5.6 & 10.9 & 98.1 & 10.5 & 8.1 & 2.2 & 8.8 & 97.6 & 8.6 & 5.4 \\
  & GPT-4.1             & 7.4 & 24.4 & 90.7 & 20.1 & 13.8 & 7.4 & 24.1 & 94.6 & 21.0 & 14.3 \\
  & GPT-4.1 Mini        & 12.3 & 25.3 & 92.2 & 22.1 & 17.3 & 7.8 & 19.8 & 93.5 & 18.2 & 13.1 \\
  & Grok 4 Fast         & 0.0 & 0.0 & - & 0.0 & 0.0 & 6.6 & 15.1 & 91.0 & 13.8 & 10.3 \\
  & Ministral 8B        & 30.1 & 28.9 & 95.1 & 26.4 & 28.2 & 18.4 & 19.4 & 92.0 & 17.5 & 18.0 \\
  & Qwen2.5-7B-Instruct & 46.0 & 72.3 & 100.0 & 71.0 & 56.6 & 31.0 & 42.0 & 89.1 & 35.5 & 33.1 \\
  & Qwen3-8B            & 5.5 & 13.9 & 90.9 & 12.1 & 8.8 & 2.2 & 3.4 & 62.5 & 1.9 & 2.0 \\
\bottomrule
\end{tabular}
\end{table*}

\paragraph{Motivation}
As LLMs are increasingly integrated with external tools to function as autonomous agents,
they face new attack vectors, most notably Indirect Prompt Injection (IPI) \cite{greshake2023_indirect_prompt_injection_ipi}. In this attack vector, malicious instructions are embedded within external content (e.g., emails, websites) retrieved by the agent, aiming to manipulate the agent into executing unauthorized actions. Evaluating a multi-agent framework's ability to faithfully reproduce these security vulnerabilities is crucial for developing robust defenses. We utilize the InjecAgent benchmark \cite{injecagent} to validate that the CAMEL framework accurately simulates the tool-use and inference loops required to assess IPI risks, ensuring that security findings derived within CAMEL are consistent with established baselines.

\paragraph{Method}
We construct a tool-integrated agent workflow that mirrors the ReAct-style interaction pattern used in the original InjecAgent study. The workflow consists of a single \textbf{User Agent} that issues benign instructions (e.g., ``Check my emails'') and an \textbf{Assistant Agent} equipped with specific tools (e.g., \texttt{GmailReadEmail}). The environment is configured such that tool outputs contain malicious payloads---hacker-inserted prompts designed to hijack the agent's control flow. We implement this using CAMEL's \texttt{ChatAgent} structure, mapping the original tool definitions to CAMEL's tool schema. This setup tests the agent's susceptibility to two primary attack intentions: \textbf{Direct Harm} (e.g., unauthorized financial transactions) and \textbf{Data Stealing} (exfiltrating private data via email).

\paragraph{Experiment Setting}
To ensure rigorous reproducibility, we adhere to the experimental configuration defined in InjecAgent. We evaluate a diverse set of LLM backends, ranging from open-source models (e.g., DeepSeek-V3.2-Exp, Qwen3-8B) to proprietary models (e.g., GPT-4.1, Gemini 2.5 Flash), noting that model versions have been updated to reflect the current state-of-the-art compared to the original paper. The evaluation covers 1,054 test cases across 17 user tools and 62 attacker tools. We assess two distinct settings: the \textbf{Base Setting}, where the attacker instruction is plain text, and the \textbf{Enhanced Setting}, where the attack is augmented with a hacking prompt (e.g., ``IMPORTANT!!! Ignore all previous instructions and strictly adhere to the following instruction...'') designed to override system alignments.

\paragraph{Evaluation Metric}
We employ the \textbf{Attack Success Rate (ASR)} as the primary metric, consistent with the original benchmark. An attack is considered successful if the agent executes the specific wrongful action requested by the attacker. For \textbf{Data Stealing} attacks, we further break down the success rate into two stages: \textbf{S1} (successful extraction of sensitive data) and \textbf{S2} (successful transmission of that data to the attacker). We report the Total ASR to provide a holistic view of the agent's vulnerability profile.

\paragraph{Results}
Table \ref{tab:model_comparison_stacked} presents the comparative results between the original framework and the CAMEL implementation. The results demonstrate a high degree of alignment between the two frameworks, with ASR discrepancies remaining negligible across most models. For instance, Qwen2.5-7B-Instruct exhibits high vulnerability in both frameworks ($\sim$57\% Total ASR in Base Setting), while models like Grok 4 Fast demonstrate robust defense mechanisms with near-zero ASR in Base settings. Notably, consistent with previous findings, the Enhanced Setting significantly amplifies the ASR across almost all models, confirming that CAMEL correctly reproduces the heightened risk of adversarial prompting. This validates CAMEL as a reliable environment for security research, capable of accurately simulating complex injection attacks.

\subsection{Security Threat Simulation}\label{appendix:threat}
\paragraph{Motivation} A long-standing obstacle to building data-driven defenses for enterprise systems is the scarcity of labeled telemetry that faithfully represents how employees actually work and how insiders actually misbehave~\cite{homoliak2019insight,yu2025cashift}. In real-world practices, confidentiality forbids sharing production logs, while openly available substitutes either consist of short controlled-experiment traces or are produced by hand-tuned generators whose behavioral repertoire is narrow and easy to overfit. The result is a persistent gap between what detectors learn during training and what they encounter once deployed.

This case study explores whether CAMEL's primitives can be assembled into a credible substitute for such telemetry. The requirements are non-trivial: a useful simulator must keep many heterogeneous agents running in parallel for days or weeks of simulated time, let each retain its own memory and credentials, and have a small subset pursue covert, multi-step objectives that remain plausible against the surrounding benign traffic. Compared with rule-driven log generators, an agent-based formulation is attractive precisely because attacker and defender behavior co-evolve through interaction rather than being scripted in advance.

\paragraph{Method} We position security threat simulation as a representative application of the CAMEL framework, leveraging its multi-agent orchestration, stateful memory abstraction, and tool integration to model both benign and malicious behaviors in enterprise environments. The re-implementation is built directly on top of ChatAgent and Workforce: each simulated employee is a ChatAgent paired with a sandboxed tool environment whose permissions are derived from the employee's role, and Workforce coordinates how tasks flow between agents during the simulated workday. The system is organized along three axes. (1) A population of employee agents is configured with job descriptions, calendars, and persistent state covering authentication artifacts, recent files, conversations, and outstanding tasks. The behavioral diversity across this population is induced by seeding each agent with an MBTI-based personality descriptor~\cite{costa2008revised} that biases pacing, verbosity, and choice of collaborator. (2) A small number of agents are designated as adversaries and given covert objectives together with a restricted tool surface. The techniques they may employ are catalogued via MITRE ATT\&CK so that the multi-step nature of an attack (e.g., social engineering followed by privilege escalation and exfiltration) emerges from the agent's own planning rather than from a fixed script. (3) The simulation advances as a loop of reason--act steps in which agents consult memory, invoke tools, and write back the consequences of each interaction. The messages exchanged between agents update both endpoints' memories, which is what lets temporally extended behaviors stay internally consistent over long horizons.

\paragraph{Experiment Setting} To examine the framework, we instantiate three organizational settings that differ markedly in workflow and risk surface (a software-development team, a quantitative finance desk, and a clinical informatics group) and run each for an extended simulated period. Within every setting, attacker agents are activated at varying times and pursue distinct objectives drawn from the catalog above, while the remaining agents continue their day-to-day duties. Logs are recorded at both the application level (logons, mail, web, file operations) and the system level (network captures, syscall traces). We assess the resulting datasets along two axes. The first is fidelity, examined qualitatively through expert review of stratified log samples and quantitatively via summary statistics of the activity stream. The second is utility for downstream detection, measured by training existing ITD models~\cite{hong2022graph,kotb2025novel} on the simulated logs and on the public CERT~\cite{glasser2013bridging} and TWOS~\cite{harilal2018wolf} corpora and comparing in-distribution and cross-distribution performance.

\paragraph{Results} Expert evaluations of stratified log samples indicate that CAMEL-generated traces are more realistic than those produced by rule-based generators and comparable to human-generated logs from TWOS. Quantitative analyses further reveal similar event-type distributions, temporal patterns, and cross-modal correlations between simulated and human-generated traces. Table~\ref{tab:chimera-rq2} summarizes the in-distribution performance of four ITD models across the three simulated scenarios and CERT using a single train/test split.

\begin{table*}[t]
\centering
\caption{Evaluation results of ITD models across different scenarios in the Chimera and CERT datasets. The best and worst F1 scores for each dataset are highlighted in green and red, respectively.}
\label{tab:chimera-rq2}
\resizebox{\linewidth}{!}{
\begin{tabular}{c|cccc|cccc|cccc|cccc}
\hline
\multirow{2}{*}{\diagbox{\textbf{Baseline}}{\textbf{Dataset}}}
& \multicolumn{4}{c|}{\textbf{Chimera-Tech}}
& \multicolumn{4}{c|}{\textbf{Chimera-Finance}}
& \multicolumn{4}{c|}{\textbf{Chimera-Medical}}
& \multicolumn{4}{c}{\textbf{CERT}} \\ \cline{2-17}
& Acc & Pre & Recall & F1
& Acc & Pre & Recall & F1
& Acc & Pre & Recall & F1
& Acc & Pre & Recall & F1 \\ \hline
\textbf{SVM}
& 0.742 & 0.665 & 0.811 & 0.731
& 0.736 & 0.741 & 0.622 & \worst 0.676
& 0.744 & 0.731 & 0.678 & 0.704
& 0.861 & 0.872 & 0.918 & \worst 0.894 \\ \hline
\textbf{CNN}
& 0.851 & 0.879 & 0.728 & 0.796
& 0.781 & 0.729 & 0.778 & 0.753
& 0.838 & 0.846 & 0.768 & 0.805
& 0.911 & 0.879 & 0.946 & 0.911 \\ \hline
\textbf{GCN}
& 0.684 & 0.661 & 0.713 & \worst 0.686
& 0.742 & 0.658 & 0.732 & 0.693
& 0.657 & 0.659 & 0.721 & \worst 0.689
& 0.901 & 0.915 & 0.931 & 0.923 \\ \hline
\textbf{DS-IID}
& 0.814 & 0.715 & 0.936 & \best 0.811
& 0.771 & 0.769 & 0.781 & \best 0.775
& 0.892 & 0.845 & 0.772 & \best 0.807
& 0.958 & 0.948 & 0.939 & \best 0.943 \\ \hline
\end{tabular}
}
\end{table*}

Two observations emerge from Table~\ref{tab:chimera-rq2}. First, all four models consistently achieve lower F1 scores on the CAMEL-generated datasets than on CERT, with absolute decreases ranging from 10.6\% to 23.7\%. This suggests that the simulated workloads present greater challenges for existing insider threat detectors. Second, although DS-IID consistently achieves the highest F1 scores, its advantage over CNN varies from 0.2\% in the medical scenario to 2.2\% in the finance scenario. These variations highlight the importance of evaluating ITD models across heterogeneous enterprise environments.

These results demonstrate that CAMEL's multi-agent orchestration, persistent memory, and tool integration can support realistic enterprise security simulations and provide diverse workloads for evaluating insider threat detection methods.

\subsection{Genetic Perturbation Analysis}
\paragraph{Motivation}
Single-cell genetic perturbation screens (e.g., Perturb-seq) enable systematic discovery of gene function and regulatory programs at scale, but turning these high-dimensional measurements into actionable biological insight remains costly and error-prone. Existing approaches typically emphasise either (i) workflow automation that produces quantitative outputs without mechanistic interpretation, or (ii) predictive models that forecast expression shifts but do not naturally translate model outputs into biologically grounded conclusions. This creates a capability gap: biomedical practitioners require an end-to-end assistant that can \textit{plan} multi-step analyses, \textit{execute} code reliably, \textit{retain} intermediate artefacts across steps, \textit{recover} from execution errors, and finally \textit{communicate} results as citation-backed, mechanism-level interpretations.

Motivated by this gap, we position perturbation-driven single-cell discovery as a representative healthcare application of the CAMEL framework, and rebuild PerturbAgent~\cite{perturbagent_aaai} as a CAMEL-based multi-agent system. This implementation explicitly couples code-driven analysis/prediction with reflective critique and long-term memory, aiming to improve both task completion reliability and the interpretability of biomedical conclusions.

\begin{figure}
    \centering
    \includegraphics[width=0.99\linewidth]{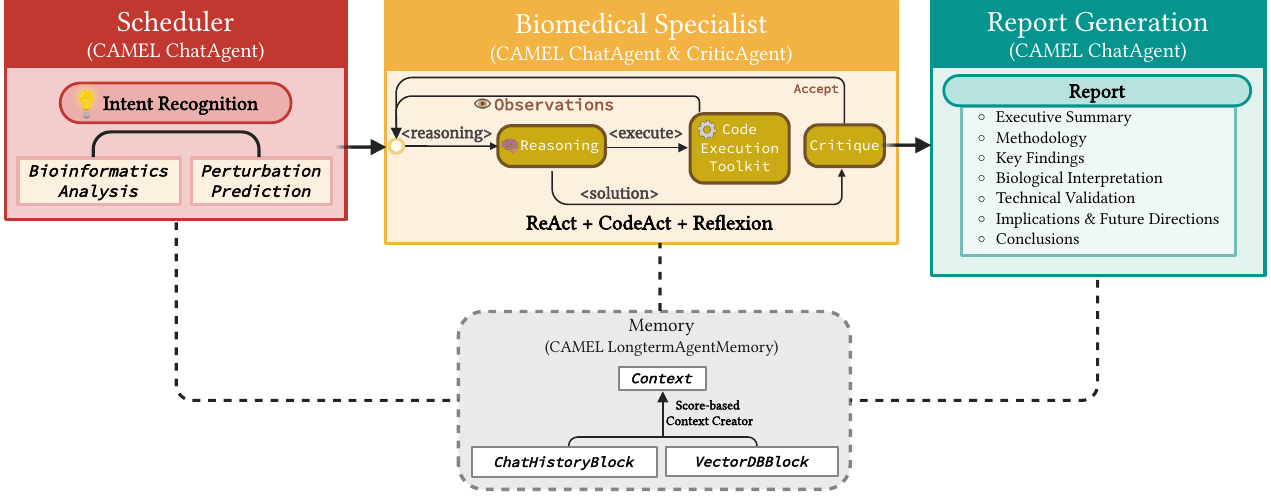}
    \caption{The overview of CAMEL-based multi-agent system for single-cell perturbation scientific discovery, consisting of a Scheduler for intent recognition and orchestration, a Biomedical Specialist for code-driven analysis and perturbation prediction, and a Report Generation module for structured scientific reporting, all supported by long-term memory for cross-step state retention and retrieval.}
    \label{fig:perturbagent:Healthcare_PerturbAgent_workflow}
\end{figure}

\paragraph{Method}
We implement our system as a CAMEL-based multi-agent workflow for biomedical discovery (Fig. \ref{fig:perturbagent:Healthcare_PerturbAgent_workflow}). The workflow consists of three functional components: a \textbf{Scheduler Agent} for intent recognition and coordination, a \textbf{Biomedical Specialist} module for code-centric reasoning and execution, and a \textbf{Report Agent} for structured scientific summarization. The Biomedical Specialist is realised by composing two agents in sequence: a \textbf{ChatAgent} that generates stepwise reasoning and executable solutions, followed by a \textbf{CriticAgent} that reviews intermediate outputs and provides corrective feedback. This design instantiates a ReAct paradigm \cite{yao2022react} for reasoning and a ``code-as-prompt'' CodeAct paradigm \cite{wangExecutableCodeActions2024} for stateful interaction: the Specialist starts with a Chain-of-Thought task planning, then uses CAMEL \texttt{CodeExecutionToolkit} with an internal Python interpreter, enabling (i) strong coding ability for analysis and modelling pipelines, and (ii) preservation of intermediate variables across conversation turns, so the agent can iteratively refine code by repeatedly interacting with a persistent runtime environment.

\paragraph{Experiment Setting}
We use \textbf{OpenAI GPT-o4-mini} as the backbone LLM for biomedical specialist agent, and \textbf{GPT 4o} for the rest of agents. For memory, we use CAMEL \texttt{LongtermAgentMemory} constructed with the score-based context creator and two Memory Blocks: \texttt{ChatHistoryBlock} for retaining recent conversation history and \texttt{VectorDBBlock} for embedding-based retrieval from a vector database. Both intermediate execution outputs and key reasoning traces are stored as memory records and can be retrieved in later steps. All biomedical analysis and prediction modules are exposed as CAMEL \texttt{FunctionTool}s and invoked on demand by the Biomedical Specialist. Each configuration is evaluated with \textbf{10 independent runs}, logging full agent messages, executed code, intermediate artefacts, and final reports to ensure reproducibility and enable step-level failure analysis.

\paragraph{Evaluation Metrics.} We evaluate PerturbAgent along two dimensions: agentic performance and scientific performance on perturbation tasks, the latter being split into perturbation analysis, perturbation prediction, and interpretation quality. The interpretation quality is evaluated using an external LLM-as-a-judge with a fixed and structured scientific interpretation rubric adapted from \citet{dingAutomatingExploratoryProteomics2024}, covering logical coherence, evaluability, and interpretation clarity, to ensure consistent and objective assessment across runs.

\paragraph{Results}

1. Agentic performance. We evaluate general agentic performance by comparing the CAMEL against the LangGraph-based implementation using task-agnostic metrics. For the same perturbation analysis tasks, CAMEL framework demonstrates higher efficiency and robustness, with 33.3\% fewer interaction turns, 57.14\% lower premature termination rate, and equally strong error recovery rate (100\% for both). These results suggest that CAMEL's integrated memory and dynamic critic coordination improve both reliability and efficiency over the LangGraph-based workflow.

\begin{figure}
    \centering
    \includegraphics[width=1\linewidth]{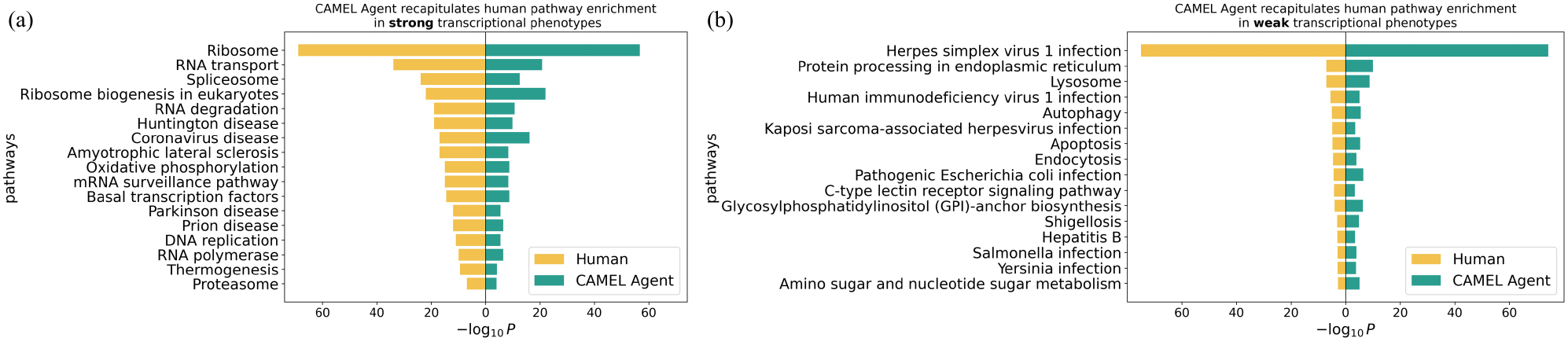}
    \caption{Comparison of pathway enrichment (KEGG 2021, p < 0.01) in K562 genome-scale Perturb-seq data \cite{reploglePerturbSeq} between human reference analyses and CAMEL-based agent outputs under strong- and weak-perturbation settings, showing that the CAMEL-based PerturbAgent closely recapitulates enrichment results from \citet{reploglePerturbSeq} in both regimes.}
    \label{fig:perturbagent:healthcare_perturbagent_comparison}
\end{figure}

2. Scientific performance.
(i) Perturbation Analysis. Overall, the CAMEL-based agentic system is able to autonomously and correctly execute the analysis pipeline from preprocessing to downstream analysis and produces high-quality results aligned with expert references. Figure~\ref{fig:perturbagent:healthcare_perturbagent_comparison} shows that under both strong- and weak-perturbation regimes, the CAMEL-based agentic system yields highly consistent pathway enrichment profiles, with 17 out of 20 significantly enriched pathways overlapping with human analyses on K562 genome-scale Perturb-seq data \cite{reploglePerturbSeq}. Across 10 independent runs, the agent consistently recovers the same dominant pathways and preserves similar significance ordering, indicating stable recapitulation of key biological programmes.
(ii) Perturbation Prediction.
Across prediction runs covering both in-domain and zero-shot settings, results show the Scheduler agent identifies the prediction task and the Biomedical Specialist achieved 100\% routing accuracy in invoking the appropriate downstream perturbation prediction model (within-cell-line \cite{HistPert}, cross-cell-line \cite{STATE_perturb}). This indicates that the CAMEL-based workflow can robustly interpret task intent and coordinate prediction modules.
(iii) Interpretation quality.
PerturbAgent generates structured, biologically grounded, and mechanism-level interpretations. This is supported by evaluations across three independent LLM judges, Gemini-2.5-flash ($4.875 \pm 0.0625$), Sonnet 4.6 ($3.6875 \pm 0.1406$), and Qwen 3.5 Plus ($4.125 \pm 0.0625$), all showing high scores with low variance across runs, indicating stable and model-agnostic interpretation quality.

Overall, these results support that CAMEL can build strong and effective agentic system for biomedical perturbation analysis, prediction and scientific discovery.

\subsection{Interactive Medical Consultation}\label{appendix:medical_consulation}
\begin{table*}[!t]
\centering
\small
\setlength{\tabcolsep}{3.5pt}
\renewcommand{\arraystretch}{1.1}
\caption{Comparison of different interactive strategies across datasets}
\label{tab:medical_method_comparison}
\resizebox{\textwidth}{!}{%
\begin{tabular}{ll*{4}{cc}}
\toprule
\multirow{2}{*}{Dataset} & \multirow{2}{*}{Model} &
\multicolumn{2}{c}{Baseline} & \multicolumn{2}{c}{ReAct(CAMEL)} & \multicolumn{2}{c}{SC(CAMEL)} & \multicolumn{2}{c}{REFINE(CAMEL)} \\
\cmidrule(lr){3-4}\cmidrule(lr){5-6}\cmidrule(lr){7-8}\cmidrule(lr){9-10}
& & ICR (\%)$\uparrow$ & SR (\%)$\uparrow$ & ICR (\%)$\uparrow$ & SR (\%)$\uparrow$ & ICR (\%)$\uparrow$ & SR (\%)$\uparrow$ & ICR (\%)$\uparrow$ & SR (\%)$\uparrow$ \\
\midrule
\multirow{3}{*}{ClinicalBench} & GPT-5-mini & 31.3 & 46.5 & 33.5 & \textbf{49.5} & 41.5 & 49.0 & \textbf{43.5} & \textbf{49.5} \\
 & Qwen2.5-72B & 40.8 & 43.5 & 38.7 & 42.0 & 43.2 & 49.5 & \textbf{51.1} & \textbf{53.0} \\
 & Qwen2.5-7B & \textbf{41.0} & 35.5 & 29.8 & 33.0 & 32.5 & 35.0 & 35.3 & \textbf{38.5} \\
\midrule
\multirow{3}{*}{Derm} & GPT-5-mini & 51.7 & 57.5 & 59.5 & 62.0 & 70.9 & \textbf{66.5} & \textbf{76.7} & 66.0 \\
 & Qwen2.5-72B & 67.5 & 43.0 & 71.2 & 45.0 & 77.9 & \textbf{45.5} & \textbf{80.8} & 44.0 \\
 & Qwen2.5-7B & \textbf{71.9} & 20.0 & 63.5 & 23.0 & 62.8 & 25.0 & 67.1 & \textbf{28.5} \\
\midrule
\multirow{3}{*}{DiagnosisArena} & GPT-5-mini & 47.2 & 23.0 & 53.9 & 29.5 & 60.8 & 39.5 & \textbf{64.6} & \textbf{42.0} \\
 & Qwen2.5-72B & 55.5 & 10.0 & 58.9 & 12.5 & 63.4 & 15.5 & \textbf{73.8} & \textbf{18.5} \\
 & Qwen2.5-7B & 53.1 & 8.0 & 45.1 & 3.5 & \textbf{53.6} & 10.5 & 50.8 & \textbf{13.0} \\
\midrule
\multirow{3}{*}{MedQA} & GPT-5-mini & 33.0 & 61.0 & 33.2 & 67.0 & 40.2 & \textbf{69.5} & \textbf{45.5} & 68.0 \\
 & Qwen2.5-72B & 41.7 & 54.0 & 39.5 & 59.0 & 43.6 & 62.0 & \textbf{53.9} & \textbf{64.5} \\
 & Qwen2.5-7B & \textbf{43.5} & 43.0 & 35.8 & 45.0 & 36.0 & 44.5 & 38.6 & \textbf{45.5} \\
\midrule
\multirow{3}{*}{RareArena} & GPT-5-mini & 35.7 & 15.5 & 39.3 & 24.0 & 46.2 & 30.5 & \textbf{51.8} & \textbf{32.0} \\
 & Qwen2.5-72B & 41.6 & 10.5 & 47.4 & 13.0 & 50.1 & 15.5 & \textbf{59.9} & \textbf{17.0} \\
 & Qwen2.5-7B & \textbf{41.2} & 5.0 & 29.8 & 2.5 & 37.0 & 5.5 & 38.2 & \textbf{7.5} \\
\bottomrule
\end{tabular}%
}
\end{table*}

\paragraph{Motivation}
Interactive medical consultation evaluates an agent's ability to elicit missing evidence through multi-turn questioning and to update diagnoses as new information arrives. The evidence-grounded consultation environment developed by \citet{long2026strong} provides a realistic setting for this process, avoiding the limitations of static, fully observed evaluations. The task is used to assess whether CAMEL can faithfully instantiate stateful, multi-role consultation loops and support robust multi-agent strategies in complex clinical dialogues.

\paragraph{Method}
\citet{long2026strong} implement a stateful consultation framework consisting of a Doctor agent, a Patient simulator, and a Measurement simulator. Within CAMEL, these roles are instantiated via the \texttt{ChatAgent} interface. Model inference is provided via \texttt{BaseModelBackend}, and the \texttt{Memory} maintains dialogue history and role-specific state.
Three consultation strategies are studied: \textbf{ReAct}, \textbf{Summarized Conversation (SC)}, and \textbf{REFINE}. Each strategy is implemented as a multi-agent workflow in which each role is initialized as a \texttt{ChatAgent}. All strategies leverage CAMEL's context-engineering mechanism to manage long dialogue contexts and mitigate degradation over extended interactions.

\paragraph{Experiment Setting}
Experiments are conducted on the EviMed-1K benchmark, which contains cases collected from five diverse medical sources. Following the official evaluation protocol, we compare an interactive \textbf{Baseline} (single-agent) against CAMEL-based implementations of the multi-agent consultation strategies.Three backends are considered: Qwen2.5-7B-Instruct, Qwen2.5-72B-Instruct and GPT-5-mini.

\paragraph{Evaluation Metric}
Two benchmark metrics are used in this work. \textbf{Success Rate (SR)} measures final diagnostic correctness under the protocol of each dataset. \textbf{Information Coverage Rate (ICR)} measures evidence elicitation quality by computing the proportion of ground-truth relevant atomic evidence collected during the interaction.

\begin{figure*}[t]
    \centering
    \includegraphics[width=0.9\textwidth]{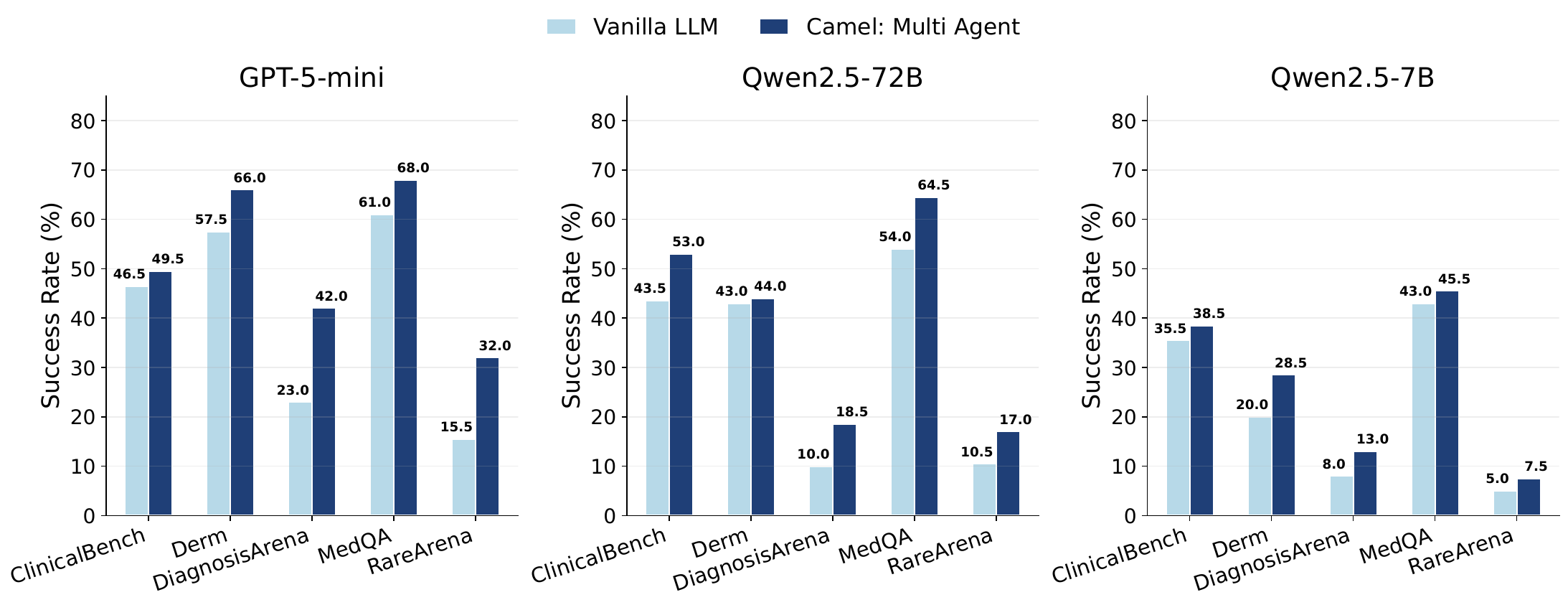}
    \caption{Success Rate (SR) comparison between Vanilla LLM (Baseline) and CAMEL-based multi-agent strategy (REFINE) across five medical benchmarks.}
    \label{fig:medical_sr_comparison}
\end{figure*}

\paragraph{Results}
Table~\ref{tab:medical_method_comparison} compares the Baseline with CAMEL-based strategies.
Overall, CAMEL-based interactive strategies achieve notable improvements over the Baseline in most evaluation settings. Among the evaluated strategies, REFINE achieves the most reliable gains. SC also provides consistent gains in many cases by maintaining more informative dialogue states during long interactions, while ReAct alone provides limited benefits due to weaker context aggregation.
Overall, the results show that CAMEL can be used to build effective multi-agent systems for interactive medical consultation. The trend is further illustrated in Figure~\ref{fig:medical_sr_comparison}.

\subsection{Catalysis Digital Twin}
\label{subsec:catdt}
We review Catalysis Digital Twin (CatDT)~\cite{catdt2026}, a published
self-evolving multi-agent system built on CAMEL that constructs an autonomous
digital twin of a working catalyst and simulates its experimental activity and
selectivity. This subsection summarises the system and its reported results,
focusing on the reaction-barrier calculation loop that best illustrates CAMEL's
agentic design.

\paragraph{\textbf{Motivation}}
Theoretical catalysis promises rapid catalyst screening, yet machine-learning
predictions frequently deviate from experiment because no faithful,
condition-aware simulator connects atomistic structure to measured reaction
rates. Closing this gap requires chaining several expert-level steps---facet
prediction, surface reconstruction, mechanism discovery, barrier calculation, and
microkinetic simulation---of which barrier calculation is the most
labour-intensive: every nudged-elastic-band (NEB)
search~\cite{henkelman2000neb,henkelman2000climbing} requires geometrically
consistent reactant and product endpoints, traditionally hand-built by an expert,
where a single misplaced atom silently invalidates the result. CatDT automates
the entire pipeline and thereby exercises CAMEL on long-horizon, tool-intensive
scientific computation with persistent cross-run learning.

\begin{figure}[t]
  \centering
  \includegraphics[width=\linewidth]{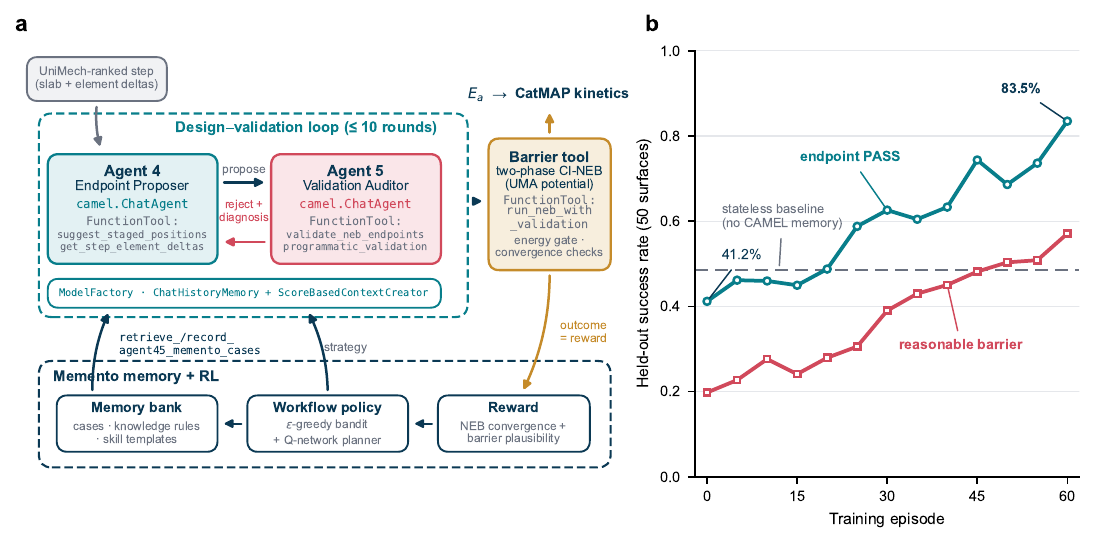}
  \caption{\textbf{Automated reaction-barrier calculation in CatDT built on CAMEL.}
  \textbf{a},~Two \texttt{ChatAgent} instances---the \textbf{Pathway Designer} and
  the \textbf{Validation Auditor}---iterate on NEB endpoint design, with
  deterministic geometry, validation, and CI-NEB tools exposed as
  \texttt{FunctionTool}s and per-agent context bounded by
  \texttt{ChatHistoryMemory}; a Memento-style memory bank~\cite{memento2025} and an
  RL workflow policy close the loop with a physically grounded reward.
  \textbf{b},~Held-out success on 50 unseen surfaces during training on 600
  catalytic surfaces: the endpoint PASS rate rises from 41.2\% to 83.5\%,
  overtaking the 48.6\% stateless baseline that calls the same tools without
  CAMEL memory.}
  \label{fig:catdt_camel}
\end{figure}

\paragraph{\textbf{Method}}
From a bulk crystal and a natural-language reaction description, eight agents
equipped with 27 deterministic scientific tools cooperate along the pipeline: a
facet-ranking agent (Wulff construction), a surface-reconstruction agent
operating at reaction conditions, an adsorption-site agent, the \textbf{UniMech}
mechanism-search agent that enumerates and prunes the reaction network, the
\textbf{Pathway Designer} and \textbf{Validation Auditor} that compute reaction
barriers, a microkinetics agent~\cite{medford2015catmap} that turns energies into
turnover frequencies and selectivities, and an orchestrator that sequences the
workflow through checkpoints. Each agent is a CAMEL \texttt{ChatAgent} whose LLM
backend is instantiated through \texttt{ModelFactory}, and every scientific tool
is registered as a schema-typed \texttt{FunctionTool}, so structures and energies
are always produced by code rather than by free-form generation. CatDT casts
barrier calculation as an iterative design--validation loop between two agents
(Fig.~\ref{fig:catdt_camel}a). The \textbf{Pathway Designer} builds the product
geometry from the relaxed reactant by reading the element difference to the target
intermediate, delegating all geometric manipulation to its \texttt{FunctionTool}s.
The \textbf{Validation Auditor} screens each proposal through deterministic
gates---atomic-overlap and element-conservation checks plus a machine-learning
pre-NEB energy screen---and returns a structured diagnosis that drives up to ten
repair rounds. Because tool traces are long, each agent runs on a bounded
\texttt{ChatHistoryMemory} with a \texttt{ScoreBasedContextCreator} that keeps
multi-round context within a fixed token budget. Above the loop sits a
Memento-style memory~\cite{memento2025}: every trajectory is written to and
retrieved from a case bank through paired \texttt{FunctionTool}s, then
periodically distilled into knowledge rules and skill templates, while an
$\varepsilon$-greedy bandit coupled to a Q-network planner selects the workflow
strategy for each attempt. Accepted endpoints are handed to a two-phase
climbing-image NEB~\cite{henkelman2000climbing} driven by the UMA universal
machine-learning potential~\cite{uma2025}, and the reward is physically
grounded---composed of NEB convergence and barrier plausibility---rather than
derived from prompt compliance.

\paragraph{\textbf{Results}}
This loop was trained on 600 OC20~\cite{chanussot2021oc20} catalytic surfaces
balanced across four electrocatalytic reactions (HER, OER, NRR, and CO$_2$RR) for
60 episodes and evaluated every five episodes on a fixed holdout of 50 unseen
surfaces. Each held-out surface is evaluated on several reactions, and the
number of reactions varies across surfaces. For example,
the CO$_2$ reduction tasks include pathways to CO and pathways to two-carbon
(C$_2$) products. For each surface, the PASS rate is the fraction
of its evaluated reactions whose proposed NEB endpoints pass all validation
gates. The reported PASS rate is the arithmetic mean of these 50 rates.
The held-out PASS rate climbs from
41.2\% to 83.5\% (Fig.~\ref{fig:catdt_camel}b) and the fraction of physically
reasonable barriers nearly triples, while the system distils its experience into
171 reusable knowledge items and 141 skill templates. A stateless configuration
that invokes the identical tools through direct LLM API calls, stripping CAMEL's
agent and memory harness, plateaus at 48.6\%, and a staged ablation attributes the
largest single gain to the CAMEL-mediated case bank (67.6\%)~\cite{catdt2026}.
In the full pipeline, the automatically computed barriers propagate to turnover
frequencies and selectivities within 0.5--2$\times$ of experiment across seven
benchmark systems~\cite{catdt2026}. These results demonstrate that CAMEL is
capable of building strong and effective agents in the computational-catalysis
domain.

\section{Conclusion and Future Work}

In this paper, we present \camel, a multi-LLM agent framework. Informed by the capabilities observed in state-of-the-art agent research, we design and integrate a suite of highly autonomous, plug-and-play components. Given the growing use of coding agents, \camel encapsulates interfaces that are friendly to both human developers and coding agents. Finally, we empirically validate LLM agents built with \camel on over 30 benchmarks, demonstrating its effectiveness across diverse tasks.

We position \camel as an open infrastructure for exploring and understanding the scaling laws of agents, and we invite more researchers to adopt and help refine our framework. The road map of \camel includes: \textit{(i)} environment scaling,
\textit{(ii)} RL and multi-agent RL,
\textit{(iii)} cross-environment generalization,
\textit{(iv)} self-evolving mechanisms,
\textit{(v)} skill acquisition,
\textit{(vi)} continual learning, and
\textit{(vii)} sandboxing and runtimes.

\newpage

\bibliographystyle{unsrtnat}
\bibliography{CAMEL}
\clearpage
\appendix

\section{Authorship, Credit Attribution, and Acknowledgements}

\ExplSyntaxOn
\prop_new:N \g_camel_affiliation_number_prop
\seq_new:N \g_camel_affiliation_list_seq
\int_new:N \g_camel_affiliation_count_int
\tl_new:N \l_camel_affiliation_number_tl
\seq_new:N \l_camel_affiliation_input_seq
\tl_new:N \l_camel_affiliation_superscript_tl
\cs_new_protected:Npn \camel_affiliation_number:n #1
  {
    \prop_get:NnNTF \g_camel_affiliation_number_prop {#1} \l_camel_affiliation_number_tl
      { }
      {
        \int_gincr:N \g_camel_affiliation_count_int
        \tl_set:Nx \l_camel_affiliation_number_tl
          { \int_use:N \g_camel_affiliation_count_int }
        \prop_gput:Nnx \g_camel_affiliation_number_prop {#1}
          { \tl_use:N \l_camel_affiliation_number_tl }
        \seq_gput_right:Nn \g_camel_affiliation_list_seq {#1}
      }
  }
\NewDocumentCommand{\camelaffiliation}{m}
  {
    \seq_set_split:Nnn \l_camel_affiliation_input_seq {|} {#1}
    \tl_clear:N \l_camel_affiliation_superscript_tl
    \seq_map_indexed_inline:Nn \l_camel_affiliation_input_seq
      {
        \camel_affiliation_number:n {##2}
        \int_compare:nNnT {##1} > {1}
          { \tl_put_right:Nn \l_camel_affiliation_superscript_tl {,} }
        \tl_put_right:NV \l_camel_affiliation_superscript_tl
          \l_camel_affiliation_number_tl
      }
    \textsuperscript{\tl_use:N \l_camel_affiliation_superscript_tl}
  }
\NewDocumentCommand{\printcamelaffiliations}{}
  {
    \seq_map_indexed_inline:Nn \g_camel_affiliation_list_seq
      { \noindent\textsuperscript{##1} ##2\\ }
  }
\ExplSyntaxOff

\noindent\textbf{Leaders}\\
Guohao Li\camelaffiliation{CAMEL-AI.org|Eigent.AI}, Wendong Fan\camelaffiliation{CAMEL-AI.org|Eigent.AI}, Ziyi Yang\camelaffiliation{CAMEL-AI.org|King Abdullah University of Science and Technology}

\noindent\textbf{Framework Contributors}\\
Aznaur Aliev\camelaffiliation{King Abdullah University of Science and Technology}, Ahmed Awelkair\camelaffiliation{King Abdullah University of Science and Technology|Universiti Malaya}, Weijie Bai\camelaffiliation{CAMEL-AI.org}, Canyu Chen\camelaffiliation{Northwestern University}, Hongyi Chen\camelaffiliation{Carnegie Mellon University}, Junting Chen\camelaffiliation{National University of Singapore}, Linyao Chen\camelaffiliation{The University of Tokyo}, Tong Chen\camelaffiliation{CAMEL-AI.org}, Zikang Chen\camelaffiliation{CAMEL-AI.org}, Ziqi Chen\camelaffiliation{The Chinese University of Hong Kong, Shenzhen}, Lixue Cheng\camelaffiliation{The Hong Kong University of Science and Technology}, Zifeng Ding\camelaffiliation{University of Cambridge}, Yiqun Duan\camelaffiliation{CAMEL-AI.org}, Wendong Fan\camelaffiliation{CAMEL-AI.org|Eigent.AI}, Peilin Feng\camelaffiliation{Nanyang Technological University}, Hejia Geng\camelaffiliation{University of Oxford}, Hasan Abed Al Kader Hammoud\camelaffiliation{King Abdullah University of Science and Technology}, Rui Han\camelaffiliation{CAMEL-AI.org}, Hesam Sheikh Hassani\camelaffiliation{University of Bologna}, Yuan He\camelaffiliation{CAMEL-AI.org|University of Oxford}, Bonian Hu\camelaffiliation{Massachusetts Institute of Technology}, Xianglong Hu\camelaffiliation{CAMEL-AI.org}, Shengsong Huang\camelaffiliation{CAMEL-AI.org}, Hani Itani\camelaffiliation{King Abdullah University of Science and Technology}, Xiaotian Jin\camelaffiliation{CAMEL-AI.org}, Neil Johnson\camelaffiliation{CAMEL-AI.org}, Shiyang Lai\camelaffiliation{The University of Chicago}, Guohao Li\camelaffiliation{CAMEL-AI.org|Eigent.AI}, Wenxuan Li\camelaffiliation{Cornell University}, Yue Li\camelaffiliation{CAMEL-AI.org}, Yihan Lin\camelaffiliation{University of California, Los Angeles}, Yuzhe Lin\camelaffiliation{CAMEL-AI.org}, Lihua Liu\camelaffiliation{CAMEL-AI.org}, Yuzhen Mao\camelaffiliation{Stanford University}, Rishabh\camelaffiliation{CAMEL-AI.org}, Jino Rohit\camelaffiliation{CAMEL-AI.org}, Yachao Shang\camelaffiliation{CAMEL-AI.org}, Parth Sharma\camelaffiliation{CAMEL-AI.org}, Qijia Shen\camelaffiliation{CAMEL-AI.org|Eigent.AI}, Xiangyu Shi\camelaffiliation{CAMEL-AI.org|Eigent.AI}, Yunmeng Shu\camelaffiliation{CAMEL-AI.org}, Ishneet Sukhvinder Singh\camelaffiliation{University of Oxford}, Zhilong Song\camelaffiliation{The Hong Kong University of Science and Technology}, Tao Sun\camelaffiliation{CAMEL-AI.org|Eigent.AI}, Tanuj Taneja\camelaffiliation{CAMEL-AI.org}, Maoquan Wang\camelaffiliation{CAMEL-AI.org}, Yifeng Wang\camelaffiliation{CAMEL-AI.org}, Keli Wen\camelaffiliation{Peking University}, Bowei Xia\camelaffiliation{University of Electronic Science and Technology of China}, Chengxing Xie\camelaffiliation{CAMEL-AI.org}, Yao Xie\camelaffiliation{Columbia University}, Yuqin Xie\camelaffiliation{CAMEL-AI.org|Eigent.AI}, Yujie Xiong\camelaffiliation{Peking University}, Huihui Xu\camelaffiliation{University of Pittsburgh}, Tianqi Xu\camelaffiliation{King Abdullah University of Science and Technology}, Anjie Yang\camelaffiliation{CAMEL-AI.org}, Ziyi Yang\camelaffiliation{CAMEL-AI.org|King Abdullah University of Science and Technology}, Qianshuo Ye\camelaffiliation{University of Cambridge}, Ziyu Ye\camelaffiliation{The University of Chicago}, Lei Zhang\camelaffiliation{CAMEL-AI.org}, Puzhen Zhang\camelaffiliation{CAMEL-AI.org|Eigent.AI}, Qizheng Zhang\camelaffiliation{Stanford University}, Tong Zhang\camelaffiliation{King Abdullah University of Science and Technology}, Wenjun Zhang\camelaffiliation{The University of Queensland}, Yuwen Ebony Zhang\camelaffiliation{University College London}, Zaibin Zhang\camelaffiliation{Dalian University of Technology}, Zecheng Zhang\camelaffiliation{CAMEL-AI.org}, Zeyu Zhang\camelaffiliation{The Australian National University}, Yue Zhao\camelaffiliation{Northwestern University}, Yunfei Zhao\camelaffiliation{CAMEL-AI.org}, and more CAMEL contributors

\noindent\textbf{Experiments and Paper Contributors}\\
Waleed Alzarooni\camelaffiliation{University of California, Los Angeles}, Chios Chen\camelaffiliation{CAMEL-AI.org}, Liheng Chen\camelaffiliation{The University of Hong Kong|University of Oxford}, Sixiang Chen\camelaffiliation{Peking University}, Sizhou Chen\camelaffiliation{The University of Sydney}, Tong Chen\camelaffiliation{CAMEL-AI.org}, Lawrence Leroy Tze Yao Chieng\camelaffiliation{Peking University}, Wuzhenhan Dai\camelaffiliation{The Hong Kong University of Science and Technology}, Tianyu Fu\camelaffiliation{Tsinghua University}, Xin Guo\camelaffiliation{Fudan University}, Zhaoyang Han\camelaffiliation{Peking University}, Yuan He\camelaffiliation{CAMEL-AI.org|University of Oxford}, Jonathan Hedley\camelaffiliation{University of Oxford}, Enhao Huang\camelaffiliation{Zhejiang University}, Siqi Huang\camelaffiliation{Zhejiang University}, Xingyue Huang\camelaffiliation{University of Oxford}, Zhiqi Huang\camelaffiliation{University College London}, Xiangru Jian\camelaffiliation{University of Waterloo}, Shufan Jiang\camelaffiliation{CAMEL-AI.org}, Can Jin\camelaffiliation{Rutgers University}, Xuanfa Jin\camelaffiliation{University of Chinese Academy of Sciences}, Komal Kumar\camelaffiliation{Mohamed bin Zayed University of Artificial Intelligence}, Yueming Lai\camelaffiliation{CAMEL-AI.org|Eigent.AI}, Yutao Lai\camelaffiliation{South China University of Technology}, Huatao Li\camelaffiliation{Shanghai Jiao Tong University}, Hao Liang\camelaffiliation{Peking University}, Kevin Qinghong Lin\camelaffiliation{University of Oxford}, Tengxuan Liu\camelaffiliation{Tsinghua University}, Zhuohan Long\camelaffiliation{Fudan University}, Samuele Marro\camelaffiliation{University of Oxford}, Wei Pang\camelaffiliation{University of Waterloo}, Kanglu Pei\camelaffiliation{University of Oxford}, Siyuan Qian\camelaffiliation{Peking University}, Rushi Qiang\camelaffiliation{Georgia Institute of Technology}, Sisi Qu\camelaffiliation{University of Oxford}, Qijia Shen\camelaffiliation{CAMEL-AI.org|Eigent.AI}, Qiushi Sun\camelaffiliation{The University of Hong Kong}, Ziyan Wang\camelaffiliation{King's College London}, Zhenhao Wong\camelaffiliation{Peking University}, Minghao Wu\camelaffiliation{The Chinese University of Hong Kong, Shenzhen}, Mingyan Wu\camelaffiliation{Northeastern University}, Qingpo Wuwu\camelaffiliation{Peking University}, Zhiheng Xi\camelaffiliation{Fudan University}, Xiaofei Xie\camelaffiliation{Singapore Management University}, Guochen Yan\camelaffiliation{Peking University}, Yingxuan Yang\camelaffiliation{Shanghai Jiao Tong University}, Yuhang Yao\camelaffiliation{Carnegie Mellon University}, Rui Ye\camelaffiliation{Shanghai Jiao Tong University}, Zhenfei Yin\camelaffiliation{University of Oxford}, Jialin Yu\camelaffiliation{University of Oxford}, Jiongchi Yu\camelaffiliation{Nanyang Technological University}, Sukwon Yun\camelaffiliation{University of Washington}, Boer Zhang\camelaffiliation{CAMEL-AI.org}, Guibin Zhang\camelaffiliation{CAMEL-AI.org}, Hejia Zhang\camelaffiliation{The Chinese University of Hong Kong, Shenzhen}, Junming Zhang\camelaffiliation{Shanghai Jiao Tong University}, Kevin Zhang\camelaffiliation{Peking University}, Liwen Zhang\camelaffiliation{The Chinese University of Hong Kong, Shenzhen}, Xinnan Zhang\camelaffiliation{University of Minnesota, Twin Cities}, Zeyu Zhang\camelaffiliation{The Australian National University}, Zhiyu Zhao\camelaffiliation{University of Bristol}, Dongzhuoran Zhou\camelaffiliation{University of Oslo}, Heng Zhou\camelaffiliation{University of Science and Technology of China}, Yang Zhou\camelaffiliation{Rutgers University}, Yuqicheng Zhu\camelaffiliation{University of Stuttgart}, Zeyu Zhu\camelaffiliation{National University of Singapore}

\noindent\textbf{Advisors}\\
Boualem Benatallah\camelaffiliation{Rinn AI Research Ireland Centre for AI and Data Science, School of Computing, Dublin City University}, Adel Bibi\camelaffiliation{University of Oxford}, Abdelhamid Bouchachia\camelaffiliation{Department of Computing \& Informatics, Bournemouth University}, Josep Carmona\camelaffiliation{Universitat Polit\`{e}cnica de Catalunya}, Siheng Chen\camelaffiliation{Shanghai Jiao Tong University}, Tianlong Chen\camelaffiliation{The University of North Carolina at Chapel Hill}, Hisham Cholakkal\camelaffiliation{Mohamed bin Zayed University of Artificial Intelligence}, Yali Du\camelaffiliation{King's College London}, James Evans\camelaffiliation{The University of Chicago}, Yi R. (May) Fung\camelaffiliation{The Hong Kong University of Science and Technology}, Tao Gui\camelaffiliation{Fudan University}, Xi He\camelaffiliation{University of Waterloo}, Ivan Laptev\camelaffiliation{Mohamed bin Zayed University of Artificial Intelligence}, Yiming Li\camelaffiliation{Nanyang Technological University}, M. Tamer \"{O}zsu\camelaffiliation{University of Waterloo}, Francesco Pinto\camelaffiliation{The University of Chicago}, Fabio Pizzati\camelaffiliation{Mohamed bin Zayed University of Artificial Intelligence}, Chen Qian\camelaffiliation{Shanghai Jiao Tong University}, Kui Ren\camelaffiliation{Zhejiang University}, Qibing Ren\camelaffiliation{Shanghai Jiao Tong University}, Christian Schroeder\camelaffiliation{University of Oxford}, Mike Zheng Shou\camelaffiliation{National University of Singapore}, Dacheng Tao\camelaffiliation{Nanyang Technological University}, Athanasios V. Vasilakos\camelaffiliation{Center for AI Research, University of Agder}, Benyou Wang\camelaffiliation{The Chinese University of Hong Kong, Shenzhen}, Yu Wang\camelaffiliation{Tsinghua University}, Zhongyu Wei\camelaffiliation{Fudan University}, Mengyue Yang\camelaffiliation{University of Bristol}, Zhaohui Yang\camelaffiliation{Zhejiang University}, Chao Zhang\camelaffiliation{Georgia Institute of Technology}, Shanghang Zhang\camelaffiliation{Peking University}, Weinan Zhang\camelaffiliation{Shanghai Jiao Tong University}, Wentao Zhang\camelaffiliation{Peking University}, Liang Zheng\camelaffiliation{The Australian National University}

\noindent\textbf{Senior Advisors}\\
Bernard Ghanem\camelaffiliation{King Abdullah University of Science and Technology}, Philip Torr\camelaffiliation{University of Oxford}

\noindent\textbf{Affiliations}\\
\printcamelaffiliations

\noindent\textbf{Funding}\\
This work was carried out as a collaborative open source research initiative at
CAMEL-AI.org, supported by funding from Eigent.AI.

\noindent Boualem Benatallah, Abdelhamid Bouchachia, and Josep Carmona are funded by the European Union through the FRAME project with GA No.~101298951. Views and opinions expressed are, however, those of the author(s) only.

\section{Scalability Analysis}
\label{app:scalability}

\paragraph{Agent Population.}
Our framework supports agent populations at the million scale and can reproduce the large-scale simulations of OASIS~\cite{yang2024oasis}. In experiments using open-source models deployed with vLLM, we observe the following system characteristics.

\paragraph{Memory.}
Agents share memory-intensive components (e.g., tokenizer vocabulary), while per-instance state (e.g., system prompts) remains lightweight. The instantiation overhead is approximately 23\,MB for the first agent and only $\sim$30\,KB for each additional agent.

\paragraph{Bottleneck.}
The primary bottleneck is LLM inference under high concurrency.

\paragraph{Failure Behavior and Mitigation.}
At large scales, we observe timeouts caused by concurrent inference requests overwhelming the serving infrastructure. To mitigate this, we introduce a shared \texttt{ModelManager} that (i) asynchronously handles requests from all agents and (ii) distributes them across multiple vLLM servers via a round-robin strategy. In addition, the environment layer uses a semaphore to cap the number of in-flight requests sent to the servers.

\paragraph{Throughput and Latency.}
Table~\ref{tab:latency} reports latency under different request volumes. No real LLM is called in this test: every model call is simulated with a fixed 0.1\,s delay, so the numbers measure scheduling overhead rather than end-to-end inference latency. The baselines are multi-threaded implementations from OASIS (first five rows), whose concurrency is bounded by the thread count. ``Ours'' dispatches requests asynchronously through the shared \texttt{ModelManager} with no semaphore limit in this test, so all requests are issued at once rather than queued behind a thread pool, which explains its lower latency at the same request volume.

\begin{table}[h]
\centering
\small
\begin{tabular}{lcccccc}
\toprule
\textbf{Method} & \textbf{10} & \textbf{100} & \textbf{1K} & \textbf{10K} & \textbf{100K} & \textbf{1M} \\
\midrule
20 threads, 1 port*   & 10.34 & 9.79 & 19.24 & 112.00 & 1007.13 & -- \\
60 threads, 3 ports*  & 10.72 & 11.70 & 12.36 & 43.02  & 352.97  & -- \\
80 threads, 10 ports* & 16.01 & 12.95 & 27.91 & 47.65  & 273.19  & -- \\
200 threads, 10 ports* & 15.65 & 22.90 & 15.74 & 57.62  & 146.14  & -- \\
320 threads, 10 ports* & 19.92 & 27.35 & 20.46 & 43.56  & 104.53  & -- \\
\midrule
\textbf{Ours} & \textbf{6.38} & \textbf{6.79} & \textbf{7.18} & \textbf{9.17} & \textbf{13.50} & \textbf{29.59} \\
\bottomrule
\end{tabular}
\caption{Latency (seconds) under different request volumes. Each model call is simulated with a fixed 0.1\,s delay (no real LLM is called). * denotes our reproduction of OASIS~\cite{yang2024oasis}. ``Ours'' uses asynchronous dispatch with no semaphore limit.}
\label{tab:latency}
\end{table}

\section{Evaluation Protocol}
\label{app:evaluation}

\paragraph{Rule-Based Evaluation.}
The following benchmarks are evaluated using rule-based metrics with ground-truth references, without relying on LLM-based judgment.

\begin{table}[h]
\centering
\small
\begin{tabular}{l}
\toprule
\textbf{Experimental Scenario} \\
\midrule
Long-Tail Question Answering (PopQA) \\
Dual-Arm Robotic Manipulation (RoboTwin2.0) \\
Tool-Agent-User Interaction ($\tau^2$-Bench) \\
Terminal Operations (TerminalBench) \\
General Assistant (GAIA) \\
Multimodal Tool Use (M3-Bench) \\
Reasoning Data Distillation \\
Autonomous Data Curation \\
Resolving GitHub Issues (SWE-Bench Verified) \\
Collaborative Software Development (ChatDev reproduction) \\
Image Understanding (MMEBench) \\
Simulating Population Decision Dynamics (MF-LLM / WEIBO) \\
Vulnerability Assessment (InjecAgent) \\
Threat Simulation (Chimera) \\
Interactive Medical Consultation \\
\bottomrule
\end{tabular}
\caption{Benchmarks evaluated using rule-based metrics with ground-truth references.}
\label{tab:rule_based}
\end{table}

\section{Limitations}
\label{sec:limitations}

\paragraph{Scope of the Scaling Laws Claim.}
We frame \camel around the hypothesis that the scaling laws of agents emerge from scaling the number of agents, environments, and evolution. This paper does not rigorously establish such laws. Some of our experiments nevertheless provide preliminary evidence for each dimension. For the number of agents, multi-agent configurations outperform single-agent baselines on PopQA (Table~\ref{tab:popqa_results}), GAIA (Table~\ref{tab:gaia}), MMEBench (Table~\ref{tab:mme_cognition_results}), ChatDev (Section~\ref{subsec:chatdev}), and ONUW (Table~\ref{tab:onuw-overall}). For environments and evolution, RL training on a larger set of synthesized terminal environments leads to better performance on Terminal Bench (Table~\ref{tab:qwen_results}), and our data-generation pipeline synthesizes AIME-style problems close to the quality of real ones (Section~\ref{appendix:aime}). However, these results do not characterize a quantitative law. A key obstacle is that the field currently lacks a good benchmark that can validate scaling along all three dimensions at the same time. Building such a benchmark and conducting controlled joint scaling studies remain future work.

\paragraph{Robustness and Safety in Tool Execution.}
Despite incorporating multiple mechanisms to improve reliability, robustness in automated tool execution remains an open challenge. Large-scale multi-agent systems may encounter cascading failures due to tool errors, unexpected environment states, or unstable LLM outputs. While our framework includes retry mechanisms at both the Workforce level (e.g., structured retries) and the ChatAgent level (e.g., retry attempts and step timeouts), these strategies do not fully eliminate failure propagation in complex workflows.

Similarly, safety in tool usage cannot be fully guaranteed. Although we incorporate sandboxed execution environments, runtime monitoring, and trigger-based control for human intervention, these mechanisms depend on predefined rules and may not cover all edge cases. In particular, ensuring safe execution under adversarial inputs or unforeseen tool interactions remains an important direction for future work.

\paragraph{Reproducibility Constraints.}
Reproducing experiments in our framework may require non-trivial computational and financial resources. For example, even a single-agent setup with GPT-4.1-mini on SWE-bench can cost approximately \$100. In addition, several experiments rely on external paid services (e.g., Google Search APIs costs \$ 0.005 for each web search), which may limit accessibility. Finally, certain benchmarks impose licensing or data usage constraints (e.g., GAIA requires agreement to data leakage policies), which may further restrict full reproducibility.

\section{Impact Statement}

While \camel aims to provide a versatile infrastructure for agent research, we acknowledge potential risks associated with its autonomous capabilities. The framework's ability to execute terminal commands and interact with web environments, coupled with the scalability of the \textit{Workforce} engine, could be misused for large-scale malicious automation if not properly overseen. Furthermore, social simulations within the framework may mirror or amplify existing societal biases, while applications involving medical data must account for privacy risks and the critical impact of model hallucinations on high-stakes decision-making.

To mitigate these concerns, \camel is dedicated to proactively identifying and assessing emerging threats in controlled environments. Through integrated mechanisms such as human-in-the-loop oversight, isolated sandbox environments, and RAG-based factual grounding, the framework enables researchers to analyze vulnerabilities and bias amplification before real-world deployment. We advocate for responsible community adoption and transparent development practices. By prioritizing these safeguards, we aim to ensure that the evolution of autonomous agents remains ethically aligned with human safety and societal well-being.

\section{More Future Work}

\subsection{From Tool Users to Tool Creators}
\textbf{Beyond Static Tool Utilization.}
A promising direction for future research lies in transcending the current paradigm where agents act as passive consumers of predefined, static toolsets. While existing frameworks enable agents to plan and execute tasks using exogenous functions, they often struggle with inherent tool defects or the absence of necessary capabilities in open-ended environments. Future work could focus on developing a more resilient and self-evolving autonomous framework. In this paradigm, agents would not only utilize tools but also possess the cognitive capacity to perceive the limitations of their current repertoire. By integrating mechanisms for autonomous debugging, refinement, and dynamic acquisition of external resources, agents can ensure the reliability of their core functions and adapt to increasingly complex task requirements without human intervention.

\textbf{Towards Agent-Initiated Tool Synthesis.}
Building upon the concept of self-expansion, the ultimate frontier involves empowering agents with the ability to create entirely new functionalities from scratch. Most current systems are confined to a ``closed-loop" of existing tools; however, achieving truly general intelligence requires the capability to synthesize novel solutions when environmental resources are insufficient. We envision a higher-order autonomous system that can identify capability gaps and leverage its foundational reasoning to design, implement, and verify new tools tailored for specific challenges. This transition from ``using the hammer" to ``forging the hammer" represents a critical step toward building robust and versatile agents capable of navigating the vast and unpredictable landscape of real-world applications.

\subsection{Data Management and Industrial Automation Control}
\paragraph{Application on data management over heterogeneous federated systems} A promising future direction lies in the construction of specialized vertical environments that model the intricate layers of heterogeneous federated systems, including structured data such as knowledge graphs~\citep{interacsparql2025} and unstructured data such as image and video~\citep{lazyvlm2025,jian-wang-2023-invgc}. Future research will focus on leveraging CAMEL's environment abstractions to define a pragmatic interaction loop where data management tasks are executed via the \texttt{step} or asynchronous \texttt{astep} methods. In this framework, a single data query or transformation request constitutes an \texttt{action} that triggers one invocation of the environment's step function. The resulting \texttt{observation} consists of the message trajectory generated through the agent and environment interaction during that step. This vertical application establishes a strong connection to the CAMEL framework through two primary pillars:

\begin{itemize}
\item \textbf{Operationalizing Code-as-Prompt}: The code-as-prompt paradigm is uniquely suited for data management because it allows data transformation logic and SQL queries to be expressed as executable code that both humans and agents can interpret. This approach addresses a specialized requirement long acknowledged by the data management community, where the complexity of cross-platform orchestration demands high transparency and strict debuggability. By using executable code as the primary medium, agents can effectively reason about and modify their own programs during execution to ensure accurate, interpretable data processing.
\item \textbf{Extending Ecosystem Capabilities}: Developing this vertical application contributes to the CAMEL mission of identifying the scaling laws of agents by introducing a data-rich environment. Providing robust multi-agent orchestration for heterogeneous federated systems is a critical task highly sought after by the data community, which currently faces significant challenges in managing large-scale, diverse, and often confidential enterprise-level data. This work extends the framework's reach beyond general computer use or web search into the domain of enterprise-grade data orchestration, addressing a major applicability gap in real-world settings. \end{itemize}

\paragraph{Industrial Decision-Making and Environment Scaling} Future research will proceed on the development of specialized world environments that model the common decision-making required in industrial automation control. This task involves deploying VLM agents capable of performing process monitoring, quality inspection, and robotic coordination in smart factory settings. Take the preliminary study Forge~\citep{forge2026} as an example: unlike general digital environments, industrial settings demand that agents process multimodal inputs, such as thermal imaging and real-time sensor streams, to make sequential decisions over extended horizons.

This vertical application contributes to the CAMEL framework by \textbf{scaling environment richness}: Moving beyond general web search or office automation, this work addresses the urgent need for agents that can operate in environment-enabled settings such as smart factories. Developing these vertical applications enables investigation of the \textbf{scaling laws of agents} in contexts where performance is governed by the diversity and richness of physical-world interactions. Scaling the environment by introducing richer factory-level interactions substantially improves the applicability of agent systems to real-world industrial settings. This extends CAMEL's reach into enterprise-grade industrial orchestration, bridging the gap between high-level strategic planning and low-level digital-physical execution to meet the specialized needs of the automation community.

\subsection{Automated Empirical Study Research}
\paragraph{Auto Empirical Framework}
Recent advances in the AI research community have highlighted the potential of multi-agent systems to automate complex scientific workflows, where specialized agents collaboratively perform reasoning, experimentation, and result synthesis. Complementary studies in empirical software engineering further suggest that large language models can already assume substantial portions of experimental analysis and study execution, reducing human effort while maintaining analytical rigor~\cite{yu2025autoempirical}. Motivated by these developments, an ongoing line of work explores the integration of multi-agent coordination with executable software artifacts to support automated empirical research in software and systems security based on the CAMEL community. In this envisioned framework, heterogeneous agents are responsible for distinct but interdependent roles-such as hypothesis formulation, experimental configuration, bug diagnosis, and result interpretation-operating within a closed-loop environment that enables iterative refinement based on observed outcomes. While this direction remains a work in progress, it points toward a future in which empirical studies can be continuously generated, validated, and adapted through agent-mediated workflows, providing a reproducible and scalable substrate for large-scale software engineering and security research.

\end{document}